\pdfoutput=1
\documentclass[nopreprintline,preprint,12pt,times,authoryear]{elsarticle}

\usepackage[margin=0.8in]{geometry}
\usepackage{amsmath,amssymb,amsthm,mathtools}

\usepackage{booktabs}
\usepackage{array}
\usepackage{multirow}
\usepackage{graphicx}
\usepackage{xcolor}
\usepackage{enumitem}
\usepackage{microtype}
\usepackage[colorlinks=true,linkcolor=blue!60!black,citecolor=blue!60!black,urlcolor=blue!60!black,pdftitle={Coupled Activation Flow and Submodular Path Selection for Context-Bounded Knowledge Graph Question Answering},pdfauthor={Yang Gao, Zuoxu Zhao, Jianshu Zhang, Xing Wang, Lin Meng}]{hyperref}

\definecolor{cudSky}{HTML}{56B4E9}
\definecolor{cudAmber}{HTML}{E69F00}
\definecolor{cudTeal}{HTML}{009E73}
\definecolor{cudGray}{HTML}{555555}
\definecolor{cudLight}{HTML}{F0F0F0}

\newtheorem{theorem}{Theorem}
\newtheorem{proposition}{Proposition}
\newtheorem{definition}{Definition}

\begin{document}

\begin{frontmatter}

\title{Coupled Activation Flow and Submodular Path Selection for Context-Bounded Knowledge Graph Question Answering}

\author[njit]{Yang Gao\fnref{cofirst}}
\ead{ygao@njit.edu.cn}

\author[njit]{Zuoxu Zhao\fnref{cofirst}}
\ead{zhaoxylosma@gmail.com}

\author[njit]{Jianshu Zhang}
\ead{jianshu.zhang@foxmail.com}

\author[njit]{Xing Wang}
\ead{jwangxing0719@163.com}

\author[njit]{Lin Meng\corref{cor1}}
\ead{menglin@njit.edu.cn}

\affiliation[njit]{organization={School of Computer Engineering, School of Artificial Intelligence, Nanjing Institute of Technology},
            city={Nanjing},
            postcode={211167},
            country={China}}

\cortext[cor1]{Corresponding author.}
\fntext[cofirst]{Yang Gao and Zuoxu Zhao contributed equally to this work and should be considered co-first authors.}

\begin{abstract}
Growing data-privacy and governance demands increasingly compel institutions to self-host language models rather than transmitting sensitive queries and proprietary knowledge graphs (KGs) to external cloud services; under practical hardware and serving-cost constraints, locally deployed 8B--27B small-to-medium language models (SLMs) offer economical choices yet operate under tight context-memory limits. However, existing KG retrieval methods suffer from slow traversal speed, complex fine-tuning or multi-agent deployment, and heavy prompt token consumption that inflates inference latency, raising a central hypothesis: can accurate multi-hop KG retrieval be achieved with fewer tokens, faster speed, and simpler training-free deployment? To test this hypothesis, we propose Coupled Activation-Flow Gated Memory Knowledge Retrieval (CAF-GMKR), a single-step, training-free framework that couples unique-predicate hybrid priors and one-hop compound value type (CVT) sibling lookahead with a forgetting-contracted graph memory, multi-parent atomic path blocks, and twin-greedy submodular knapsack selection under exact byte-pair encoding (BPE) ceilings. Across locked evaluations on WebQSP ($N=1{,}639$) and zero-shot MetaQA ($N=3{,}000$) spanning three local 5-bit SLMs (Qwen3-27B, Qwen3-8B, and Llama-3.1-8B-Instruct) and five BPE ceilings ($1\text{k}$--$12\text{k}$), CAF-GMKR attains $0.6817$--$0.7458$ Set F1 on 27B ($0.8063$--$0.8093$ on two-hop CVTs at $8\text{k}$--$12\text{k}$), outperforming nine single-step baselines ($p \le 0.0002$) and iterative Think-on-Graph agents ($+23.5$--$31.3$ points at $1\text{k}$). Notably, 27B CAF-GMKR at $2{,}048$ tokens ($0.7158$ F1) surpasses $8{,}000$-token baselines, 8B backbones peak at $2\text{k}$--$4\text{k}$ ($0.7022$ and $0.6821$ F1, exceeding $8\text{k}$), and $12\text{k}$ retrieval accelerates by $26.7\times$ ($357.5\,\text{ms}$), validating token-frugal, cross-family KG retrieval for private on-premise SLMs.
\end{abstract}

\begin{keyword}\def\sep{\texorpdfstring{\unskip; }{; }}
structured information retrieval \sep retrieval-augmented generation \sep gated memory network \sep compound value type \sep token budget constraint \sep small language model
\end{keyword}

\end{frontmatter}

\section{Introduction}
\label{sec:intro}

Retrieval-augmented generation (RAG) over structured knowledge graphs (KGs) provides an auditable mechanism for grounding language models in explicit relational facts and reducing parametric hallucination \citep{gong2026enhancing,lewis2020rag,pan2024roadmap}. Unlike flat document passages, enterprise and encyclopedic KGs such as Freebase \citep{bollacker2008freebase} represent real-world events as heterogeneous multigraphs containing high-degree hub entities and reified $n$-ary mediator nodes, termed compound value types (CVTs), whose opaque machine identifiers carry no surface lexical tokens. Meanwhile, stringent data-privacy, sovereignty, and compliance mandates increasingly lead organizations to deploy proprietary language models on premise rather than exposing confidential queries and internal KGs to external cloud services. Balancing hardware acquisition and multi-tenant serving costs makes compact open-weight small-to-medium language models (SLMs)—exemplified here by locally hosted quantized 8- to 27-billion-parameter (8B--27B) backbones—a practical institutional choice, yet imposes tight key--value memory and input-context budgets.

Deploying existing knowledge graph question answering (KGQA) methods under such private on-premise constraints faces three operational bottlenecks: supervised subgraph retrievers, semantic parsers, and sequence reasoners require costly schema-specific training and deployment pipelines \citep{luo2024chatkbqa,xia2024dt4kgr}; iterative large language model (LLM) agents issue repeated reasoning calls that multiply end-to-end latency and token expenditure \citep{sui2025fidelis,sun2024tog}; and single-step path rankers either encode thousands of multi-hop candidates slowly or stuff wide context windows with noisy triples, inflating prefill latency. These practical barriers motivate our central hypothesis: \emph{can multi-hop KG retrieval achieve higher reasoning accuracy simultaneously with fewer prompt tokens, faster single-step speed, and simpler training-free deployment?} Formally, under this hypothesis, KGQA becomes a bounded structured information retrieval (IR) problem \citep{gao2024selfcp,yao2026urag}: given a question $q$, linked topic seeds $S_q$, and an exact byte-pair encoding (BPE) input ceiling $B_{\mathrm{in}}$, a single-step selector must isolate multi-hop reasoning chains and concentrate structurally complete evidence within the high-attention primacy window of the prompt \citep{liu2024lost}.

Controlled evaluation across lexical, dense, random-walk, path-ranking, and vector-residual retrievers reveals that existing training-free single-step methods remain vulnerable to three coupled retrieval limitations under strict context ceilings (Fig.~\ref{fig:motivation}a--c), which produce sharp two-hop accuracy and primacy-exposure drops on the WebQSP benchmark ($N=1{,}639$; Fig.~\ref{fig:motivation}d):

\begin{figure}[t!]
  \centering
  \includegraphics[width=\textwidth]{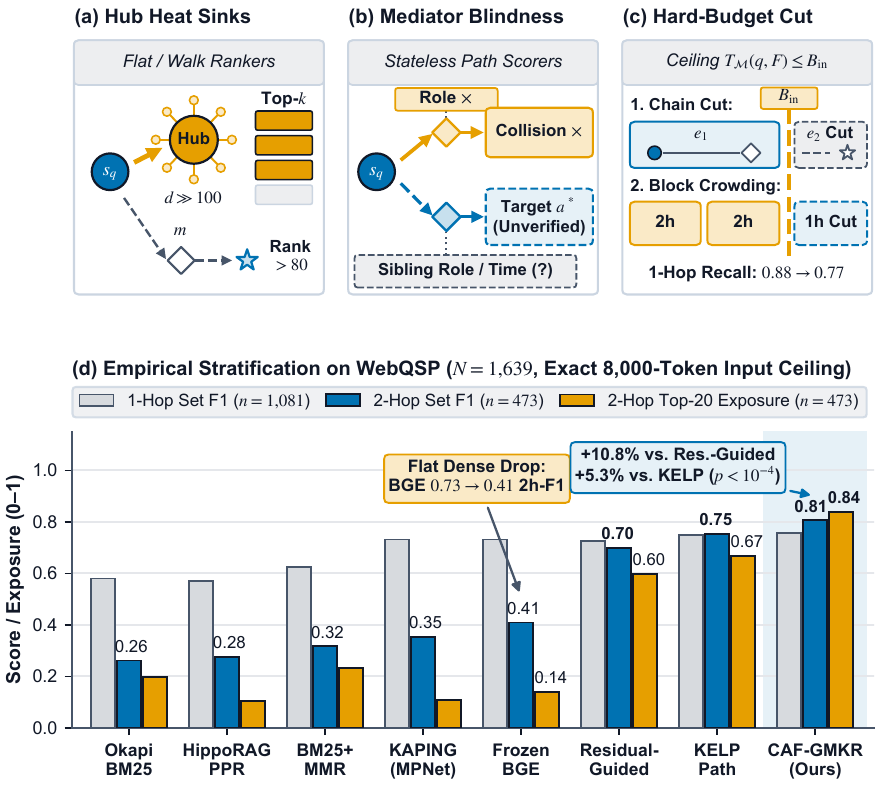}
  \caption{Coupled retrieval limitations in training-free, context-bounded KGQA: (a) hub heat sinks under isotropic diffusion, (b) stateless CVT mediator blindness, (c) budget-boundary chain severing versus fanout crowding, and (d) empirical stratification across eight retrieval paradigms on WebQSP ($N=1{,}639$, exact $8\text{k}$ BPE ceiling).}
  \label{fig:motivation}
\end{figure}

\begin{enumerate}[leftmargin=1.8em,label=(\arabic*)]
  \item \textbf{Isotropic semantic diffusion and hub heat sinks.} Triple-independent rankers, including Best Matching 25 (BM25) \citep{robertson2009probabilistic}, zero-shot semantic triple scoring \citep[KAPING;][]{baek2023kaping}, frozen Beijing Academy of Artificial Intelligence General Embedding (BGE) bi-encoders \citep{xiao2024cpack}, and Personalized PageRank (PPR) propagation \citep[HippoRAG;][]{jimenezgutierrez2024hipporag}, score individual triples or stationary node proximity without directional hop state. Relevance injected at a topic seed diffuses isotropically into high-degree hubs (e.g., \emph{United States}, \emph{Voice Actor}) and one-hop lexical echoes, causing dense BGE accuracy to drop by $32.3$ percentage points from one-hop ($0.7315$) to two-hop queries ($0.4090$; Fig.~\ref{fig:motivation}d).

  \item \textbf{Stateless mediator blindness and unqualified reified collisions.} Path-level rankers such as KELP \citep{liu2024kelp} and Residual-Guided Retrieval \citep{sei2026residual} score multi-edge sequences directly. However, an incoming edge $(u, r_1, m)$ into an opaque mediator $m \in \mathcal{V}_{\mathrm{cvt}}$ exposes neither named endpoint semantics nor sibling role and temporal qualifiers $(m, r_{\mathrm{qual}}, c)$ (such as television series, jurisdiction, or open-ended tenure markers). Traversing $m$ without sibling lookahead either prunes valid bridges prematurely or admits wrong-event collisions, while exhaustive path encoding inflates latency to multiple seconds per query.

  \item \textbf{Chain severing versus fanout crowding at hard budget boundaries.} Because LLMs exhibit pronounced U-shaped positional sensitivity \citep{liu2024lost}, mid-prompt dispersion degrades reasoning even when gold facts fit inside $8\text{k}$ or $12\text{k}$ windows. Slicing a flat triple list at $B_{\mathrm{in}}$ severs multi-hop chains $(e_1, e_2)$ into ungrounded CVT handles, whereas emitting whole multi-edge paths without token-cost normalization (Fig.~\ref{fig:motivation}c) allows high-fanout two-hop groups to crowd out core one-hop facts.
\end{enumerate}

This study formulates and evaluates \textbf{Coupled Activation-Flow Gated Memory Knowledge Retrieval (CAF-GMKR)}, a training-free, single-step structured retrieval and selection architecture that resolves these three limitations under exact BPE input budgets. Rather than merging independent symbolic path filters and graph walks through heuristic score bands, CAF-GMKR couples four stages serially: (1) a directional schema-aware hop-prior planner that encodes unique subgraph predicates once and applies a one-hop CVT sibling lookahead $\beta_1$; (2) a bounded three-zone graph memory governed by a unit-supremum $(H,\epsilon)$ multi-feature forgetting contraction that cools unreinforced states below $\epsilon\,m_{t_0}$ within $H$ hops; (3) a multi-parent atomic path-block provenance layer that bundles verified CVT qualifiers without dangling leaves; and (4) a cost-normalized saturated submodular surrogate knapsack selector solved via Minoux-accelerated twin-greedy optimization prior to shared-edge deduplication and exact BPE token admission.

Specifically, we investigate four research questions:
\begin{enumerate}[leftmargin=1.8em,label=(\arabic*)]
  \item \textbf{Bounded effectiveness and reasoning stratification.} Under exact BPE input ceilings ($8{,}000$ and $12{,}000$ tokens), does CAF-GMKR significantly outperform sparse lexical, dense neural, random-walk, diversity-reranked, path-selection, and residual-guided baselines across overall and multi-hop KGQA?
  \item \textbf{Primacy exposure, tight-budget scaling, and cross-family generalization.} How effectively does CAF-GMKR concentrate gold answer facts into the top-$k$ primacy region, scale across tight-to-wide exact BPE ceilings ($1\text{k}$--$12\text{k}$), generalize across model scales and families (Qwen3-27B, Qwen3-8B, and Llama-3.1-8B-Instruct), and compare against iterative multi-call Think-on-Graph agents?
  \item \textbf{Causal attribution across budget regimes and reified schemas.} What are the isolated causal contributions of dense hop priors, CVT sibling lookahead, $(H,\epsilon)$ stateful forgetting, and submodular atomic readout under wide ($8\text{k}$) versus tight ($2\text{k}$) ceilings, and does cross-benchmark transfer between reified Freebase (WebQSP) and binary non-CVT schemas (MetaQA) isolate the regime where mediator coupling governs accuracy?
  \item \textbf{Mathematical guarantees and horizon scope.} Do the $(H,\epsilon)$ unreinforced contraction property, monotone parametric linear-programming (LP) shadow price, and twin-greedy surrogate knapsack ratio hold quantitatively against exact solvers, and what are the latency trade-offs and hop-horizon boundaries of the frozen architecture?
\end{enumerate}

The contributions of this study to structured IR and context-bounded question answering (QA) are summarized as follows:
\begin{enumerate}[leftmargin=1.8em,label=(\arabic*)]
  \item \textbf{Anisotropic coupled activation flow.} We replace uncoupled parallel path-walk unions with serial prior-guided graph memory propagation incorporating one-hop CVT sibling lookahead and open-interval temporal qualification, paired with a bounded $(H,\epsilon)$ unreinforced state contraction property (Proposition~\ref{thm:contraction}).
  \item \textbf{Three-layer submodular knapsack readout.} We decouple context-bounded atomic path-block selection into a static-cost surrogate submodular knapsack, subadditive shared-edge union realization, and exact BPE prompt verification, establishing seed-connectivity invariance (Proposition~\ref{prop:connectivity}), $\frac{1}{2}(1-1/e)$ worst-case surrogate optimality—inherited intact whenever the front surrogate prefix fits within $B_{\mathrm{in}}$—and $0.993$ mean empirical optimality against exact branch-and-bound (Theorem~\ref{thm:submodular}), plus monotone parametric-LP shadow pricing (Proposition~\ref{prop:kkt}).
  \item \textbf{Comprehensive multi-budget, cross-family, and quasi-experimental evidence.} Across locked evaluations on WebQSP ($N=1{,}639$, spanning five exact BPE ceilings from $1\text{k}$ to $12\text{k}$ plus soft targets across three 5-bit local SLMs) and zero-shot MetaQA ($N=3{,}000$ across one-, two-, and three-hop splits), CAF-GMKR achieves zero hard-budget violations, significant gains over nine single-step baselines ($p \le 0.0002$) and iterative Think-on-Graph agents ($+23.5$--$31.3$ points at $1\text{k}$), statistically significant tight-budget readout gains ($p \le 0.0028$ at $2\text{k}$), tight-budget $2\text{k}$--$4\text{k}$ accuracy peaks on 8B SLMs, and $26.7\times$ faster $12\text{k}$ retrieval than KELP.
\end{enumerate}

\section{Related work}
\label{sec:related}

\subsection{Sparse, dense, and graph-propagation retrieval for KGQA}
Supervised subgraph retrievers learn question-conditioned entity or relation distributions from labeled question--answer or question--program pairs, exemplified by GraftNet \citep{sun2018graftnet}, PullNet \citep{sun2019pullnet}, EmbedKGQA \citep{saxena2020improving}, TransferNet \citep{shi2021transfernet}, Subgraph Retrieval \citep{zhang2022subgraphretrieval}, ReaRev \citep{mavromatis2022rearev}, UniKGQA \citep{jiang2023unikgqa}, and decision-transformer KG reasoners \citep[DT4KGR;][]{xia2024dt4kgr}. Despite strong closed-schema accuracy, task-trained retrievers require costly re-training when schema predicates evolve or labeled supervision is unavailable.

Training-free KG-RAG pipelines instead rank verbalized triples using off-the-shelf IR scorers. Lexical BM25 \citep{robertson2009probabilistic} and Maximal Marginal Relevance \citep[MMR;][]{carbonell1998mmr} provide fast surface matching, whereas zero-shot dense methods such as KAPING \citep{baek2023kaping} and bi-encoder models \citep{reimers2019sentence,xiao2024cpack} measure latent semantic similarity. Graph-propagation frameworks such as HippoRAG \citep{jimenezgutierrez2024hipporag} diffuse specificity-weighted mass via PPR \citep{haveliwala2002topic}, while community and subgraph RAG architectures \citep{edge2024graphrag,he2024gretriever,linders2025kgrag,peng2024graphragsurvey,zhu2025kg2rag} aggregate local neighborhoods. Because flat triple similarity and stationary random walks lack directional hop state, their probability mass concentrates on high-degree hubs rather than multi-hop CVT bridges.

\subsection{Multi-step agentic versus single-step training-free path retrieval}
A second research stream delegates graph planning to LLMs. Fine-tuned systems including RoG \citep{luo2024rog}, ChatKBQA \citep{luo2024chatkbqa}, and phrase-to-subgraph parsers \citep{song2025phrases} train generators to emit relation plans or SPARQL skeletons, whereas iterative agentic frameworks such as Think-on-Graph \citep{sun2024tog}, FiDeLiS \citep{sui2025fidelis}, and message-passing LLM reasoners \citep{wan2025digest} query the LLM repeatedly at every expansion hop. Multi-call traversal, however, multiplies inference latency and token costs beyond single-call local SLM budgets.

To preserve single-step inference without iterative agent loops, structured reasoning path-augmented prompting \citep{gong2026enhancing} and path-selection rankers such as KELP \citep{liu2024kelp} inject candidate one- and two-hop reasoning paths into the prompt via multi-granularity matching or $(k_1, k_2, \gamma)$ coverage rules. Most recently, \citet{sei2026residual} proposed Residual-Guided Retrieval, subtracting covered path embeddings from the query vector during multi-hop expansion under fixed per-hop quotas. Nevertheless, existing single-step path rankers remain stateless across intermediate hub neighborhoods, omit sibling qualifier verification on reified mediators, and lack cost-normalized submodular budget allocation.

\subsection{Context-bounded evidence selection and submodular optimization}
Empirical analyses of long-context LLMs demonstrate that expanding token limits does not guarantee uniform evidence utilization; models exhibit strong primacy bias and mid-context degradation \citep{liu2024lost}. Recent studies have addressed context constraints via frozen-LLM prompt compression \citep[SelfCP;][]{gao2024selfcp} and marginal-utility stopping rules for document RAG \citep[U-RAG;][]{yao2026urag}. Mathematically, monotone submodular maximization under knapsack constraints offers principled diminishing-returns guarantees \citep{leskovec2007cost,minoux1978accelerated,nemhauser1978analysis,sviridenko2004note}. Adapting submodular knapsack optimization to structured KGs requires solving two domain-specific obstacles: individual CVT-incident edges are semantically incomplete if severed from their chain, and pure cost-density greedy fails worst-case bounds on heterogeneous item sizes. CAF-GMKR bridges this gap by optimizing saturated semantic coverage over indivisible atomic path blocks prior to deduplicated BPE admission.

\section{Problem formulation and bounded evaluation protocol}
\label{sec:problem}

\subsection{Heterogeneous multigraphs, reified mediators, and reasoning chains}
Let a knowledge graph be a directed labeled multigraph $\mathcal{G} = (\mathcal{V}, \mathcal{E}, \mathcal{R})$ with entity/literal set $\mathcal{V}$, predicate vocabulary $\mathcal{R}$, and directed triples $e = (u, r, v) \in \mathcal{E}$. The vertex set partitions into $\mathcal{V} = \mathcal{V}_{\mathrm{named}} \sqcup \mathcal{V}_{\mathrm{cvt}}$, separating human-interpretable named entities and literals $\mathcal{V}_{\mathrm{named}}$ from opaque reified mediators $\mathcal{V}_{\mathrm{cvt}}$ that bind $n$-ary event participants, roles, and temporal intervals.

Given natural language question $q$, upstream linked topic seeds $S_q \subset \mathcal{V}_{\mathrm{named}}$, and a question-scoped candidate subgraph $G_q = (V_q, E_q) \subseteq \mathcal{G}$ constructed strictly without evaluation labels, a reasoning path of hop length $h \in \{1, \dots, H\}$ is a contiguous sequence $p = (e_1, \dots, e_h)$ connecting $v_0 \in S_q$ to a named target $v_h \in \mathcal{V}_{\mathrm{named}} \setminus S_q$ via intermediate vertices $(v_1, \dots, v_{h-1})$. Whenever $v_1 \in \mathcal{V}_{\mathrm{cvt}}$, a self-contained reified unit incorporates an optional sibling qualifier edge $e_{\mathrm{qual}}$ incident to $v_1$ that anchors a secondary entity, role, or temporal constraint $c \in V_q \setminus \{v_0, v_1, v_2\}$.

\subsection{Exact tokenizer-bounded evidence selection}
Let $\mathcal{M}$ denote a frozen local instruction-tuned SLM with prompt template $\Psi_{\mathcal{M}}$ and exact BPE tokenizer $\mathcal{T}_{\mathcal{M}}$. For any ordered sequence of unique serialized triples $F = (f_1, \dots, f_m)$, let $T_{\mathcal{M}}(q, F) = |\mathcal{T}_{\mathcal{M}}(\Psi_{\mathcal{M}}(q, F))|$ denote the exact BPE input length of the complete rendered prompt (system instruction, question $q$, evidence list $F$, output schema directive, and assistant prefix).

\begin{definition}[Training-free context-bounded KGQA selection]
\label{def:bounded_kgqa}
Given $(q, S_q, G_q)$ and a hard input token ceiling $B_{\mathrm{in}} \in \mathbb{Z}_+$ (with output budget $B_{\mathrm{out}}$ accounted separately), a valid training-free selector maps $(q, S_q, G_q, B_{\mathrm{in}}) \mapsto F^*$ using zero task-trained parameters, zero retrieval-time calls to $\mathcal{M}$, and zero evaluation leakage such that:
\begin{equation}
  T_{\mathcal{M}}(q, F^*) \le B_{\mathrm{in}},
  \label{eq:hard_budget}
\end{equation}
while maximizing gold reasoning-chain recall and primacy-rank concentration in $F^*$ for single-step deterministic decoding $\hat{Y} = \mathcal{M}(q, F^*)$.
\end{definition}

Unlike approximate word- or character-count heuristics that allow actual BPE consumption to vary by $1.4\times$ to $2.3\times$ across verbalizations, Eq.~\eqref{eq:hard_budget} guarantees bit-exact budget parity across all methods using the generator's native BPE tokenizer.

\section{Methodology: Coupled activation flow and submodular path selection}
\label{sec:method}

\begin{figure}[t!]
  \centering
  \includegraphics[width=\textwidth]{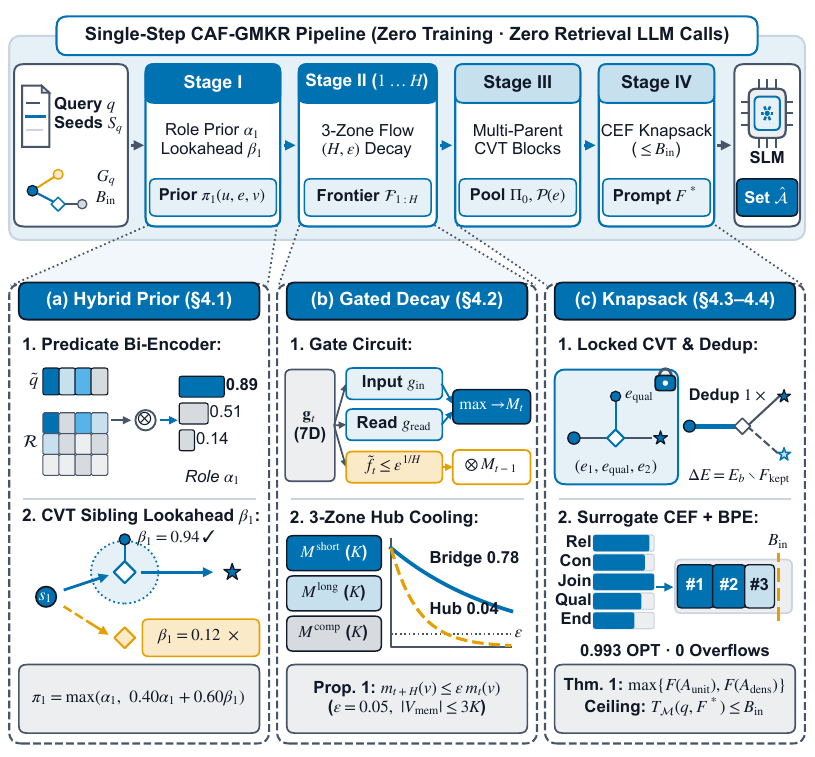}
  \caption{Four-stage architecture of CAF-GMKR, serially coupling directional hop priors and CVT sibling lookahead, stateful $(H,\epsilon)$ activation flow, multi-parent atomic provenance, and three-layer submodular knapsack readout for single-step frozen SLM inference.}
  \label{fig:framework}
\end{figure}

\begin{figure}[t!]
  \centering
  \includegraphics[width=\textwidth]{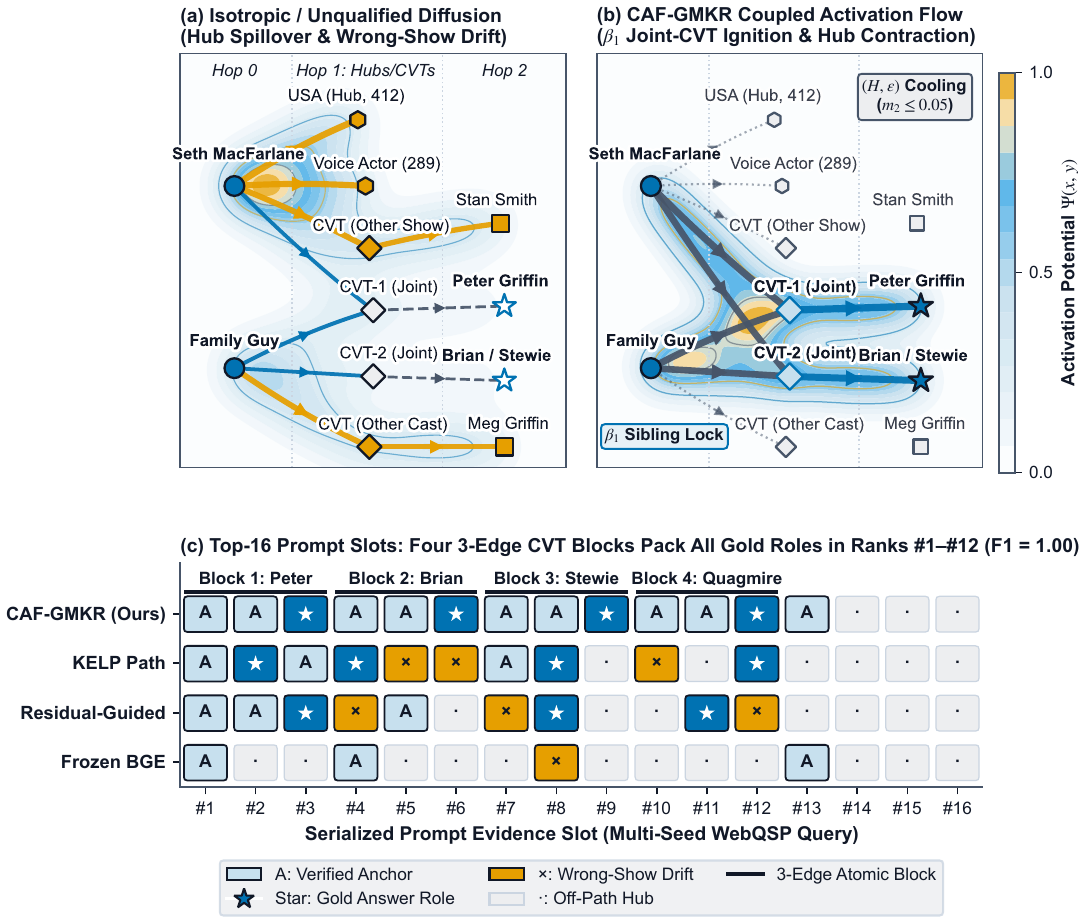}
  \caption{Retrieval dynamics visualized as activation potential $\Psi(x,y)$ and directional edge flux on a multi-seed WebQSP query: (a) unguided diffusion, (b) CAF-GMKR coupled activation flow, and (c) top-16 serialized prompt slots across four paradigms.}
  \label{fig:thermal_flow}
\end{figure}

Fig.~\ref{fig:framework} presents the four-stage architecture of CAF-GMKR, operating over public inputs $(q, S_q, G_q, B_{\mathrm{in}})$ with zero retrieval-time LLM calls (complete piecewise equations for all auxiliary features appear in Supplementary Section~S1). Before detailing each stage, Fig.~\ref{fig:thermal_flow} illustrates the physical intuition of our retrieval dynamics as a two-dimensional activation potential $\Psi(x,y)$ and directional edge flux on a multi-seed Freebase CVT query from WebQSP (\emph{``what part does seth macfarlane play in family guy''}). Whereas unguided diffusion spills activation into high-degree hubs (\emph{USA}, \emph{Voice Actor}) and single-seed wrong-show distractors (\emph{Stan Smith}, \emph{Meg Griffin}; Fig.~\ref{fig:thermal_flow}a), CAF-GMKR ignites dual-seed joint CVT mediators via $\beta_1$ sibling lookahead while cooling hub sinks below $m_2 \le 0.05$ (Fig.~\ref{fig:thermal_flow}b), packing four verified three-edge character blocks into prompt Ranks \#1--\#12 ($\text{Set F1}=1.00$; Fig.~\ref{fig:thermal_flow}c).

\subsection{Stage I: Directional schema-aware hop-prior planning and CVT lookahead}
\label{sec:stage1}

Scoring every multi-hop candidate path with a neural bi-encoder scales poorly on dense subgraphs (mean $|E_q| = 4{,}306$ triples on WebQSP, up to $10{,}810$), whereas lexical overlap misses paraphrased schema relations. Stage~I resolves both issues by combining unique-predicate hybrid encoding with one-hop mediator lookahead.

\textbf{Seed-masked cues and unique-predicate hybrid prior.} Stripping surface mentions of $S_q$ from $q$ yields a seed-masked query $\tilde{q}$ that isolates relational and wh-target cues $\{c_1, \dots, c_L\}$ (comprising $q$, $\tilde{q}$, and decomposed sub-clauses). Let $\mathcal{R}_{\le H}(S_q) \subseteq \mathcal{R}$ denote the unique predicates reachable within $H$ hops of $S_q$, where $|\mathcal{R}_{\le H}| \ll |E_q|$. Each unique predicate $r \in \mathcal{R}_{\le H}$ is verbalized once into $\psi(r)$ and encoded alongside $\{c_\ell\}$ in a single batched pass of frozen BGE-base-en-v1.5 \citep{xiao2024cpack}. Combining rescaled cosine similarity $s_{\mathrm{bge}}(r) = \mathrm{clamp}_{[0,1]}((s_{\cos}(r) - 0.35)/0.65)$, lexical segment overlap $s_{\mathrm{lex}}(r)$, and ontology meta-relation penalty $\Omega_{\mathrm{meta}}(r) \in [0, 0.88]$ yields the base predicate prior $\alpha_0(r) = \mathrm{clamp}_{[0,1]}\!\big(\max(s_{\mathrm{bge}}(r),\, 0.68 s_{\mathrm{bge}}(r) + 0.32 s_{\mathrm{lex}}(r))\cdot(1 - \Omega_{\mathrm{meta}}(r))\big)$.

\textbf{Directional role orientation.} Hierarchical KG predicates organize semantics into domain, subject-type, and object-role segments. Forward traversal $u \to v$ along $(u, r, v)$ exposes the object role, whereas inverse traversal $v \to u$ exposes the subject type. Stage~I computes a directional Hop-1 prior $\alpha_1(u, e, v) = \delta_{\mathrm{dir}}(u, e, v)\,\alpha_0(r)$ ($\delta_{\mathrm{dir}} \in \{1, 0.30, 0.28, 0.12\}$; Eq.~S3) that preserves aligned role traversals while discounting unqueried parent pointers and inverse seed-role echoes.

\textbf{One-hop CVT sibling lookahead ($\beta_1$).} When a seed-incident edge $e_1 = (u, r_1, v)$ enters an opaque mediator $v \in \mathcal{V}_{\mathrm{cvt}}$, $\alpha_1(u, e_1, v)$ cannot verify secondary constraints attached to $v$. Stage~I inspects the immediate neighborhood $\mathcal{N}(v)$ to compute a cached lookahead score $\beta_1(u, e_1, v) \in [0, 1]$ (Eq.~S4): on CVT nodes, $\beta_1 = \mathrm{clamp}_{[0,1]}\!\big(0.45\,\alpha_2^{\max}(v) + 0.65\,c_{\max}(v) + \Delta_{\mathrm{qual}}(v)\big)$ when secondary entity/year constraint match $c_{\max}(v) > 0$ (including $c_{\max}(v)=1$ on multi-seed joins $w \in S_q \setminus \{u\}$) and $\mathrm{clamp}_{[0,1]}\!\big(0.85\,\alpha_2^{\max}(v) + \Delta_{\mathrm{qual}}(v)\big)$ otherwise, where $\alpha_2^{\max}(v) = \max_{e_2 \in \mathcal{N}(v)} \alpha_1(v, e_2, z)$ over named neighbors $z \in \mathcal{V}_{\mathrm{named}}$ and $\Delta_{\mathrm{qual}}(v) = 0.08\,q_{\mathrm{cvt}}(v) + 0.04\,\mathbb{I}_{\mathrm{open}}(v)$ captures role/temporal qualifiers and open-ended incumbency markers. The resulting Hop-1 transition prior is:
\begin{equation}
  \pi_1(u, e_1, v) = \max\!\Big(\alpha_1(u, e_1, v),\; 0.40\,\alpha_1(u, e_1, v) + 0.60\,\beta_1(u, e_1, v)\Big).
  \label{eq:pi1}
\end{equation}

\subsection{Stage II: Stateful graph activation flow and $(H,\epsilon)$ contraction}
\label{sec:stage2}

To bound frontier growth while preserving multi-hop continuity, CAF-GMKR maintains a three-zone entity memory $\mathcal{M}_t = (M_t^{\mathrm{short}}, M_t^{\mathrm{long}}, M_t^{\mathrm{comp}})$ under per-zone cap $K$ ($K=120$ at $8\text{k}$, $160$ at $12\text{k}$): $M_t^{\mathrm{short}}$ stores newly admitted frontier entities at hop $t$ (cleared at the start of hop $t+1$), $M_t^{\mathrm{long}}$ retains persistent states surviving decay above $\theta_{\mathrm{in}}$, and $M_t^{\mathrm{comp}}$ holds sub-threshold decayed states scaled by $\gamma_{\mathrm{comp}}=0.50$. Node $v$ carries unified activation $m_t(v) = \max\!\big(M_t^{\mathrm{short}}(v), M_t^{\mathrm{long}}(v), M_t^{\mathrm{comp}}(v)\big)$, initialized at $M_0^{\mathrm{short}}(s) = M_0^{\mathrm{long}}(s) = 1.0$ for $s \in S_q$.

\textbf{Prior-modulated input and read gating.} For each transition $(u, e, v)$ at hop $t \in \{1, \dots, H\}$ from active node $u$, we extract a normalized feature vector $\mathbf{g}_t(u, e, v) \in [0,1]^7$: prior relation match $r_t$ ($\pi_1$ at $t=1$; conditional pair prior $\pi_{12}(r_1, r_2)$ at $t=2$, computed in $\mathcal{O}(1)$ from cached predicate vectors via spherical interpolation in Eq.~S5), endpoint constraint match $c_t$, path continuity $p_t = m_{t-1}(u)$, calibrated answer direction $d_t^{\mathrm{ans}} \in [0,1]$ (Eq.~S6), target-type alignment $\tau_t \in \{0,1\}$, degree-normalized hub penalty $h_v = \min(1, \deg_{G_q}(v)/D_{\max})$ ($D_{\max}=160$), and hop progress $\delta_t = t/H$. Drawing on gated memory principles from long short-term memory (LSTM) networks \citep{hochreiter1997lstm} without learned weights, deterministic input and read gates govern admission:
\begin{align}
  g_{\mathrm{in}}(\mathbf{g}_t) &= \mathrm{clamp}_{[0,1]}\!\big(0.35 r_t + 0.20 c_t + 0.20 p_t + 0.15 d_t^{\mathrm{ans}} + 0.10 \tau_t\big), \label{eq:input_gate} \\
  g_{\mathrm{read}}(m_{t-1}(u), \mathbf{g}_t) &= \mathrm{clamp}_{[0,1]}\!\big(0.40 m_{t-1}(u) + 0.25 r_t + 0.20 c_t + 0.15 p_t\big). \label{eq:read_gate}
\end{align}
Transitions failing both $g_{\mathrm{in}} < \theta_{\mathrm{in}}$ ($0.12$) and $g_{\mathrm{read}} < \theta_{\mathrm{read}}$ ($0.10$) are pruned. Admitted Hop-1 bridges are stratified by trailing predicate group $\kappa(r_1)$ ($\le 32$ per group) before writing $g_t(u,e,v) = \max(g_{\mathrm{in}}, g_{\mathrm{read}})$ to $M_1^{\mathrm{short}}$ (when $g_{\mathrm{in}} \ge \theta_{\mathrm{in}}$) and $M_1^{\mathrm{long}}$ (when $g_{\mathrm{read}} \ge \theta_{\mathrm{read}}$).

\textbf{$(H,\epsilon)$-bounded multi-feature forgetting contraction.} Additive positive terms in heuristic forget gates (e.g., $f_0 + 0.30 c_v + 0.20 m_{t-1}$) can exceed $\epsilon^{1/H}$, allowing stale hub entries to occupy finite memory slots. At the start of each hop $t$, CAF-GMKR decays existing entries in $M_{t-1}^{\mathrm{long}}$, $M_{t-1}^{\mathrm{short}}$, and $M_{t-1}^{\mathrm{comp}}$ via a unit-supremum multiplier:
\begin{align}
  \tilde{f}_t(v) &= \rho_{\max}\,\phi(v, t), \qquad \rho_{\max} = \epsilon^{1/H}, \nonumber \\
  \phi(v,t) &= \mathrm{clamp}_{[0,1]}\!\big(0.40 + 0.35 c_v + 0.25 m_{t-1}(v) - 0.25 h_v - 0.15 \delta_t\big),
  \label{eq:forget_gate}
\end{align}
where $\epsilon = 0.05$ bounds residual mass after $H$ unreinforced hops. Active entries satisfying $m \cdot \tilde{f}_t(v) \ge \theta_{\mathrm{in}}$ remain in $M_t^{\mathrm{long}}$; positive sub-threshold entries demote to $M_t^{\mathrm{comp}}$ scaled by $\gamma_{\mathrm{comp}} = 0.50$, and existing $M_{t-1}^{\mathrm{comp}}$ entries continue multiplying by $\tilde{f}_t(v)$ before per-zone top-$K$ truncation.

\begin{proposition}[Bounded $(H,\epsilon)$ unreinforced state contraction]
\label{thm:contraction}
For any horizon $H \ge 1$, target ceiling $\epsilon \in (0,1]$, demotion factor $\gamma_{\mathrm{comp}} \in (0,1]$, and per-zone cap $K \in \mathbb{Z}_+$, the memory trajectory $\{\mathcal{M}_t\}_{t=0}^H$ under Eqs.~\eqref{eq:input_gate}--\eqref{eq:forget_gate} satisfies:
\begin{enumerate}[label=(\roman*),leftmargin=1.8em]
  \item \textbf{Unit-interval and capacity invariance:} $m_t(v) \in [0,1]$ for all $v \in V_q$ and $|\mathrm{supp}(M_t^{\mathrm{short}}) \cup \mathrm{supp}(M_t^{\mathrm{long}}) \cup \mathrm{supp}(M_t^{\mathrm{comp}})| \le 3K$ at every hop $t$.
  \item \textbf{Uniform $H$-step unreinforced contraction:} Any entity $v$ with $m_{t_0}(v) \in [0,1]$ that receives no new gate write during $\{t_0+1, \dots, t_0+H\}$ satisfies, for all feature realizations in $[0,1]^4$:
  \begin{equation}
    m_{t_0 + H}(v) \;\le\; m_{t_0}(v) \prod_{k=1}^{H} \tilde{f}_{t_0+k}(v) \;\le\; m_{t_0}(v)\,\big(\epsilon^{1/H}\big)^H \;=\; \epsilon\, m_{t_0}(v).
    \label{eq:contraction_bound}
  \end{equation}
\end{enumerate}
\end{proposition}
\begin{proof}
Part~(i) follows from $\mathrm{clamp}_{[0,1]}$ closure in Eqs.~\eqref{eq:input_gate}--\eqref{eq:forget_gate}, $\gamma_{\mathrm{comp}} \in (0,1]$, and independent top-$K$ truncation on each zone. For Part~(ii), $\phi(v,t) \in [0,1]$ implies $0 \le \tilde{f}_t(v) \le \epsilon^{1/H}$ at every step. Without new writes, an entry at step $t_0+k$ either remains in $M^{\mathrm{long}}$ (multiplied by $\tilde{f}_{t_0+k}(v)$), demotes to $M^{\mathrm{comp}}$ (multiplied by $\gamma_{\mathrm{comp}}\tilde{f}_{t_0+k}(v) \le \tilde{f}_{t_0+k}(v)$), or is evicted to $0$ by top-$K$ truncation, yielding $m_{t_0+H}(v) \le m_{t_0}(v)\prod_{k=1}^H \tilde{f}_{t_0+k}(v) \le \epsilon\,m_{t_0}(v)$.
\end{proof}

\textbf{Coupled hub suppression and parameter-specific separation.} Proposition~\ref{thm:contraction} bounds unreinforced persistence; preventing high-degree hubs from being repeatedly re-ignited at later hops relies jointly on Stage~I/II write suppression ($\Omega_{\mathrm{meta}}$, directional role discount, hub feature $h_v$, and categorical value-hub filtering) and Eq.~\eqref{eq:forget_gate}. Under our locked decay ceiling $\epsilon=0.05$, Eq.~\eqref{eq:forget_gate} also induces strong multi-step separation between verified bridges ($c_v=0.9, h_v=0.05, m_0=0.8$) and unaligned saturated hubs ($c_v=0, h_v=1.0, m_0=1.0$): at locked $H=2$ ($\rho_{\max} = 0.05^{1/2} \approx 0.2236$, $\delta_1=0.5, \delta_2=1.0$), two unreinforced steps yield $\phi_{\mathrm{br}} = (0.8275, 0.5895) \Rightarrow m_2(\mathrm{br}) = 0.0195$ versus $\phi_{\mathrm{hub}} = (0.3250, 0.0182) \Rightarrow m_2(\mathrm{hub}) = 0.00030$, a $66.1\times$ retention ratio even before $\gamma_{\mathrm{comp}}$ demotion ($15.8\times$ at $H=3$).

\textbf{Serial Hop-2 expansion and Stage II $\to$ IV block scoring.} At Hop~$2$, CAF-GMKR expands exclusively from the top-$K$ retained frontier entities $v \in \mathcal{F}_1$ (ranked prior to Hop-2 decay, suppressing categorical value hubs and unqueried symmetric co-attribute bounces $u \xrightarrow{r} v \xleftarrow{r} z$). Decayed memory weight directly modulates Hop-2 gating and candidate path scoring via $v_{\mathrm{mem}}(v) = \max\!\big(m_2(v),\, 0.5\,m_1(v)\big)$: named one-hop blocks $(u \xrightarrow{e_1} v)$ receive $s(p) = \mathrm{clamp}_{[0,1]}\!\big(0.68\alpha_1 + 0.22 g_1 + 0.10 d_1^{\mathrm{ans}} - 0.06\Omega_{\mathrm{meta}}(r_1)\big)$ (discounted by $0.75$ if $v$ merely echoes a query constraint), whereas two-hop CVT chains $(u \xrightarrow{e_1} v \xrightarrow{e_2} z)$ receive:
\begin{equation}
  s(p) = \mathrm{clamp}_{[0,1]}\!\Big(0.64\,\pi_{12}(r_1, r_2) + 0.18\,g_2 + 0.18\,c_{\max}(v) + 0.06\,v_{\mathrm{mem}}(v) + \Delta_{\mathrm{qual}}^{(2)}(v)\Big),
  \label{eq:block_score}
\end{equation}
with non-CVT two-hop bridges scored analogously via $\mathrm{clamp}_{[0,1]}\!\big(\kappa_{\mathrm{br}}(0.60\pi_{12} + 0.22 g_2 + 0.12 c_{\max}(v) + 0.06 v_{\mathrm{mem}}(v))\big)$ ($\kappa_{\mathrm{br}} \in \{0.92, 0.58\}$; Eq.~S8). A lower-priority ($<0.285$) seed-connected continuation pool $\Pi_{\mathrm{rem}}$ preserves remaining facts for wide budgets.

\subsection{Stage III: Multi-parent atomic path blocks and qualifier bundling}
\label{sec:stage3}

To prevent dangling CVT identifiers and shared-prefix severing at $B_{\mathrm{in}}$, Stage~III encapsulates candidate chains into indivisible \textbf{atomic evidence blocks}. Standalone one-hop edges terminating in $\mathcal{V}_{\mathrm{cvt}}$ are forbidden. For every admitted two-hop chain $(u \xrightarrow{e_1} v \xrightarrow{e_2} z)$, if Stage~I identified a verified sibling constraint or role/temporal qualifier $e_{\mathrm{qual}}$ on $v$, CAF-GMKR bundles the ordered tuple $E_b = (e_1, e_{\mathrm{qual}}, e_2)$ as a single block $b \in \Pi$; otherwise $E_b = (e_1, e_2)$ (or $E_b = (e_1)$ for named one-hop edges). Each edge $e$ tracks its full multi-parent provenance set $\mathcal{P}(e) = \{b \in \Pi : e \in E_b\}$.

\begin{proposition}[Seed-connected atomic provenance invariance]
\label{prop:connectivity}
Let every primary block $b \in \Pi$ be a contiguous chain rooted at $S_q$ with terminal $z_b \in \mathcal{V}_{\mathrm{named}}$ (and any support block specify prerequisite anchor $v_{\mathrm{pre}}(b) \in V_q$). Under sequential block admission emitting incremental uncovered edges $\Delta E(b \mid F_{\mathrm{kept}}) = E_b \setminus F_{\mathrm{kept}}$ and admitting support blocks only when $v_{\mathrm{pre}}(b) \in V(F_{\mathrm{kept}})$, every prefix of $F_{\mathrm{kept}}$ induces an $S_q$-connected subgraph with zero dangling $\mathcal{V}_{\mathrm{cvt}}$ leaf vertices (whenever named neighbors exist in $G_q$).
\end{proposition}
\begin{proof}
By induction on admitted blocks. $F_{\mathrm{kept}} = \emptyset$ holds vacuously. Admitting primary block $b$ adds $E_b \setminus F_{\mathrm{kept}}$; because $E_b$ connects $u \in S_q$ to $z_b \in \mathcal{V}_{\mathrm{named}}$ (with optional $e_{\mathrm{qual}}$ linking internal bridge $v_1$ to named constraint $c \in \mathcal{V}_{\mathrm{named}}$), $F_{\mathrm{kept}} \cup E_b$ remains $S_q$-connected with only named leaves. Rejecting a later block $b'$ sharing $e_1 \in F_{\mathrm{kept}}$ leaves $e_1$ intact for already admitted block $b$.
\end{proof}

\subsection{Stage IV: Three-layer submodular knapsack readout and exact BPE admission}
\label{sec:stage4}

Because shared-edge deduplication ($\Delta E(b \mid F_{\mathrm{kept}})$) and full-prompt BPE tokenization are non-additive across blocks—and dynamically shrinking block costs during heap pops would violate lazy-heap upper-bound monotonicity—Stage~IV cleanly separates selection into three layers: (1) a \textbf{static-cost surrogate submodular knapsack} over the stratified primary pool $\Pi_0 \subseteq \Pi$ ($|\Pi_0| \le 220$, $\le 24$ per relation group), where each block $p \in \Pi_0$ carries its standalone positive token cost $c(p) \in \mathbb{Z}_+$ under front primacy budget $B_{\mathrm{front}} = \min\!\big(B_{\mathrm{in}},\, \max(160, \min(1{,}350, \lfloor 0.55\sum_{p \in \Pi_0} c(p)\rfloor))\big)$; (2) \textbf{subadditive shared-edge union realization}; and (3) \textbf{exact BPE prompt ceiling verification}.

From $(q, S_q, \Pi_0)$ and Stage~II/III block scores $s(p)$ ($\hat{s}_g = \max_{p \in g} s(p)$, $s_{\max} = \max_g \hat{s}_g$, $s_z^* = \max_{p \to z} s(p)$), Layer~1 constructs a leakage-free demand set $D = D_{\mathrm{rel}} \sqcup D_{\mathrm{con}} \sqcup D_{\mathrm{join}} \sqcup D_{\mathrm{qual}} \sqcup D_{\mathrm{end}}$ (exact definitions of consistency factor $\eta_p \in [0.15, 1]$ and $\mathrm{gate}_p = \mathrm{clamp}_{[0.15,1]}(s(p)/0.55)$ appear in Eq.~S9):
\begin{itemize}[leftmargin=1.6em]
  \item \textbf{Relation-group demands $D_{\mathrm{rel}}$:} Weight $v_j = 1.45\,\hat{s}_g$ for top multi-edge groups ($\hat{s}_g \ge 0.80\,s_{\max}$) and $v_j = \hat{s}_g$ otherwise, with affinity $a_{jp} = 0.25\,\eta_p$ so four consistent paths saturate a relation group.
  \item \textbf{Constraint, multi-seed join, and CVT-qualifier demands:} Weights $v_j \in \{1.35, 0.95\}$ for matched non-seed query tokens ($a_{jp} = 0.18\,\mathrm{gate}_p$), $v_j = 1.50$ per seed on multi-seed joins ($a_{jp} = 0.12$), and $v_{\mathrm{qual}} = 1.15\,s_{\max}$ ($a_{\mathrm{qual},p} = 0.25$) for verified CVT qualifiers.
  \item \textbf{Fanout-calibrated endpoint demands $D_{\mathrm{end}}$:} Each candidate answer entity $z$ receives $v_{\mathrm{end}(z)} = 2.2\,(s_z^*)^{2.4}\,\psi_{\mathrm{fan}}(z)$ ($a_{\mathrm{end}(z),p} = \min(1, \eta_p (s(p)/s_z^*)^2)$, set to $\eta_p$ if $s(p)/s_z^* \ge 0.96$), where $\psi_{\mathrm{fan}}(z) = 1$ for primary groups ($\hat{s}_g \ge 0.82\,s_{\max}$) and $(1 + 0.55\max(0, \mathrm{rank}_g(z)-1))^{-1}$ for secondary groups.
\end{itemize}

For any subset $A \subseteq \Pi_0$, we define the additive-saturation coverage utility:
\begin{equation}
  F(A) \;=\; \sum_{j \in D} v_j \min\!\Bigg(1,\; \sum_{p \in A} a_{jp}\Bigg), \qquad v_j \ge 0,\; a_{jp} \in [0,1].
  \label{eq:saturated_utility}
\end{equation}

\begin{theorem}[Submodularity and static-cost surrogate knapsack guarantee]
\label{thm:submodular}
For any $D$ with $v_j \ge 0$ and $a_{jp} \in [0,1]$, $F: 2^{\Pi_0} \to \mathbb{R}_{\ge 0}$ in Eq.~\eqref{eq:saturated_utility} is normalized, monotone non-decreasing, and submodular. Let $A^*_{\mathrm{surr}} = \arg\max_{A \subseteq \Pi_0:\, \sum_{p \in A} c(p) \le B} F(A)$ denote the global optimum of the static additive-cost surrogate knapsack over $\{p \in \Pi_0 : 0 < c(p) \le B\}$.
\begin{enumerate}[label=(\roman*),leftmargin=1.8em]
  \item \textbf{Cost-Effective Forward (CEF) twin-greedy bound:} Running Minoux lazy-heap greedy over static costs $c(p)$—skipping any popped item exceeding residual budget $B - \sum_{q \in A} c(q)$ while continuing to scan remaining feasible items—under unit gain ($\arg\max \Delta F(p \mid A)$) and density gain ($\arg\max \Delta F(p \mid A)/c(p)$), and returning $A_{\mathrm{CEF}} = \arg\max\{F(A_{\mathrm{unit}}), F(A_{\mathrm{dens}})\}$, preserves lazy upper-bound monotonicity and guarantees:
  \begin{equation}
    F(A_{\mathrm{CEF}}) \;\ge\; \frac{1}{2}\!\left(1 - \frac{1}{e}\right) F(A^*_{\mathrm{surr}}) \;\approx\; 0.3161\,F(A^*_{\mathrm{surr}}).
    \label{eq:cef_bound}
  \end{equation}
  \item \textbf{Three-seed greedy bound:} Evaluating $1$- and $2$-item subsets plus skip-enabled density-greedy extensions from all feasible $3$-item seeds guarantees $F(A_{\mathrm{Svir}}) \ge (1 - 1/e)F(A^*_{\mathrm{surr}}) \approx 0.6321\,F(A^*_{\mathrm{surr}})$.
\end{enumerate}
\end{theorem}
\begin{proof}
Each $g_j(A) = \sum_{p \in A} a_{jp}$ is modular non-decreasing and $\sigma(x) = \min(1,x)$ is non-decreasing concave, so $\sigma \circ g_j$ and its non-negative conic sum $F$ are normalized, monotone, and submodular. Because $c(p) > 0$ is static throughout selection, submodularity ensures $\Delta F(p \mid A_{t+1})/c(p) \le \Delta F(p \mid A_t)/c(p)$, keeping Minoux lazy priority queues exact \citep{minoux1978accelerated}. With oversized-item skipping, taking $\max\{F(A_{\mathrm{unit}}), F(A_{\mathrm{dens}})\}$ yields Eq.~\eqref{eq:cef_bound} \citep{leskovec2007cost}, and Part~(ii) follows from \citet{sviridenko2004note}.
\end{proof}

To diagnose continuous diminishing returns across budgets without discrete step artifacts, we characterize the exact fractional relaxation via parametric linear programming:

\begin{proposition}[Parametric LP concave envelope and monotone shadow price]
\label{prop:kkt}
Introducing auxiliary demand-coverage variables $\mathbf{y} \in [0,1]^{|D|}$, the fractional coverage relaxation over $\mathbf{x} \in [0,1]^{|\Pi_0|}$ at budget $B \ge 0$ is equivalent to the parametric linear program:
\begin{equation}
  \tilde{\Phi}(B) \;=\; \max_{\mathbf{x} \in [0,1]^{|\Pi_0|},\, \mathbf{y} \in [0,1]^{|D|}} \left\{ \sum_{j \in D} v_j y_j \;\middle|\; y_j \le \sum_{p \in \Pi_0} a_{jp} x_p\;\; (\forall j \in D),\;\; \sum_{p \in \Pi_0} c(p) x_p \le B \right\}.
  \label{eq:concave_envelope}
\end{equation}
For all $B \ge 0$, $\tilde{\Phi}(B)$ is continuous, piecewise-linear, non-decreasing, and concave on $[0, \infty)$ with $\tilde{\Phi}(B) \ge F(A^*_{\mathrm{surr}})$, and its right-derivative $\lambda_+(B) = \tilde{\Phi}'_+(B)$ equals the minimal optimal dual multiplier on the budget constraint $\sum_p c(p) x_p \le B$, satisfying $\lambda_+(B_1) \ge \lambda_+(B_2) \ge 0$ for all $0 \le B_1 < B_2$.
\end{proposition}
\begin{proof}
Every discrete $0$--$1$ solution $\mathbf{x}_A \in \{0,1\}^{|\Pi_0|}$ with $\sum_{p \in A} c(p) \le B$ is feasible in Eq.~\eqref{eq:concave_envelope} with $y_j = \min(1, \sum_{p \in A} a_{jp})$, giving $\tilde{\Phi}(B) \ge F(A^*_{\mathrm{surr}})$. By LP strong duality, $\tilde{\Phi}(B) = \min_{\lambda, \boldsymbol{\mu}, \boldsymbol{\alpha}, \boldsymbol{\beta} \ge \mathbf{0}} \big\{ \lambda B + \mathbf{1}^\top\boldsymbol{\alpha} + \mathbf{1}^\top\boldsymbol{\beta} \;\big|\; \mu_j + \beta_j \ge v_j,\; c(p)\lambda + \alpha_p \ge \sum_{j \in D} a_{jp}\mu_j \big\}$. Because $\tilde{\Phi}(B)$ is the pointwise minimum of affine functions of $B$ with slopes $\lambda \ge 0$ over a $B$-independent dual polyhedron, $\tilde{\Phi}(B)$ is piecewise-linear, continuous, non-decreasing, and concave on $[0, \infty)$ (unlike polymatroid water-filling, primal simplex bases may retract early cross-demand variables $x_p^*(B)$ at saturation breakpoints). By concave sensitivity, $\tilde{\Phi}'_+(B) = \min\{\lambda^* \ge 0 : (\lambda^*, \boldsymbol{\mu}^*, \boldsymbol{\alpha}^*, \boldsymbol{\beta}^*) \text{ optimal at } B\}$, which is non-increasing in $B$.
\end{proof}

\textbf{Primacy sequencing, deduplicated realization, and guarantee inheritance.} In Layer~2, the chosen set $A_{\mathrm{CEF}}$ is ordered into $(b_{(1)}, \dots, b_{(|A_{\mathrm{CEF}}|)})$ by greedy marginal gain density $\Delta F(b \mid S_{k-1})/c(b)$ (preserving $F(A_{\mathrm{CEF}})$ while placing highest utility-per-token blocks in Ranks \#1--\#20), followed by remaining blocks $\Pi_0 \setminus A_{\mathrm{CEF}}$ and $\Pi_{\mathrm{rem}}$, and emitted via shared-edge deduplication $\Delta E(b \mid F_{\mathrm{kept}}) = E_b \setminus F_{\mathrm{kept}}$. In Layer~3, binary-search block-prefix admission plus connectivity-safe singleton backfill enforces exact BPE compliance $T_{\mathcal{M}}(q, F^*) \le B_{\mathrm{in}}$ without severing any block. Because shared-edge union is subadditive ($|\bigcup_{p \in A_{\mathrm{CEF}}} E_p|_{\mathrm{tok}} \le \sum_{p \in A_{\mathrm{CEF}}} c(p) \le B_{\mathrm{front}}$), whenever $T_{\mathcal{M}}(q, \bigcup_{p \in A_{\mathrm{CEF}}} E_p) \le B_{\mathrm{in}}$ (holding across $8\text{k}/12\text{k}$ budgets where $B_{\mathrm{front}} \le 1{,}350$), the entire surrogate solution $A_{\mathrm{CEF}}$ is retained intact in $F^*$, and monotonicity of $F$ yields $F(F^*) \ge F(A_{\mathrm{CEF}}) \ge \frac{1}{2}(1-1/e)F(A^*_{\mathrm{surr}})$ relative to the surrogate optimum; under tighter ceilings ($B_{\mathrm{in}} < B_{\mathrm{front}}$), Layer~3 acts as an exact hard-budget safety projection.

\section{Experimental setup}
\label{sec:setup}

\subsection{Benchmarks, protocol discipline, and frozen generator}
\label{sec:datasets}

All experiments follow a strictly locked, leakage-audited evaluation protocol:
\begin{itemize}[leftmargin=1.6em]
  \item \textbf{WebQSP (reified Freebase multigraph):} Following standard Freebase KGQA protocols \citep{baek2023kaping,liu2024kelp,yih2016value}, we evaluate on the full WebQSP test split ($N = 1{,}639$: $1{,}081$ one-hop, $473$ two-hop/CVT, and $85$ unannotated-hop questions), where each question provides an identical public two-hop Freebase neighborhood $G_q$ (mean $4{,}306.0$ triples, median $4{,}415$, max $10{,}810$) and shared upstream linked topic seeds $S_q$ with zero evaluation-label leakage. All single-factor design screening and final hyperparameter freezing of CAF-GMKR occurred exclusively on a held-out $50$-query validation subset ($\text{seed}=42$), with zero access to the test split prior to freezing (hyperparameter categorization and perturbation sensitivity appear in Supplementary Tables~S7--S8).
  \item \textbf{MetaQA (binary movie KG quasi-experiment and horizon diagnostic):} To test zero-shot transfer and hop-horizon boundaries without modifying any hyperparameter of frozen CAF-GMKR ($H=2$), we evaluate on $1{,}000$-question test subsets ($\text{seed}=42$) across MetaQA one-hop, two-hop, and three-hop splits \citep{zhang2018metaqa} ($N=3{,}000$ total) over a $134{,}741$-triple binary movie KG ($\mathcal{V}_{\mathrm{cvt}} = \emptyset$).
  \item \textbf{Frozen local SLMs, cross-family parity, and serving throughput:} Reflecting institutional on-premise privacy deployments, our primary cohort uses locally hosted 5-bit quantized 27B instruction-tuned Qwen3 weights \citep{yang2025qwen3} ($248\text{k}$ BPE vocabulary) served on an NVIDIA GeForce RTX 3090 GPU ($24\,\text{GB}$ VRAM, FlashAttention enabled) in deterministic non-reasoning greedy mode ($\text{temperature}=0.0$, $\text{top-}p=1.0$, $\text{seed}=42$, $B_{\mathrm{out}}=512$, zero retries), achieving $1{,}149.1\,\text{tokens/s}$ prefill and $32.0\,\text{tokens/s}$ decode throughput across five exact BPE input ceilings ($1{,}024$, $2{,}048$, $4{,}096$, $8{,}000$, and $12{,}000$ tokens) plus soft $4\text{k}/6\text{k}$ evidence targets. To test cross-scale and cross-family generalization across distinct BPE tokenizers, we additionally evaluate identically quantized 5-bit Qwen3-8B ($151\text{k}$ BPE vocabulary) and Meta Llama-3.1-8B-Instruct \citep{grattafiori2024llama3} ($128\text{k}$ tiktoken BPE vocabulary) under their native BPE ceilings. All dense retrievers (Frozen BGE, KELP, Residual-Guided Retrieval, and CAF-GMKR) share the exact same frozen BGE-base-en-v1.5 encoder \citep{xiao2024cpack} on an RTX 3090 GPU with $\text{batch size}=256$ and a $10^6$-entry embedding cache.
\end{itemize}

\subsection{Compared training-free paradigms and metrics}
\label{sec:baselines}

Table~\ref{tab:taxonomy} summarizes all ten single-step paradigms evaluated end-to-end under identical candidate subgraphs $G_q$, prompt templates, and exact BPE token accounting; in addition, we benchmark a controlled multi-step iterative Think-on-Graph agent ($W=3, D=2$; \citealp{sun2024tog}) equipped with identical $G_q$, $S_q$, and one-hop CVT neighbor previews across all three local SLMs (complete four-decimal numerical tables appear in Supplementary Material Tables~S1--S10).

\begin{table}[t!]
  \centering
  \caption{Taxonomy of the ten training-free, single-step KGQA paradigms evaluated under identical subgraphs and exact BPE ceilings.}
  \label{tab:taxonomy}
  \footnotesize
  \setlength{\tabcolsep}{4.8pt}
  \renewcommand{\arraystretch}{1.15}
  \resizebox{\textwidth}{!}{%
  \begin{tabular}{llcccc}
    \toprule
    \textbf{Paradigm} & \textbf{Core Retrieval \& Scoring Mechanism} & \textbf{Selection Unit} & \textbf{Stateful} & \textbf{CVT Lock} & \textbf{Budget Allocation} \\
    \midrule
    No-Knowledge & Closed-book parametric SLM control & $\emptyset$ & -- & -- & -- \\
    KAPING \citep{baek2023kaping} & 2-hop verbalized triples + MPNet-base-v2 cosine & Flat triple & No & No & Heuristic top-$k$ \\
    Okapi BM25 \citep{robertson2009probabilistic} & Exact flat-token BM25 ($k_1=1.2, b=0.75$) & Flat triple & No & No & Heuristic top-$k$ \\
    Frozen BGE \citep{xiao2024cpack} & Query-prefixed BGE-base-en-v1.5 triple cosine & Flat triple & No & No & Heuristic top-$k$ \\
    KELP \citep{liu2024kelp} & 1/2-hop BGE path cosine + $(k_1, k_2, \gamma)$ coverage & Path block & No & No & Coverage rule \\
    HippoRAG-PPR \citep{jimenezgutierrez2024hipporag} & Specificity-reset converged PPR ($\alpha=0.5$) & Walk triple & Stationary & No & Node-flux top-$k$ \\
    BM25+MMR \citep{carbonell1998mmr} & Normalized BM25 + token Jaccard MMR ($\lambda=0.7$) & Flat triple & No & No & Marginal diversity \\
    BM25 + Path-Block & BM25 candidate pool + rule-based atomic path blocks & Path block & No & No & Heuristic order \\
    Residual-Guided \citep{sei2026residual} & Multi-hop vector residual ($w_{\mathrm{res}}{=}0.3, w_q{=}0.5, w_{\mathrm{type}}{=}0.2$) & Path block & Vector cov. & No & Hop quota $[15,9,5,2]$ \\
    \midrule
    \textbf{CAF-GMKR (Ours)} & \textbf{Hybrid prior + $\beta_1$ lookahead + $(H,\epsilon)$ gated flow} & \textbf{Atomic CVT block} & \textbf{3-Zone $(H,\epsilon)$} & \textbf{Yes} & \textbf{Surrogate CEF + BPE} \\
    \bottomrule
  \end{tabular}%
  }
\end{table}

All metrics are computed over the full planned denominator ($N=1{,}639$ on WebQSP, partitioned by ground-truth shortest chain into $n=1{,}081$ one-hop and $n=473$ two-hop; $N=1{,}000$ per hop on MetaQA; any transient inference timeout is retained unedited as $0.0$). Downstream QA is measured via macro \textbf{Set F1} (primary metric), \textbf{Hits@1}, and set \textbf{exact match (EM)}, stratified into one-hop and two-hop cohorts. Structured IR quality is measured via \textbf{answer entity recall (AER)}, shortest-chain \textbf{gold path recall (GPR)}, top-20 primacy recall (\textbf{Ans@20}), mean \textbf{First Answer Fact Rank}, the \textbf{empirical cumulative distribution function (ECDF)} $P(\mathrm{First\ Rank} \le k)$, and \textbf{Seed-Connected Fact Rate}. Every head-to-head claim reports $10{,}000$-resample paired bootstrap $95\%$ confidence intervals ($\text{seed}=42$), query-level Win/Tie/Loss counts, and two-sided paired $p$-values.

\section{Results and analysis}
\label{sec:results}

\subsection{Ten-method effectiveness and Pareto efficiency under exact BPE ceilings}
\label{sec:rq1}

\begin{figure}[t!]
  \centering
  \includegraphics[width=\textwidth]{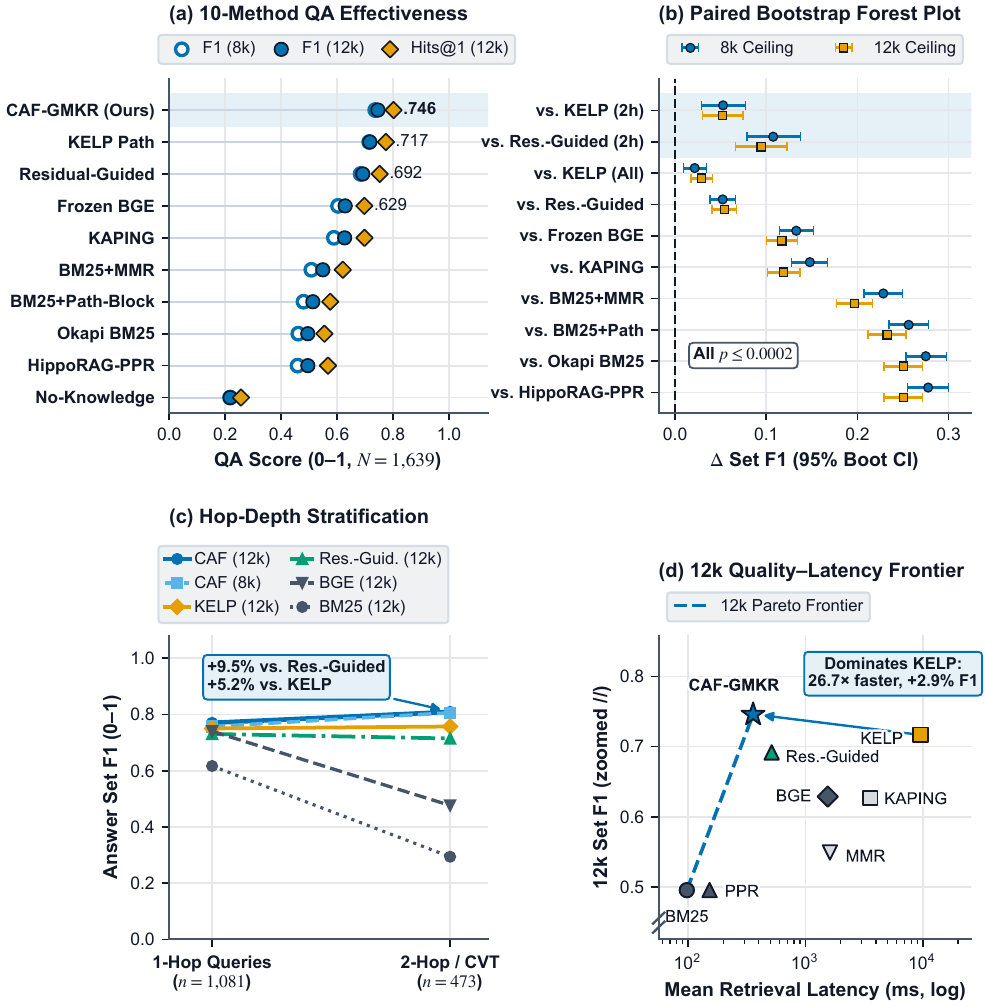}
  \caption{Ten-method evaluation on WebQSP ($N=1{,}639$): (a) Set F1 and Hits@1 under exact $8\text{k}$/$12\text{k}$ ceilings, (b) paired bootstrap $95\%$ CIs for $\Delta\text{Set F1}$, (c) hop-depth stratification, and (d) $12\text{k}$ quality--latency frontier (double-slash mark indicates zoomed vertical axis).}
  \label{fig:main_perf}
\end{figure}

CAF-GMKR achieves the highest QA accuracy across every metric and exact token ceiling on the WebQSP test split (Fig.~\ref{fig:main_perf}; Supplementary Tables~S1--S2). Under the $8{,}000$-token BPE ceiling, CAF-GMKR attains \textbf{$0.7362$ Set F1}, \textbf{$0.7913$ Hits@1}, and \textbf{$0.6181$ EM} with zero budget violations ($\text{mean/max prompt tokens} = 7{,}627.8 / 8{,}000$). Expanding the ceiling to $12{,}000$ tokens elevates CAF-GMKR to \textbf{$0.7458$ Set F1}, \textbf{$0.8017$ Hits@1}, and \textbf{$0.6260$ EM} ($\text{mean/max} = 11{,}073.8 / 12{,}000$, $0/1{,}639$ overflows). Paired bootstrap inference (Fig.~\ref{fig:main_perf}b) confirms statistically significant improvements over both leading multi-hop challengers:
\begin{itemize}[leftmargin=1.6em]
  \item \textbf{Versus KELP path selection ($0.7147$ at $8\text{k}$, $0.7170$ at $12\text{k}$):} CAF-GMKR gains \textbf{$\Delta\text{Set F1} = +0.0215$ ($95\%$ CI $[+0.0088, +0.0341]$, $\text{W/T/L}=212/1302/125$, $p=0.0002$)} at $8\text{k}$ and \textbf{$+0.0288$ ($[+0.0173, +0.0408]$, $201/1331/107$, $p<0.0001$)} at $12\text{k}$, with $+3.36\%$ and $+3.42\%$ EM gains ($p \le 0.0002$) while consuming fewer average tokens at $12\text{k}$ ($11{,}073.8$ vs.\ $11{,}215.2$).
  \item \textbf{Versus Residual-Guided Retrieval ($0.6841$ at $8\text{k}$, $0.6918$ at $12\text{k}$):} CAF-GMKR outperforms Residual-Guided Retrieval by \textbf{$\Delta\text{Set F1} = +0.0522$ ($[+0.0383, +0.0663]$, $249/1283/107$, $p<0.0001$)} at $8\text{k}$ and \textbf{$+0.0540$ ($[+0.0406, +0.0676]$, $248/1289/102$, $p<0.0001$)} at $12\text{k}$, alongside $+5.25\%$ and $+5.43\%$ EM improvements ($p<0.0001$).
\end{itemize}

Hop-depth stratification over the full planned cohorts ($n=1{,}081$ one-hop, $n=473$ two-hop; Fig.~\ref{fig:main_perf}c) explains the magnitude of these margins. Flat dense (Frozen BGE) and KAPING retrievers perform competitively on one-hop attributes ($0.7313$--$0.7497$) but suffer severe degradation on two-hop/CVT questions ($0.4090$ and $0.3534$ at $8\text{k}$). Residual-Guided Retrieval substantially improves two-hop Set F1 to $0.6987$ at $8\text{k}$ ($0.7047$ conditional on $469$ non-timeout responses) and $0.7148$ at $12\text{k}$, yet still trails KELP ($0.7537$ and $0.7574$) because linear query-vector subtraction lacks mediator lookahead. CAF-GMKR advances two-hop Set F1 to \textbf{$0.8063$ ($8\text{k}$) and $0.8093$ ($12\text{k}$)}, exceeding Residual-Guided Retrieval by \textbf{$+10.76$ points ($[+0.0788, +0.1373], p<0.0001$; $+10.16$ points conditional)} and KELP by \textbf{$+5.26$ points ($p<0.0001$)} at $8\text{k}$. Because KELP encodes thousands of entity-specific path strings per query ($\mathcal{O}(|P_q|)$) whereas CAF-GMKR encodes only unique reachable predicates ($\mathcal{O}(|\mathcal{R}_{\le H}|)$) under identical GPU batching ($\text{batch size}=256$), CAF-GMKR occupies the dominant corner of the $12\text{k}$ quality--latency frontier ($357.5\,\text{ms}$, a \textbf{$26.7\times$ retrieval speedup over KELP's $9{,}550.3\,\text{ms}$} and $1.44\times$ over Residual-Guided Retrieval's $514.7\,\text{ms}$; Fig.~\ref{fig:main_perf}d), cutting total $12\text{k}$ end-to-end serving latency (retrieval plus 27B prefill and decoding; Table~S7) from $19.9\,\text{s}$ (KELP) to $10.6\,\text{s}$ ($7.9\,\text{s}$ at $8\text{k}$).

\subsection{Primacy exposure, tight-budget scaling, and cross-family generalization}
\label{sec:rq2}

\begin{figure}[!htbp]
  \centering
  \includegraphics[width=\textwidth,height=0.76\textheight,keepaspectratio]{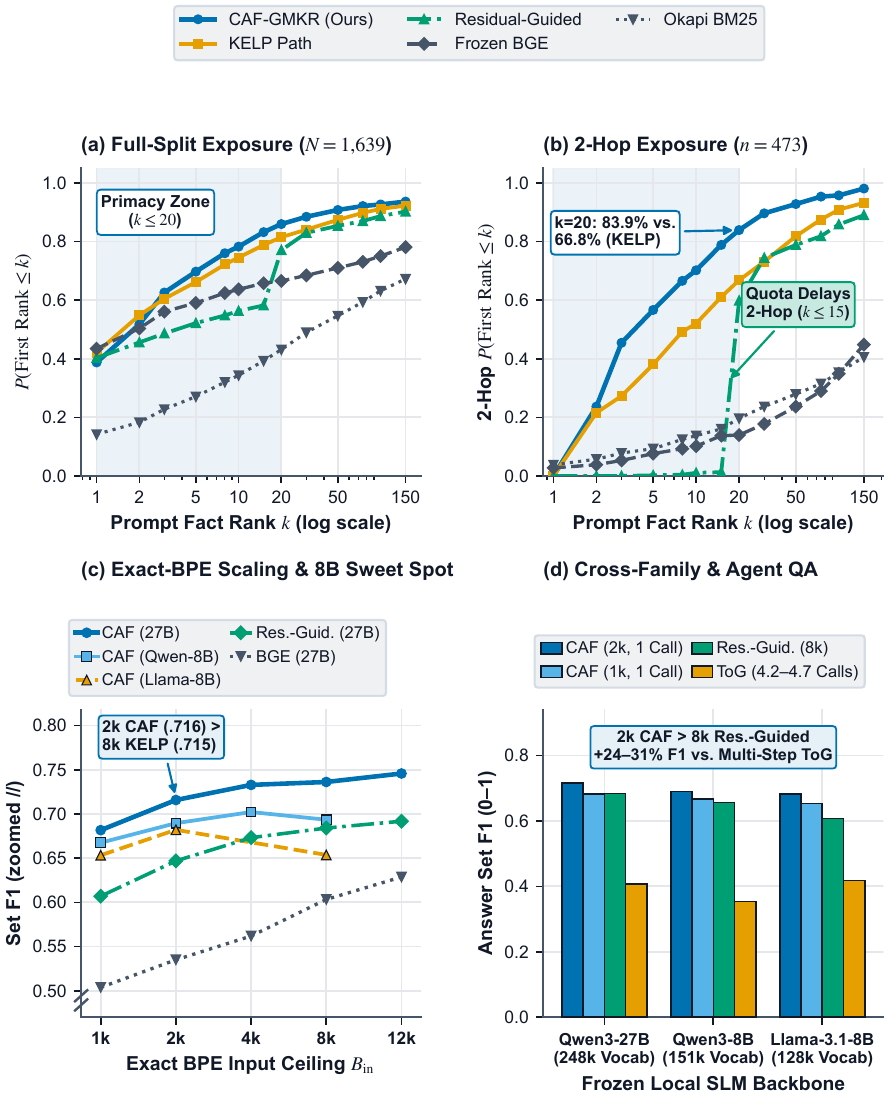}
  \caption{Primacy exposure, exact-BPE scaling, and cross-backbone evaluation on WebQSP ($N=1{,}639$): (a) full-split and (b) two-hop ($n=473$) First Answer Rank ECDFs at $8\text{k}$, (c) exact-BPE scaling ($1\text{k}$--$12\text{k}$) and 8B sweet spots (double-slash mark indicates zoomed vertical axis), and (d) cross-family and iterative Think-on-Graph (ToG) QA comparison.}
  \label{fig:exposure}
\end{figure}

Analyzing the ECDF of the First Answer Fact Rank (Fig.~\ref{fig:exposure}a--b) reveals the retrieval-positioning mechanism behind our QA gains. Across the full test split (Fig.~\ref{fig:exposure}a), flat BGE places trivial one-hop facts at Rank~$1$ ($43.4\%$) but stalls at $66.6\%$ by Rank~$20$, whereas CAF-GMKR overtakes all methods by Rank~$3$ ($62.6\%$) and reaches $86.0\%$ by Rank~$20$ (mean First Answer Rank $8.61$, compared to $11.52$ for KELP, $13.97$ for Residual-Guided Retrieval, and $20.25$ for BGE).

On two-hop queries (Fig.~\ref{fig:exposure}b), the ECDF uncovers a striking structural limitation of fixed per-hop quotas in Residual-Guided Retrieval \citep{sei2026residual}: because that method emits up to $15$ one-hop paths before serializing multi-hop paths, its two-hop answer exposure remains near zero through Rank~$15$ ($1.3\%$) before jumping to $59.8\%$ at Rank~$20$. In contrast, CAF-GMKR evaluates one-hop and two-hop atomic blocks on a unified cost-normalized submodular scale, surging to \textbf{$45.5\%$ by Rank~$3$, $70.2\%$ by Rank~$10$, and $83.9\%$ by Rank~$20$} ($+17.1$ points over KELP and $+24.1$ points over Residual-Guided Retrieval). Concentrating complete chains into early prompt slots directly counteracts mid-context attention dilution \citep{liu2024lost}.

\textbf{Exact tight-to-wide BPE scaling ($1\text{k}$--$12\text{k}$).} Sweeping exact BPE ceilings across $1{,}024$, $2{,}048$, $4{,}096$, $8{,}000$, and $12{,}000$ tokens on 27B Qwen3 (Fig.~\ref{fig:exposure}c; Supplementary Table~S9; soft $4\text{k}/6\text{k}$ operating points in Table~S3) confirms monotonic scaling with zero hard-budget overflows across all five CAF-GMKR runs ($0.6817 \to 0.7158 \to 0.7329 \to 0.7362 \to 0.7458$ Set F1). At every tight ceiling, CAF-GMKR significantly outperforms Residual-Guided Retrieval ($\mathbf{+0.0747}$ at $1\text{k}$, $\mathbf{+0.0689}$ at $2\text{k}$, $\mathbf{+0.0597}$ at $4\text{k}$; all $p<0.0001$, with $+12.18$ to $+19.05$ points on two-hop queries), Frozen BGE ($+0.1779$, $+0.1808$, and $+0.1710$; all $p<0.0001$), and Okapi BM25 ($+0.3849$, $+0.3527$, and $+0.3212$; all $p<0.0001$). Notably, CAF-GMKR at $1{,}024$ tokens ($1{,}006.8$ mean tokens, $1.8\,\text{s}$ end-to-end latency, $0.6817$ F1) already matches Residual-Guided Retrieval at $8{,}000$ tokens ($0.6841$ F1); at $2{,}048$ tokens ($2{,}019.9$ mean tokens, $2.8\,\text{s}$ end-to-end), CAF-GMKR ($0.7158$ F1, $0.7600$ two-hop F1) already surpasses KELP at $8{,}000$ tokens ($0.7147$ F1, $0.7537$ two-hop F1) using $3.7\times$ fewer tokens; and at $4{,}096$ tokens ($0.7329$ F1), it retains $99.6\%$ of its $8{,}000$-token accuracy at half the context budget.

\textbf{Cross-scale/cross-family 8B sweet spot and iterative agent comparison.} Evaluating Qwen3-8B and non-Qwen Llama-3.1-8B-Instruct (Fig.~\ref{fig:exposure}c--d; Supplementary Table~S10) demonstrates both tokenizer-agnostic generalization and a critical scale-dependent phenomenon. Across both 8B backbones ($0/1{,}639$ overflows on all CAF-GMKR and Llama-3.1-8B runs), CAF-GMKR significantly surpasses Residual-Guided Retrieval, Frozen BGE, and Okapi BM25 ($p<0.0001$; e.g., $+3.73\%$ and $+4.58\%$ over Residual-Guided Retrieval at $8\text{k}$, and $+6.06\%$ [$+13.07\%$ two-hop] on Llama-3.1-8B at $2\text{k}$). Crucially, whereas 27B rises monotonically through $12\text{k}$, \textbf{both 8B SLMs peak at tight $2\text{k}$--$4\text{k}$ ceilings and degrade significantly at $8\text{k}$}: Qwen3-8B peaks at $4{,}096$ tokens (\textbf{$0.7022$ vs.\ $0.6935$ at $8\text{k}$: $\Delta\text{F1} = +0.0087$, $[+0.0005, +0.0169]$, $p=0.0374$}), and Llama-3.1-8B peaks at $2{,}048$ tokens (\textbf{$0.6821$ vs.\ $0.6537$ at $8\text{k}$: $\Delta\text{F1} = +0.0284$, $[+0.0163, +0.0404]$, $p<0.0001$}), as wide $8\text{k}$ prompts induce mid-context dilution and verbose entity-list enumeration that hits $B_{\mathrm{out}}=512$ ($26 \to 36$ truncated outputs on Qwen3-8B; $4 \to 68$ on Llama-3.1-8B). Consequently, single-call $2\text{k}$ CAF-GMKR exceeds $8\text{k}$ Residual-Guided Retrieval across all three backbones (Fig.~\ref{fig:exposure}d). Furthermore, compared with multi-step iterative Think-on-Graph ($W=3, D=2$; $4.17$--$4.69$ calls, $1{,}645$--$1{,}913$ cumulative tokens, and $3.99$--$9.11\,\text{s}$ latency per query), single-call $1\text{k}$ CAF-GMKR gains \textbf{$+27.41$ ($27\text{B}$), $+31.31$ (Qwen3-8B), and $+23.53$ (Llama-3.1-8B) Set F1 points ($p<0.0001$)}, because local 8B--27B agents irreversibly prune multi-hop CVT branches during greedy beam steps ($0.348$--$0.444$ AER vs.\ $0.797$--$0.799$).

\subsection{Causal ablations and cross-dataset reification quasi-experiment}
\label{sec:rq3}

\begin{figure}[!htbp]
  \centering
  \includegraphics[width=\textwidth,height=0.76\textheight,keepaspectratio]{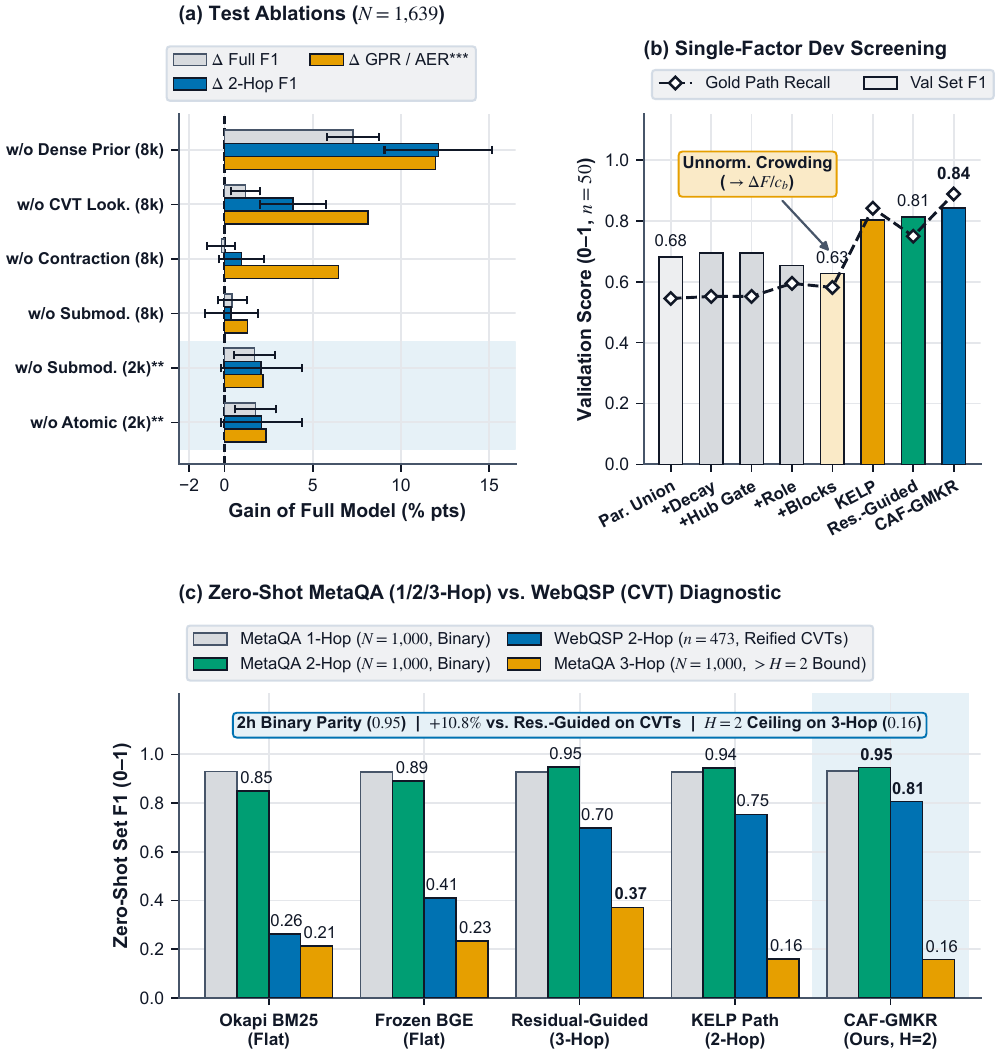}
  \caption{Causal attribution and external transfer: (a) test-split ablations across $8\text{k}$ wide and $2\text{k}$ tight BPE ceilings ($N=1{,}639$, $95\%$ CIs; $^{**}p<0.003$ on Full F1, $^{***}p<0.0001$ on GPR/AER), (b) validation progression ($n=50$), and (c) zero-shot MetaQA (1/2/3-hop) versus WebQSP (CVT) diagnostic.}
  \label{fig:ablation}
\end{figure}

Leave-one-out test ablations ($N=1{,}639$; Fig.~\ref{fig:ablation}a and Supplementary Tables~S4, S9, and S10) separate candidate-discovery effects from wide- versus tight-budget readout effects:
\begin{enumerate}[leftmargin=1.8em,label=(\arabic*)]
  \item \textbf{Hybrid dense hop prior and CVT lookahead drive multi-hop QA.} Removing frozen BGE predicate priors ($0.6635$ F1) reduces Full Set F1 by \textbf{$-7.27$ points ($p<0.0001$)} and Two-Hop Set F1 by \textbf{$-12.12$ points ($0.8063 \to 0.6851, p<0.0001$)}. Disabling $\beta_1$ CVT lookahead and sibling qualifier bundling ($0.7243$ F1) reduces Full Set F1 by \textbf{$-1.19$ points ($p=0.0036$)}, Two-Hop Set F1 by \textbf{$-3.88$ points ($0.8063 \to 0.7676, p<0.0001$)}, and Two-Hop GPR by \textbf{$-8.15$ points ($p<0.0001$)}.
  \item \textbf{Stateful $(H,\epsilon)$ forgetting elevates two-hop chain recall.} Replacing three-zone $(H,\epsilon)$ memory with an equal-width stateless frontier ($0.7380$ F1; $0.7967$ two-hop F1) confirms that stateful contraction improves \textbf{Two-Hop GPR by $+6.46$ points ($[+0.0379, +0.0911], p<0.0001$)} and saves $160$ tokens per query, while leaving overall Set F1 statistically indistinguishable ($\Delta\text{F1}=-0.0018, p=0.6420$) on $\le 2$-hop WebQSP because uncontracted frontiers retain extra scattered one-hop triples.
  \item \textbf{Submodular atomic readout resolves crowding and governs tight-budget QA.} On validation screening (Fig.~\ref{fig:ablation}b), unnormalized atomic path packing dropped to $0.6274$ F1 due to one-hop crowding, whereas cost-normalized submodular selection lifted Set F1 by $+21.49$ points to $0.8423$. On the full test split, contrasting wide ($8\text{k}$) and tight ($2\text{k}$) ceilings directly tests our three-layer readout hypothesis: at $8\text{k}$ where $|\Pi_0| \le 220$ fits without primary-pool truncation, full CAF-GMKR significantly improves \textbf{AER by $+1.31\%$ ($p<0.0001$)}, \textbf{GPR by $+0.90\%$--$0.93\%$ ($p \le 0.0178$)}, and First Answer Rank ($8.61$ vs.\ $10.67$--$10.79$) with modest F1 differences ($+0.40\%$--$0.44\%, p \ge 0.29$); however, under the tight \textbf{$2{,}048$-token} ceiling on 27B where capacity competition binds, full CAF-GMKR ($0.7158$ F1, $0.8586$ AER) \textbf{significantly outperforms both heuristic path ordering ($\Delta\text{F1} = +0.0171$, $[+0.0057, +0.0289]$, $p=0.0028$; $\Delta\text{AER} = +0.0219$, $p<0.0001$) and flat triple slicing ($\Delta\text{F1} = +0.0175$, $[+0.0060, +0.0291]$, $p=0.0022$; $\Delta\text{AER} = +0.0235$, $p<0.0001$)} (Fig.~\ref{fig:ablation}a). At ultra-tight $1{,}024$ tokens, CAF-GMKR continues to boost AER across all three backbones ($+1.66\%$--$1.83\%, p \le 0.0062$) and $+1.09\%$ Hits@1 on 27B, though on uncalibrated 8B generators bundled sibling qualifiers slightly increase output verbosity, leaving raw 8B Set F1 statistically neutral relative to unbundled readout ($-0.0018$ to $-0.0105, p \ge 0.12$; Table~S10).
\end{enumerate}

\textbf{Cross-dataset reification quasi-experiment and horizon diagnostic (MetaQA 1/2/3-hop vs.\ WebQSP).} Evaluating the frozen CAF-GMKR configuration zero-shot across MetaQA one-hop ($N=1{,}000$), two-hop ($N=1{,}000$), and three-hop ($N=1{,}000$) isolates both stateless mediator blindness and the geometric boundary of the fixed $H=2$ horizon (Fig.~\ref{fig:ablation}c; Supplementary Table~S6). On MetaQA one-hop (mean $417.6$ prompt tokens, $0/5{,}000$ overflows), all five methods achieve $\approx 1.00$ recall and $0.9271$--$0.9307$ Set F1 (CAF-GMKR leads at $0.9307$ and Rank $1.29$). On MetaQA two-hop, where chains traverse binary movie relations ($\text{actor} \to \text{movie} \to \text{director}$) with zero CVT nodes ($\mathcal{V}_{\mathrm{cvt}}=\emptyset$), CAF-GMKR achieves \textbf{$0.9463$ Set F1, $0.9480$ Hits@1, and $0.8810$ EM} ($0/1{,}000$ overflows), significantly beating BM25 ($+9.67\%$ F1, $p<0.0001$), Frozen BGE ($+5.52\%$ F1, $p<0.0001$), and KELP on Exact Match ($+4.90\%$ EM, $p<0.0001$), while matching Residual-Guided Retrieval on Set F1 ($0.9463$ vs.\ $0.9487, p=0.5486$; $+1.50\%$ EM for CAF-GMKR) using $24.5\%$ fewer tokens ($1{,}231.8$ vs.\ $1{,}630.7$). Contrasting binary MetaQA two-hop parity against reified Freebase WebQSP two-hop (\textbf{$+10.76$ points Set F1 over Residual-Guided Retrieval: $0.8063$ vs.\ $0.6987$, $p<0.0001$}) isolates opaque $n$-ary CVT disambiguation as the exact structural condition where $\beta_1$ sibling lookahead and atomic qualifier bundling are indispensable. Conversely, on explicit MetaQA three-hop queries ($N=1{,}000$, $0/5{,}000$ overflows), strictly preserving frozen $H=2$ restricts both two-hop path selectors to shortcuttable instances: CAF-GMKR ($0.1578$ Set F1, $0.1405$ AER, $100\%$ seed-connected) matches two-hop KELP ($0.1605$ F1, $0.1413$ AER, $p=0.3222$), whereas three-hop Residual-Guided Retrieval reaches $0.3719$ Set F1 ($0.2732$ GPR, $p<0.0001$) and flat three-hop pool rankers (BGE $0.2331$, BM25 $0.2122$) recover disconnected leaf facts ($76.6\%$--$77.1\%$ seed-connected). Crucially, CAF-GMKR uses only $2{,}192.2 / 8{,}000$ tokens on MetaQA three-hop ($72.6\%$ unused budget slack where $\lambda_+(B) \to 0$, consuming just $2.6\,\text{s}$ total end-to-end latency), confirming that fixed horizon depth rather than token capacity limits $\ge 3$-hop recall.

\subsection{Verification of mathematical bounds and empirical node trajectories}
\label{sec:rq4}

\begin{figure}[!htbp]
  \centering
  \includegraphics[width=\textwidth,height=0.76\textheight,keepaspectratio]{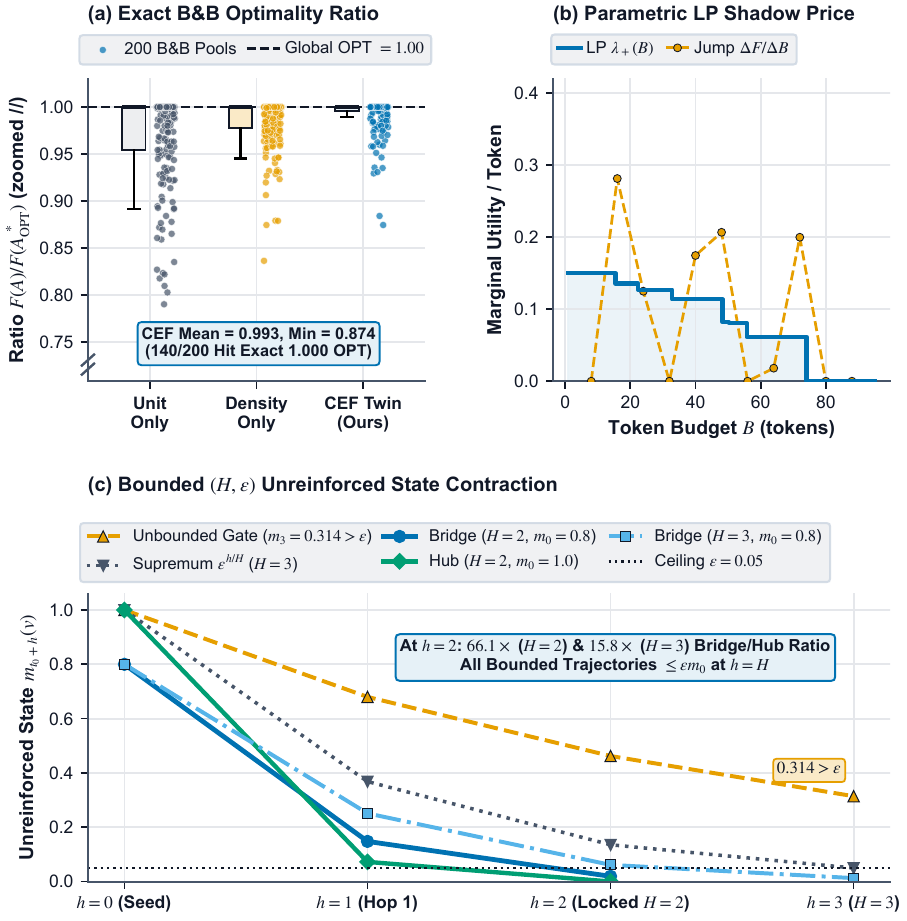}
  \caption{Numerical verification of theoretical properties: (a) branch-and-bound optimality ratios across $200$ pools (double-slash mark indicates zoomed vertical axis), (b) exact parametric-LP shadow price $\lambda_+(B)$ versus discrete jumps $\Delta F/\Delta B$, and (c) $(H,\epsilon)$ unreinforced contraction trajectories.}
  \label{fig:theory_verif}
\end{figure}

Fig.~\ref{fig:theory_verif} and empirical trace statistics verify all three mathematical properties: (1) across $200$ multi-demand surrogate knapsack pools ($|\Pi_0| \le 22$) solved to global optimality via Dantzig branch-and-bound (Fig.~\ref{fig:theory_verif}a), standalone unit greedy drops to $0.790\,\mathrm{OPT}$ and standalone density greedy drops to $0.837\,\mathrm{OPT}$, whereas CEF twin-greedy selection attains the exact $1.000\,\mathrm{OPT}$ global optimum on $70.0\%$ ($140/200$) of instances with a \textbf{mean ratio of $0.993$ and minimum of $0.874$}, far exceeding the $0.316$ and $0.632$ worst-case bounds without $\mathcal{O}(|\Pi_0|^5)$ three-seed enumeration; (2) whereas indivisible multi-token path blocks induce erratic discrete $\Delta F/\Delta B$ spikes whenever a block crosses a budget threshold, the exact parametric-LP shadow price $\lambda_+(B)$ solved via dual simplex decays monotonically across basis-exchange breakpoints (Fig.~\ref{fig:theory_verif}b); and (3) whereas an unbounded additive gate violates $\epsilon=0.05$ by $6\times$ ($m_3 = 0.314$), Eq.~\eqref{eq:forget_gate} drives all unreinforced states below $\epsilon\,m_0$ at $h=H$ while achieving $66.1\times$ ($H=2$) and $15.8\times$ ($H=3$) two-step bridge-over-hub retention at $h=2$ (Fig.~\ref{fig:theory_verif}c). Empirically, across $500$ WebQSP test subgraphs ($2{,}287$ high-degree hub neighbors with $\deg_{G_q}(v) \ge 100$), Stage~II prunes or evicts $20.7\%$ of hubs at Hop~$1$ and cools the full hub cohort to mean $m_2 = 0.0095$ ($90\text{th}$ percentile $0.0149$), whereas $\beta_1$-verified CVT mediators ($n=1{,}959$) and constraint-verified low-degree named bridges ($\deg_{G_q}(v) \le 20$, $n=279$) retain $3.0\times$ ($0.0290$) and $7.9\times$ ($0.0756$) higher Hop-2 activation after a single transition.

\section{Discussion, theoretical implications, and limitations}
\label{sec:discussion}

\subsection{Theoretical and practical implications for structured IR}
Three broader principles emerge for structured RAG systems. First, \textbf{context capacity cannot substitute for primacy-aware topological ordering}: even under an exact $12{,}000$-token ceiling with a 27B generator, flat dense retrieval trails CAF-GMKR by $33.27$ points on two-hop questions, and on 8B SLMs expanding the window from $2\text{k}$--$4\text{k}$ to $8\text{k}$ actively degrades Set F1 ($p \le 0.0374$) through mid-context dilution and output-enumeration overflow. Second, \textbf{reified multigraphs demand lookahead-coupled state transitions}: our MetaQA-versus-WebQSP quasi-experiment demonstrates that while vector-residual beam search suffices on binary entity graphs, $n$-ary CVT schemas require one-hop sibling verification prior to frontier pruning. Third, \textbf{separating surrogate knapsack selection from exact BPE realization explains wide- versus tight-budget regimes}: whereas a 27B generator partially absorbs mid-prompt ordering differences when $\Pi_0$ fits intact inside $8\text{k}$, tightening the ceiling to $2{,}048$ BPE tokens exposes statistically significant QA gains ($+1.71\%$--$1.75\%$ F1, $p \le 0.0028$) from cost-normalized submodular atomic selection.

\subsection{Scope boundaries and limitations}
We note three explicit scope boundaries of this work:
\begin{enumerate}[leftmargin=1.8em,label=(\arabic*)]
  \item \textbf{Fixed two-hop horizon.} To preserve sub-second retrieval latency and strict pre-test hyperparameter freezing, CAF-GMKR fixes $H = 2$. While two hops plus three-edge CVT qualifier attachment cover $>99\%$ of answerable WebQSP chains and achieve $0.9463$ F1 on MetaQA two-hop, our MetaQA three-hop diagnostic ($0.1578$ F1 at $2{,}192.2/8{,}000$ tokens vs.\ $0.3719$ for three-hop Residual-Guided Retrieval) confirms that explicit $\ge 3$-hop chains require adaptive horizon expansion ($H \to 3$), for which simultaneous LP shadow-price exhaustion ($\lambda_+(B)=0$) and large residual budget slack ($>5{,}800$ unused tokens) provide an observable zero-leakage trigger.
  \item \textbf{Upstream topic entity linking.} Following controlled retrieval evaluation \citep{baek2023kaping,liu2024kelp}, all ten paradigms share identical upstream seed entities $S_q$; when upstream entity linking misses all topic seeds ($\approx 1.8\%$ of WebQSP test questions), seed-anchored traversal degrades to lexical fallback.
  \item \textbf{Single-step local SLM scope and 8B span calibration.} While single-call CAF-GMKR substantially outperforms iterative Think-on-Graph agents across 8B--27B local SLMs ($+23.5$--$31.3$ points at $1\text{k}$), when task-specific supervision or unconstrained frontier cloud LLM budgets are available, fine-tuned semantic parsers \citep{luo2024chatkbqa} or frontier multi-agent planners remain complementary upper-bound paradigms; moreover, lightweight output-format calibration could further align 8B generators when consuming multi-edge CVT qualifier bundles under tight budgets.
\end{enumerate}

\section{Conclusion}
\label{sec:conclusion}

This paper introduced \textbf{CAF-GMKR}, a training-free, single-step structured retrieval and evidence selection architecture for context-bounded KGQA over frozen local SLMs. By coupling directional hybrid hop priors and one-hop CVT sibling lookahead with an $(H,\epsilon)$-contracting three-zone graph memory, multi-parent atomic path-block provenance, and three-layer submodular knapsack readout under exact BPE ceilings, CAF-GMKR resolves hub diffusion, mediator collisions, and budget-boundary chain severing. Evaluations across WebQSP ($N=1{,}639$, spanning five exact BPE ceilings from $1\text{k}$ to $12\text{k}$, soft targets, and three 5-bit local backbones: Qwen3-27B, Qwen3-8B, and Llama-3.1-8B-Instruct) and zero-shot MetaQA ($N=3{,}000$ across one- to three-hop splits) establish consistent QA gains over nine single-step baselines ($p \le 0.0002$) and iterative Think-on-Graph agents ($+23.5$--$31.3$ points at $1\text{k}$), significant tight-budget readout gains ($p \le 0.0028$ at $2\text{k}$), tight $2\text{k}$--$4\text{k}$ accuracy sweet spots on 8B SLMs, $0.993\,\mathrm{OPT}$ empirical surrogate knapsack optimality, and $26.7\times$ faster $12\text{k}$ retrieval than path selection, while delineating exact $H=2$ horizon boundaries. Future work will investigate LP shadow-price-triggered adaptive horizon routing ($H \ge 3$) over heterogeneous enterprise knowledge graphs.

\section*{Acknowledgments}
This work was supported in part by the National Natural Science Foundation of China under Grant 62601365 and in part by the Nanjing Institute of Technology Research Fund General Program under Grant CKJA202307.

\section*{Ethics statement}
This study evaluates algorithmic information retrieval methods exclusively over publicly available, non-personal encyclopedic and movie knowledge graph benchmarks (WebQSP and MetaQA). No human participants, animal subjects, personally identifiable information, or institutional review board protocols were involved.

\section*{Declaration of competing interest}
The authors declare that they have no known competing financial interests or personal relationships that could have appeared to influence the work reported in this paper.

\section*{Data availability}
WebQSP and MetaQA are publicly available benchmarks. Complete algebraic specifications, evaluation protocols, and four-decimal numerical tables are provided in the Supplementary Material; reproduction code and scripts will be made available upon request.

\bibliographystyle{elsarticle-harv}
\bibliography{references}

\begin{thebibliography}{44}
\expandafter\ifx\csname natexlab\endcsname\relax\def\natexlab#1{#1}\fi
\providecommand{\url}[1]{\texttt{#1}}
\providecommand{\href}[2]{#2}
\providecommand{\path}[1]{#1}
\providecommand{\DOIprefix}{doi:}
\providecommand{\ArXivprefix}{arXiv:}
\providecommand{\URLprefix}{URL: }
\providecommand{\Pubmedprefix}{pmid:}
\providecommand{\doi}[1]{\href{http://dx.doi.org/#1}{\path{#1}}}
\providecommand{\Pubmed}[1]{\href{pmid:#1}{\path{#1}}}
\providecommand{\bibinfo}[2]{#2}
\ifx\xfnm\relax \def\xfnm[#1]{\unskip,\space#1}\fi
\bibitem[{Baek et~al.(2023)Baek, Aji and Saffari}]{baek2023kaping}
\bibinfo{author}{Baek, J.}, \bibinfo{author}{Aji, A.F.},
  \bibinfo{author}{Saffari, A.}, \bibinfo{year}{2023}.
\newblock \bibinfo{title}{Knowledge-augmented language model prompting for
  zero-shot knowledge graph question answering}, in:
  \bibinfo{booktitle}{Proceedings of the 1st Workshop on Natural Language
  Reasoning and Structured Explanations}, \bibinfo{publisher}{Association for
  Computational Linguistics}, \bibinfo{address}{Toronto, Canada}. pp.
  \bibinfo{pages}{78--106}.
\newblock \DOIprefix\doi{10.18653/v1/2023.nlrse-1.7}.
\bibitem[{Bollacker et~al.(2008)Bollacker, Evans, Paritosh, Sturge and
  Taylor}]{bollacker2008freebase}
\bibinfo{author}{Bollacker, K.}, \bibinfo{author}{Evans, C.},
  \bibinfo{author}{Paritosh, P.}, \bibinfo{author}{Sturge, T.},
  \bibinfo{author}{Taylor, J.}, \bibinfo{year}{2008}.
\newblock \bibinfo{title}{Freebase: A collaboratively created graph database
  for structuring human knowledge}, in: \bibinfo{booktitle}{Proceedings of the
  2008 ACM SIGMOD International Conference on Management of Data},
  \bibinfo{publisher}{ACM}. pp. \bibinfo{pages}{1247--1250}.
\newblock \DOIprefix\doi{10.1145/1376616.1376746}.
\bibitem[{Carbonell and Goldstein(1998)}]{carbonell1998mmr}
\bibinfo{author}{Carbonell, J.}, \bibinfo{author}{Goldstein, J.},
  \bibinfo{year}{1998}.
\newblock \bibinfo{title}{The use of {MMR}, diversity-based reranking for
  reordering documents and producing summaries}, in:
  \bibinfo{booktitle}{Proceedings of the 21st Annual International ACM SIGIR
  Conference on Research and Development in Information Retrieval},
  \bibinfo{publisher}{ACM}. pp. \bibinfo{pages}{335--336}.
\newblock \DOIprefix\doi{10.1145/290941.291025}.
\bibitem[{Edge et~al.(2024)Edge, Trinh, Cheng, Bradley, Chao, Mody, Truitt,
  Metropolitansky, Osazuwa~Ness and Larson}]{edge2024graphrag}
\bibinfo{author}{Edge, D.}, \bibinfo{author}{Trinh, H.},
  \bibinfo{author}{Cheng, N.}, \bibinfo{author}{Bradley, J.},
  \bibinfo{author}{Chao, A.}, \bibinfo{author}{Mody, A.},
  \bibinfo{author}{Truitt, S.}, \bibinfo{author}{Metropolitansky, D.},
  \bibinfo{author}{Osazuwa~Ness, R.}, \bibinfo{author}{Larson, J.},
  \bibinfo{year}{2024}.
\newblock \bibinfo{title}{From local to global: A {GraphRAG} approach to
  query-focused summarization}.
\newblock \bibinfo{journal}{arXiv preprint arXiv:2404.16130}
  \DOIprefix\doi{10.48550/arXiv.2404.16130}.
\bibitem[{Gao et~al.(2024)Gao, Cao and Li}]{gao2024selfcp}
\bibinfo{author}{Gao, J.}, \bibinfo{author}{Cao, Z.}, \bibinfo{author}{Li, W.},
  \bibinfo{year}{2024}.
\newblock \bibinfo{title}{{SelfCP}: Compressing over-limit prompt via the
  frozen large language model itself}.
\newblock \bibinfo{journal}{Information Processing \& Management}
  \bibinfo{volume}{61}, \bibinfo{pages}{103873}.
\newblock \DOIprefix\doi{10.1016/j.ipm.2024.103873}.
\bibitem[{Gong et~al.(2026)Gong, Wei, Tao and Miao}]{gong2026enhancing}
\bibinfo{author}{Gong, C.}, \bibinfo{author}{Wei, Z.}, \bibinfo{author}{Tao,
  W.}, \bibinfo{author}{Miao, D.}, \bibinfo{year}{2026}.
\newblock \bibinfo{title}{Enhancing large language models for knowledge graph
  question answering via multi-granularity knowledge injection and structured
  reasoning path-augmented prompting}.
\newblock \bibinfo{journal}{Information Processing \& Management}
  \bibinfo{volume}{63}, \bibinfo{pages}{104614}.
\newblock \DOIprefix\doi{10.1016/j.ipm.2026.104614}.
\bibitem[{Grattafiori et~al.(2024)Grattafiori, Dubey, Jauhri, Pandey, Kadian,
  Al-Dahle, Letman, Mathur, Schelten, Vaughan et~al.}]{grattafiori2024llama3}
\bibinfo{author}{Grattafiori, A.}, \bibinfo{author}{Dubey, A.},
  \bibinfo{author}{Jauhri, A.}, \bibinfo{author}{Pandey, A.},
  \bibinfo{author}{Kadian, A.}, \bibinfo{author}{Al-Dahle, A.},
  \bibinfo{author}{Letman, A.}, \bibinfo{author}{Mathur, A.},
  \bibinfo{author}{Schelten, A.}, \bibinfo{author}{Vaughan, A.}, et~al.,
  \bibinfo{year}{2024}.
\newblock \bibinfo{title}{The {Llama 3} herd of models}.
\newblock \bibinfo{journal}{arXiv preprint arXiv:2407.21783}
  \DOIprefix\doi{10.48550/arXiv.2407.21783}.
\bibitem[{Haveliwala(2002)}]{haveliwala2002topic}
\bibinfo{author}{Haveliwala, T.H.}, \bibinfo{year}{2002}.
\newblock \bibinfo{title}{Topic-sensitive {PageRank}}, in:
  \bibinfo{booktitle}{Proceedings of the 11th International Conference on World
  Wide Web}, \bibinfo{publisher}{ACM}. pp. \bibinfo{pages}{517--526}.
\newblock \DOIprefix\doi{10.1145/511446.511513}.
\bibitem[{He et~al.(2024)He, Tian, Sun, Chawla, Laurent, LeCun, Bresson and
  Hooi}]{he2024gretriever}
\bibinfo{author}{He, X.}, \bibinfo{author}{Tian, Y.}, \bibinfo{author}{Sun,
  Y.}, \bibinfo{author}{Chawla, N.V.}, \bibinfo{author}{Laurent, T.},
  \bibinfo{author}{LeCun, Y.}, \bibinfo{author}{Bresson, X.},
  \bibinfo{author}{Hooi, B.}, \bibinfo{year}{2024}.
\newblock \bibinfo{title}{{G-Retriever}: Retrieval-augmented generation for
  textual graph understanding and question answering}, in:
  \bibinfo{booktitle}{Advances in Neural Information Processing Systems}, pp.
  \bibinfo{pages}{132876--132907}.
\bibitem[{Hochreiter and Schmidhuber(1997)}]{hochreiter1997lstm}
\bibinfo{author}{Hochreiter, S.}, \bibinfo{author}{Schmidhuber, J.},
  \bibinfo{year}{1997}.
\newblock \bibinfo{title}{Long short-term memory}.
\newblock \bibinfo{journal}{Neural Computation} \bibinfo{volume}{9},
  \bibinfo{pages}{1735--1780}.
\newblock \DOIprefix\doi{10.1162/neco.1997.9.8.1735}.
\bibitem[{Jiang et~al.(2023)Jiang, Zhou, Zhao and Wen}]{jiang2023unikgqa}
\bibinfo{author}{Jiang, J.}, \bibinfo{author}{Zhou, K.}, \bibinfo{author}{Zhao,
  W.X.}, \bibinfo{author}{Wen, J.R.}, \bibinfo{year}{2023}.
\newblock \bibinfo{title}{{UniKGQA}: Unified retrieval and reasoning for
  solving multi-hop question answering over knowledge graph}, in:
  \bibinfo{booktitle}{The Eleventh International Conference on Learning
  Representations}.
\newblock \URLprefix \url{https://openreview.net/forum?id=Z63RvyAZ2Vh}.
\bibitem[{Jim{\'e}nez~Guti{\'e}rrez et~al.(2024)Jim{\'e}nez~Guti{\'e}rrez, Shu,
  Gu, Yasunaga and Su}]{jimenezgutierrez2024hipporag}
\bibinfo{author}{Jim{\'e}nez~Guti{\'e}rrez, B.}, \bibinfo{author}{Shu, Y.},
  \bibinfo{author}{Gu, Y.}, \bibinfo{author}{Yasunaga, M.},
  \bibinfo{author}{Su, Y.}, \bibinfo{year}{2024}.
\newblock \bibinfo{title}{{HippoRAG}: Neurobiologically inspired long-term
  memory for large language models}, in: \bibinfo{booktitle}{Advances in Neural
  Information Processing Systems}, pp. \bibinfo{pages}{59532--59569}.
\bibitem[{Leskovec et~al.(2007)Leskovec, Krause, Guestrin, Faloutsos,
  VanBriesen and Glance}]{leskovec2007cost}
\bibinfo{author}{Leskovec, J.}, \bibinfo{author}{Krause, A.},
  \bibinfo{author}{Guestrin, C.}, \bibinfo{author}{Faloutsos, C.},
  \bibinfo{author}{VanBriesen, J.M.}, \bibinfo{author}{Glance, N.S.},
  \bibinfo{year}{2007}.
\newblock \bibinfo{title}{Cost-effective outbreak detection in networks}, in:
  \bibinfo{booktitle}{Proceedings of the 13th ACM SIGKDD International
  Conference on Knowledge Discovery and Data Mining}, \bibinfo{publisher}{ACM}.
  pp. \bibinfo{pages}{420--429}.
\newblock \DOIprefix\doi{10.1145/1281192.1281239}.
\bibitem[{Lewis et~al.(2020)Lewis, Perez, Piktus, Petroni, Karpukhin, Goyal,
  Kuttler, Lewis, Yih, Rockt{\"a}schel, Riedel and Kiela}]{lewis2020rag}
\bibinfo{author}{Lewis, P.}, \bibinfo{author}{Perez, E.},
  \bibinfo{author}{Piktus, A.}, \bibinfo{author}{Petroni, F.},
  \bibinfo{author}{Karpukhin, V.}, \bibinfo{author}{Goyal, N.},
  \bibinfo{author}{Kuttler, H.}, \bibinfo{author}{Lewis, M.},
  \bibinfo{author}{Yih, W.T.}, \bibinfo{author}{Rockt{\"a}schel, T.},
  \bibinfo{author}{Riedel, S.}, \bibinfo{author}{Kiela, D.},
  \bibinfo{year}{2020}.
\newblock \bibinfo{title}{Retrieval-augmented generation for
  knowledge-intensive {NLP} tasks}, in: \bibinfo{booktitle}{Advances in Neural
  Information Processing Systems}, pp. \bibinfo{pages}{9459--9474}.
\newblock \URLprefix
  \url{https://proceedings.neurips.cc/paper/2020/hash/6b493230205f780e1bc26945df7481e5-Abstract.html}.
\bibitem[{Linders and Tomczak(2025)}]{linders2025kgrag}
\bibinfo{author}{Linders, J.}, \bibinfo{author}{Tomczak, J.M.},
  \bibinfo{year}{2025}.
\newblock \bibinfo{title}{Knowledge graph-extended retrieval augmented
  generation for question answering}.
\newblock \bibinfo{journal}{Applied Intelligence} \bibinfo{volume}{55},
  \bibinfo{pages}{1102}.
\newblock \DOIprefix\doi{10.1007/s10489-025-06885-5}.
\bibitem[{Liu et~al.(2024a)Liu, Wang, Zhu, Dong and Li}]{liu2024kelp}
\bibinfo{author}{Liu, H.}, \bibinfo{author}{Wang, S.}, \bibinfo{author}{Zhu,
  Y.}, \bibinfo{author}{Dong, Y.}, \bibinfo{author}{Li, J.},
  \bibinfo{year}{2024}a.
\newblock \bibinfo{title}{Knowledge graph-enhanced large language models via
  path selection}, in: \bibinfo{booktitle}{Findings of the Association for
  Computational Linguistics: ACL 2024}, \bibinfo{publisher}{Association for
  Computational Linguistics}, \bibinfo{address}{Bangkok, Thailand}. pp.
  \bibinfo{pages}{6311--6321}.
\newblock \DOIprefix\doi{10.18653/v1/2024.findings-acl.376}.
\bibitem[{Liu et~al.(2024b)Liu, Lin, Hewitt, Paranjape, Bevilacqua, Petroni and
  Liang}]{liu2024lost}
\bibinfo{author}{Liu, N.F.}, \bibinfo{author}{Lin, K.},
  \bibinfo{author}{Hewitt, J.}, \bibinfo{author}{Paranjape, A.},
  \bibinfo{author}{Bevilacqua, M.}, \bibinfo{author}{Petroni, F.},
  \bibinfo{author}{Liang, P.}, \bibinfo{year}{2024}b.
\newblock \bibinfo{title}{Lost in the middle: How language models use long
  contexts}.
\newblock \bibinfo{journal}{Transactions of the Association for Computational
  Linguistics} \bibinfo{volume}{12}, \bibinfo{pages}{157--173}.
\newblock \DOIprefix\doi{10.1162/tacl_a_00638}.
\bibitem[{Luo et~al.(2024a)Luo, E, Tang, Peng, Guo, Zhang, Ma, Dong, Song, Lin,
  Zhu and Luu}]{luo2024chatkbqa}
\bibinfo{author}{Luo, H.}, \bibinfo{author}{E, H.}, \bibinfo{author}{Tang, Z.},
  \bibinfo{author}{Peng, S.}, \bibinfo{author}{Guo, Y.},
  \bibinfo{author}{Zhang, W.}, \bibinfo{author}{Ma, C.}, \bibinfo{author}{Dong,
  G.}, \bibinfo{author}{Song, M.}, \bibinfo{author}{Lin, W.},
  \bibinfo{author}{Zhu, Y.}, \bibinfo{author}{Luu, A.T.},
  \bibinfo{year}{2024}a.
\newblock \bibinfo{title}{{ChatKBQA}: A generate-then-retrieve framework for
  knowledge base question answering with fine-tuned large language models}, in:
  \bibinfo{booktitle}{Findings of the Association for Computational
  Linguistics: ACL 2024}, \bibinfo{publisher}{Association for Computational
  Linguistics}. pp. \bibinfo{pages}{2039--2056}.
\newblock \DOIprefix\doi{10.18653/v1/2024.findings-acl.122}.
\bibitem[{Luo et~al.(2024b)Luo, Li, Haffari and Pan}]{luo2024rog}
\bibinfo{author}{Luo, L.}, \bibinfo{author}{Li, Y.F.},
  \bibinfo{author}{Haffari, G.}, \bibinfo{author}{Pan, S.},
  \bibinfo{year}{2024}b.
\newblock \bibinfo{title}{Reasoning on graphs: Faithful and interpretable large
  language model reasoning}, in: \bibinfo{booktitle}{The Twelfth International
  Conference on Learning Representations}.
\newblock \URLprefix \url{https://openreview.net/forum?id=ZGNWW7xZ6Q}.
\bibitem[{Mavromatis and Karypis(2022)}]{mavromatis2022rearev}
\bibinfo{author}{Mavromatis, C.}, \bibinfo{author}{Karypis, G.},
  \bibinfo{year}{2022}.
\newblock \bibinfo{title}{{ReaRev}: Adaptive reasoning for question answering
  over knowledge graphs}, in: \bibinfo{booktitle}{Findings of the Association
  for Computational Linguistics: EMNLP 2022}, \bibinfo{publisher}{Association
  for Computational Linguistics}. pp. \bibinfo{pages}{2447--2458}.
\newblock \DOIprefix\doi{10.18653/v1/2022.findings-emnlp.181}.
\bibitem[{Minoux(1978)}]{minoux1978accelerated}
\bibinfo{author}{Minoux, M.}, \bibinfo{year}{1978}.
\newblock \bibinfo{title}{Accelerated greedy algorithms for maximizing
  submodular set functions}, in: \bibinfo{booktitle}{Optimization Techniques}.
  \bibinfo{publisher}{Springer}. volume~\bibinfo{volume}{7} of
  \textit{\bibinfo{series}{Lecture Notes in Control and Information Sciences}},
  pp. \bibinfo{pages}{234--243}.
\newblock \DOIprefix\doi{10.1007/BFb0006528}.
\bibitem[{Nemhauser et~al.(1978)Nemhauser, Wolsey and
  Fisher}]{nemhauser1978analysis}
\bibinfo{author}{Nemhauser, G.L.}, \bibinfo{author}{Wolsey, L.A.},
  \bibinfo{author}{Fisher, M.L.}, \bibinfo{year}{1978}.
\newblock \bibinfo{title}{An analysis of approximations for maximizing
  submodular set functions---{I}}.
\newblock \bibinfo{journal}{Mathematical Programming} \bibinfo{volume}{14},
  \bibinfo{pages}{265--294}.
\newblock \DOIprefix\doi{10.1007/BF01588971}.
\bibitem[{Pan et~al.(2024)Pan, Luo, Wang, Chen, Wang and Wu}]{pan2024roadmap}
\bibinfo{author}{Pan, S.}, \bibinfo{author}{Luo, L.}, \bibinfo{author}{Wang,
  Y.}, \bibinfo{author}{Chen, C.}, \bibinfo{author}{Wang, J.},
  \bibinfo{author}{Wu, X.}, \bibinfo{year}{2024}.
\newblock \bibinfo{title}{Unifying large language models and knowledge graphs:
  A roadmap}.
\newblock \bibinfo{journal}{IEEE Transactions on Knowledge and Data
  Engineering} \bibinfo{volume}{36}, \bibinfo{pages}{3580--3599}.
\newblock \DOIprefix\doi{10.1109/TKDE.2024.3352100}.
\bibitem[{Peng et~al.(2025)Peng, Zhu, Liu, Bo, Shi, Hong, Zhang and
  Tang}]{peng2024graphragsurvey}
\bibinfo{author}{Peng, B.}, \bibinfo{author}{Zhu, Y.}, \bibinfo{author}{Liu,
  Y.}, \bibinfo{author}{Bo, X.}, \bibinfo{author}{Shi, H.},
  \bibinfo{author}{Hong, C.}, \bibinfo{author}{Zhang, Y.},
  \bibinfo{author}{Tang, S.}, \bibinfo{year}{2025}.
\newblock \bibinfo{title}{Graph retrieval-augmented generation: A survey}.
\newblock \bibinfo{journal}{ACM Transactions on Information Systems}
  \bibinfo{volume}{44}, \bibinfo{pages}{1--52}.
\newblock \DOIprefix\doi{10.1145/3777378}.
\bibitem[{Reimers and Gurevych(2019)}]{reimers2019sentence}
\bibinfo{author}{Reimers, N.}, \bibinfo{author}{Gurevych, I.},
  \bibinfo{year}{2019}.
\newblock \bibinfo{title}{Sentence-{BERT}: Sentence embeddings using siamese
  {BERT}-networks}, in: \bibinfo{booktitle}{Proceedings of the 2019 Conference
  on Empirical Methods in Natural Language Processing and the 9th International
  Joint Conference on Natural Language Processing},
  \bibinfo{publisher}{Association for Computational Linguistics}. pp.
  \bibinfo{pages}{3980--3990}.
\newblock \DOIprefix\doi{10.18653/v1/D19-1410}.
\bibitem[{Robertson and Zaragoza(2009)}]{robertson2009probabilistic}
\bibinfo{author}{Robertson, S.}, \bibinfo{author}{Zaragoza, H.},
  \bibinfo{year}{2009}.
\newblock \bibinfo{title}{The probabilistic relevance framework: {BM25} and
  beyond}.
\newblock \bibinfo{journal}{Foundations and Trends in Information Retrieval}
  \bibinfo{volume}{3}, \bibinfo{pages}{333--389}.
\newblock \DOIprefix\doi{10.1561/1500000019}.
\bibitem[{Saxena et~al.(2020)Saxena, Tripathi and
  Talukdar}]{saxena2020improving}
\bibinfo{author}{Saxena, A.}, \bibinfo{author}{Tripathi, A.},
  \bibinfo{author}{Talukdar, P.}, \bibinfo{year}{2020}.
\newblock \bibinfo{title}{Improving multi-hop question answering over knowledge
  graphs using knowledge base embeddings}, in: \bibinfo{booktitle}{Proceedings
  of the 58th Annual Meeting of the Association for Computational Linguistics},
  \bibinfo{publisher}{Association for Computational Linguistics}. pp.
  \bibinfo{pages}{4498--4507}.
\newblock \DOIprefix\doi{10.18653/v1/2020.acl-main.412}.
\bibitem[{Sei et~al.(2026)Sei, Maurya, Kobashi and Matsuo}]{sei2026residual}
\bibinfo{author}{Sei, K.}, \bibinfo{author}{Maurya, S.K.},
  \bibinfo{author}{Kobashi, Y.}, \bibinfo{author}{Matsuo, Y.},
  \bibinfo{year}{2026}.
\newblock \bibinfo{title}{Training-free residual-guided retrieval for multi-hop
  {KGQA} with single-step {LLM} inference}, in: \bibinfo{booktitle}{Proceedings
  of the 15th International Joint Conference on Natural Language Processing and
  the 5th Conference of the Asia-Pacific Chapter of the Association for
  Computational Linguistics (Volume 2: Short Papers)}, pp.
  \bibinfo{pages}{430--442}.
\newblock \DOIprefix\doi{10.18653/2026.aacl-short.29}.
\bibitem[{Shi et~al.(2021)Shi, Cao, Hou, Li and Zhang}]{shi2021transfernet}
\bibinfo{author}{Shi, J.}, \bibinfo{author}{Cao, S.}, \bibinfo{author}{Hou,
  L.}, \bibinfo{author}{Li, J.}, \bibinfo{author}{Zhang, H.},
  \bibinfo{year}{2021}.
\newblock \bibinfo{title}{{TransferNet}: An effective and transparent framework
  for multi-hop question answering over relation graph}, in:
  \bibinfo{booktitle}{Proceedings of the 2021 Conference on Empirical Methods
  in Natural Language Processing}, \bibinfo{publisher}{Association for
  Computational Linguistics}. pp. \bibinfo{pages}{4149--4158}.
\newblock \DOIprefix\doi{10.18653/v1/2021.emnlp-main.341}.
\bibitem[{Song et~al.(2025)Song, Shen and Xia}]{song2025phrases}
\bibinfo{author}{Song, Y.}, \bibinfo{author}{Shen, X.}, \bibinfo{author}{Xia,
  R.}, \bibinfo{year}{2025}.
\newblock \bibinfo{title}{From phrases to subgraphs: Fine-grained semantic
  parsing for knowledge graph question answering}, in:
  \bibinfo{booktitle}{Findings of the Association for Computational
  Linguistics: ACL 2025}, \bibinfo{publisher}{Association for Computational
  Linguistics}, \bibinfo{address}{Vienna, Austria}. pp.
  \bibinfo{pages}{5232--5246}.
\newblock \DOIprefix\doi{10.18653/v1/2025.findings-acl.272}.
\bibitem[{Sui et~al.(2025)Sui, He, Liu, He, Wang and Hooi}]{sui2025fidelis}
\bibinfo{author}{Sui, Y.}, \bibinfo{author}{He, Y.}, \bibinfo{author}{Liu, N.},
  \bibinfo{author}{He, X.}, \bibinfo{author}{Wang, K.}, \bibinfo{author}{Hooi,
  B.}, \bibinfo{year}{2025}.
\newblock \bibinfo{title}{{FiDeLiS}: Faithful reasoning in large language
  models for knowledge graph question answering}, in:
  \bibinfo{booktitle}{Findings of the Association for Computational
  Linguistics: ACL 2025}, \bibinfo{publisher}{Association for Computational
  Linguistics}, \bibinfo{address}{Vienna, Austria}. pp.
  \bibinfo{pages}{8315--8330}.
\newblock \DOIprefix\doi{10.18653/v1/2025.findings-acl.436}.
\bibitem[{Sun et~al.(2019)Sun, Bedrax-Weiss and Cohen}]{sun2019pullnet}
\bibinfo{author}{Sun, H.}, \bibinfo{author}{Bedrax-Weiss, T.},
  \bibinfo{author}{Cohen, W.W.}, \bibinfo{year}{2019}.
\newblock \bibinfo{title}{{PullNet}: Open domain question answering with
  iterative retrieval on knowledge bases and text}, in:
  \bibinfo{booktitle}{Proceedings of the 2019 Conference on Empirical Methods
  in Natural Language Processing and the 9th International Joint Conference on
  Natural Language Processing}, \bibinfo{publisher}{Association for
  Computational Linguistics}, \bibinfo{address}{Hong Kong, China}. pp.
  \bibinfo{pages}{2380--2390}.
\newblock \DOIprefix\doi{10.18653/v1/D19-1242}.
\bibitem[{Sun et~al.(2018)Sun, Dhingra, Zaheer, Mazaitis, Salakhutdinov and
  Cohen}]{sun2018graftnet}
\bibinfo{author}{Sun, H.}, \bibinfo{author}{Dhingra, B.},
  \bibinfo{author}{Zaheer, M.}, \bibinfo{author}{Mazaitis, K.},
  \bibinfo{author}{Salakhutdinov, R.}, \bibinfo{author}{Cohen, W.W.},
  \bibinfo{year}{2018}.
\newblock \bibinfo{title}{Open domain question answering using early fusion of
  knowledge bases and text}, in: \bibinfo{booktitle}{Proceedings of the 2018
  Conference on Empirical Methods in Natural Language Processing},
  \bibinfo{publisher}{Association for Computational Linguistics},
  \bibinfo{address}{Brussels, Belgium}. pp. \bibinfo{pages}{4231--4242}.
\newblock \DOIprefix\doi{10.18653/v1/D18-1455}.
\bibitem[{Sun et~al.(2024)Sun, Xu, Tang, Wang, Lin, Gong, Ni, Shum and
  Guo}]{sun2024tog}
\bibinfo{author}{Sun, J.}, \bibinfo{author}{Xu, C.}, \bibinfo{author}{Tang,
  L.}, \bibinfo{author}{Wang, S.}, \bibinfo{author}{Lin, C.},
  \bibinfo{author}{Gong, Y.}, \bibinfo{author}{Ni, L.M.},
  \bibinfo{author}{Shum, H.Y.}, \bibinfo{author}{Guo, J.},
  \bibinfo{year}{2024}.
\newblock \bibinfo{title}{Think-on-graph: Deep and responsible reasoning of
  large language model on knowledge graph}, in: \bibinfo{booktitle}{The Twelfth
  International Conference on Learning Representations}.
\newblock \URLprefix \url{https://openreview.net/forum?id=nnVO1PvbTv}.
\bibitem[{Sviridenko(2004)}]{sviridenko2004note}
\bibinfo{author}{Sviridenko, M.}, \bibinfo{year}{2004}.
\newblock \bibinfo{title}{A note on maximizing a submodular set function
  subject to a knapsack constraint}.
\newblock \bibinfo{journal}{Operations Research Letters} \bibinfo{volume}{32},
  \bibinfo{pages}{41--43}.
\newblock \DOIprefix\doi{10.1016/S0167-6377(03)00062-2}.
\bibitem[{Wan et~al.(2025)Wan, Yu, Jiang, Fu, Jiang and Zhu}]{wan2025digest}
\bibinfo{author}{Wan, J.}, \bibinfo{author}{Yu, T.}, \bibinfo{author}{Jiang,
  K.}, \bibinfo{author}{Fu, Y.}, \bibinfo{author}{Jiang, W.},
  \bibinfo{author}{Zhu, J.}, \bibinfo{year}{2025}.
\newblock \bibinfo{title}{Digest the knowledge: Large language models empowered
  message passing for knowledge graph question answering}, in:
  \bibinfo{booktitle}{Proceedings of the 63rd Annual Meeting of the Association
  for Computational Linguistics (Volume 1: Long Papers)},
  \bibinfo{publisher}{Association for Computational Linguistics},
  \bibinfo{address}{Vienna, Austria}. pp. \bibinfo{pages}{15426--15442}.
\newblock \DOIprefix\doi{10.18653/v1/2025.acl-long.750}.
\bibitem[{Xia et~al.(2024)Xia, Luo, Zhou, Lan, Chen and Chen}]{xia2024dt4kgr}
\bibinfo{author}{Xia, Y.}, \bibinfo{author}{Luo, J.}, \bibinfo{author}{Zhou,
  G.}, \bibinfo{author}{Lan, M.}, \bibinfo{author}{Chen, X.},
  \bibinfo{author}{Chen, J.}, \bibinfo{year}{2024}.
\newblock \bibinfo{title}{{DT4KGR}: Decision transformer for fast and effective
  multi-hop reasoning over knowledge graphs}.
\newblock \bibinfo{journal}{Information Processing \& Management}
  \bibinfo{volume}{61}, \bibinfo{pages}{103648}.
\newblock \DOIprefix\doi{10.1016/j.ipm.2024.103648}.
\bibitem[{Xiao et~al.(2024)Xiao, Liu, Zhang, Muennighoff, Lian and
  Nie}]{xiao2024cpack}
\bibinfo{author}{Xiao, S.}, \bibinfo{author}{Liu, Z.}, \bibinfo{author}{Zhang,
  P.}, \bibinfo{author}{Muennighoff, N.}, \bibinfo{author}{Lian, D.},
  \bibinfo{author}{Nie, J.Y.}, \bibinfo{year}{2024}.
\newblock \bibinfo{title}{{C-Pack}: Packed resources for general {Chinese}
  embeddings}, in: \bibinfo{booktitle}{Proceedings of the 47th International
  ACM SIGIR Conference on Research and Development in Information Retrieval},
  \bibinfo{publisher}{ACM}. pp. \bibinfo{pages}{641--649}.
\newblock \DOIprefix\doi{10.1145/3626772.3657878}.
\bibitem[{Yang et~al.(2025)Yang, Li, Yang, Zhang, Hui, Zheng, Yu, Gao, Huang,
  Lv et~al.}]{yang2025qwen3}
\bibinfo{author}{Yang, A.}, \bibinfo{author}{Li, A.}, \bibinfo{author}{Yang,
  B.}, \bibinfo{author}{Zhang, B.}, \bibinfo{author}{Hui, B.},
  \bibinfo{author}{Zheng, B.}, \bibinfo{author}{Yu, B.}, \bibinfo{author}{Gao,
  C.}, \bibinfo{author}{Huang, C.}, \bibinfo{author}{Lv, C.}, et~al.,
  \bibinfo{year}{2025}.
\newblock \bibinfo{title}{{Qwen3} technical report}.
\newblock \bibinfo{journal}{arXiv preprint arXiv:2505.09388}
  \DOIprefix\doi{10.48550/arXiv.2505.09388}.
\bibitem[{Yao et~al.(2027)Yao, Tang, Wu, Cao, Sui, Song and Ji}]{yao2026urag}
\bibinfo{author}{Yao, G.}, \bibinfo{author}{Tang, Y.}, \bibinfo{author}{Wu,
  H.}, \bibinfo{author}{Cao, J.}, \bibinfo{author}{Sui, Y.},
  \bibinfo{author}{Song, D.}, \bibinfo{author}{Ji, S.}, \bibinfo{year}{2027}.
\newblock \bibinfo{title}{{U-RAG}: Utility-aware retrieval-augmented generation
  via marginal gain modeling}.
\newblock \bibinfo{journal}{Information Processing \& Management}
  \bibinfo{volume}{64}, \bibinfo{pages}{105186}.
\newblock \DOIprefix\doi{10.1016/j.ipm.2026.105186}.
\bibitem[{Yih et~al.(2016)Yih, Richardson, Meek, Chang and Suh}]{yih2016value}
\bibinfo{author}{Yih, W.T.}, \bibinfo{author}{Richardson, M.},
  \bibinfo{author}{Meek, C.}, \bibinfo{author}{Chang, M.W.},
  \bibinfo{author}{Suh, J.}, \bibinfo{year}{2016}.
\newblock \bibinfo{title}{The value of semantic parse labeling for knowledge
  base question answering}, in: \bibinfo{booktitle}{Proceedings of the 54th
  Annual Meeting of the Association for Computational Linguistics (Volume 2:
  Short Papers)}, \bibinfo{publisher}{Association for Computational
  Linguistics}, \bibinfo{address}{Berlin, Germany}. pp.
  \bibinfo{pages}{201--206}.
\newblock \DOIprefix\doi{10.18653/v1/P16-2033}.
\bibitem[{Zhang et~al.(2022)Zhang, Zhang, Yu, Tang, Tang, Li and
  Chen}]{zhang2022subgraphretrieval}
\bibinfo{author}{Zhang, J.}, \bibinfo{author}{Zhang, X.}, \bibinfo{author}{Yu,
  J.}, \bibinfo{author}{Tang, J.}, \bibinfo{author}{Tang, J.},
  \bibinfo{author}{Li, C.}, \bibinfo{author}{Chen, H.}, \bibinfo{year}{2022}.
\newblock \bibinfo{title}{Subgraph retrieval enhanced model for multi-hop
  knowledge base question answering}, in: \bibinfo{booktitle}{Proceedings of
  the 60th Annual Meeting of the Association for Computational Linguistics
  (Volume 1: Long Papers)}, \bibinfo{publisher}{Association for Computational
  Linguistics}, \bibinfo{address}{Dublin, Ireland}. pp.
  \bibinfo{pages}{5773--5784}.
\newblock \DOIprefix\doi{10.18653/v1/2022.acl-long.396}.
\bibitem[{Zhang et~al.(2018)Zhang, Dai, Kozareva, Smola and
  Song}]{zhang2018metaqa}
\bibinfo{author}{Zhang, Y.}, \bibinfo{author}{Dai, H.},
  \bibinfo{author}{Kozareva, Z.}, \bibinfo{author}{Smola, A.J.},
  \bibinfo{author}{Song, L.}, \bibinfo{year}{2018}.
\newblock \bibinfo{title}{Variational reasoning for question answering with
  knowledge graph}, in: \bibinfo{booktitle}{Proceedings of the Thirty-Second
  AAAI Conference on Artificial Intelligence}, pp. \bibinfo{pages}{6069--6076}.
\newblock \DOIprefix\doi{10.1609/aaai.v32i1.12057}.
\bibitem[{Zhu et~al.(2025)Zhu, Xie, Liu, Li and Hu}]{zhu2025kg2rag}
\bibinfo{author}{Zhu, X.}, \bibinfo{author}{Xie, Y.}, \bibinfo{author}{Liu,
  Y.}, \bibinfo{author}{Li, Y.}, \bibinfo{author}{Hu, W.},
  \bibinfo{year}{2025}.
\newblock \bibinfo{title}{Knowledge graph-guided retrieval augmented
  generation}, in: \bibinfo{booktitle}{Proceedings of the 2025 Conference of
  the Nations of the Americas Chapter of the Association for Computational
  Linguistics: Human Language Technologies (Volume 1: Long Papers)},
  \bibinfo{publisher}{Association for Computational Linguistics}. pp.
  \bibinfo{pages}{8912--8924}.
\newblock \DOIprefix\doi{10.18653/v1/2025.naacl-long.449}.

\end{thebibliography}

\clearpage
\setcounter{section}{0}
\setcounter{table}{0}
\setcounter{equation}{0}
\renewcommand{\thesection}{S\arabic{section}}
\renewcommand{\theHsection}{S\arabic{section}}
\renewcommand{\thetable}{S\arabic{table}}
\renewcommand{\theHtable}{S\arabic{table}}
\renewcommand{\theequation}{S\arabic{equation}}
\renewcommand{\theHequation}{S\arabic{equation}}
\begin{center}
  {\Large\bfseries Supplementary Material}\\[4pt]
  {\normalsize\itshape Coupled Activation Flow and Submodular Path Selection for Context-Bounded Knowledge Graph Question Answering}\\[3pt]
  {\small Yang Gao, Zuoxu Zhao, Jianshu Zhang, Xing Wang, and Lin Meng}\\[6pt]
  \rule{\textwidth}{0.5pt}
\end{center}
\vspace{4pt}

{\small
\section{Complete algebraic specification of CAF-GMKR}
\label{sec:supp_alg}

To enable standalone clean-room reimplementation without inspecting source code, Eqs.~\eqref{eq:s_lex}--\eqref{eq:s_stage4} specify all auxiliary scoring terms referenced in Section~4 of the main manuscript. Let $\mathrm{clamp}_{[a,b]}(x) = \min(b, \max(a, x))$.

\textbf{Stage I lexical segment overlap and ontology meta-relation penalty.} For a dotted KG predicate $r = \mathrm{seg}_1.\dots.\mathrm{seg}_m$, let $T_{\mathrm{full}}(r)$, $T_{\mathrm{tail2}}(r)$, and $T_{\mathrm{leaf}}(r)$ denote token sets of the full predicate, trailing two segments, and leaf segment, respectively, and let $Q_{\mathrm{act}}$ and $Q_{\mathrm{exp}}$ denote non-seed active and synonym-expanded query token sets. Lexical overlap $s_{\mathrm{lex}}(r) \in [0,1]$ and ontology meta-relation penalty $\Omega_{\mathrm{meta}}(r) \in [0,0.88]$ are:
{\small
\begin{align}
  s_{\mathrm{lex}}(r) &= \mathrm{clamp}_{[0,1]}\!\left(\max\!\left(\frac{|Q_{\mathrm{exp}}^{\mathrm{ns}} \cap T_{\mathrm{leaf}}|}{ |T_{\mathrm{leaf}}|},\; 0.70\frac{|Q_{\mathrm{exp}}^{\mathrm{ns}} \cap T_{\mathrm{tail2}}|}{|T_{\mathrm{tail2}}|} + 0.20\frac{|Q_{\mathrm{exp}} \cap T_{\mathrm{full}}|}{|T_{\mathrm{full}}|} + 0.10\,\mathbb{I}[Q_{\mathrm{act}} \cap T_{\mathrm{leaf}} \neq \emptyset]\right)\right), \nonumber \\
  \Omega_{\mathrm{meta}}(r) &= \begin{cases}
    0.45, & \text{if } r = \texttt{freebase.valuenotation.has\_no\_value}, \\
    0.88, & \text{if } r \text{ has ontology meta prefix (\texttt{type.*}, \texttt{freebase.*}, \texttt{common.image.*})}, \\
    0.15\text{--}0.30, & \text{if } r \text{ is \texttt{notable\_types}/\texttt{notable\_for}/\texttt{webpage} and queried}, \\
    0.72, & \text{if } r \text{ has unqueried topic meta prefix (\texttt{common.topic.*}, \texttt{user.*})}, \\
    0.35, & \text{if } r \text{ has moderate unit prefix (\texttt{measurement\_unit.*})};\quad 0 \text{ otherwise.}
  \end{cases}
  \label{eq:s_lex}
\end{align}
}

\textbf{Stage I seed-masked BGE similarity and base prior.} Encoding cues $(c_0 = q, c_1 = \tilde{q}, c_2, \dots)$ (weights $w_0=1, w_1=0.98, w_{\ell\ge 2}=0.92$) and verbalized unique predicates $\psi(r)$ once with frozen BGE-base-en-v1.5 yields cosine matrix $S_{r,\ell} = \langle \mathbf{u}_r, \mathbf{v}_\ell\rangle$. Suppressing seed-echo cosines when $\tilde{q} \neq q$ on non-copular queries gives:
{\small
\begin{align}
  s_{\cos}(r) &= \max\!\Big(\max(0.98 S_{r,1},\, 0.55 S_{r,1} + 0.45 S_{r,0}),\; \max_{\ell \ge 2} \min\!\big(w_\ell S_{r,\ell},\, 0.55 w_\ell S_{r,\ell} + 0.45\max(S_{r,1}, 0.35)\big)\Big), \nonumber \\
  s_{\mathrm{bge}}(r) &= \mathrm{clamp}_{[0,1]}\!\big((s_{\cos}(r) - 0.35)/0.65\big), \quad
  \alpha_0(r) = \mathrm{clamp}_{[0,1]}\!\Big(\max\!\big(s_{\mathrm{bge}},\, 0.68 s_{\mathrm{bge}} + 0.32 s_{\mathrm{lex}}\big)\big(1 - \Omega_{\mathrm{meta}}(r)\big)\Big),
  \label{eq:s_alpha0}
\end{align}
}
with copular identity queries (`who/what is ...`) additionally taking $\max$ with $0.75 s_{\mathrm{lex}}(r) + 0.25 s_{\mathrm{bge}}(r)$ when $s_{\mathrm{lex}}(r) \ge 0.45$.

\textbf{Directional Hop-1 role multiplier.} For named endpoints $u, v \in \mathcal{V}_{\mathrm{named}}$ along triple $e = (x, r, y)$ with subject-type tokens $T_{\mathrm{subj}}(r)$, object-role tokens $T_{\mathrm{obj}}(r)$, leading wh-noun tokens $W_{\mathrm{wh}}$, and non-generic relational cue tokens $R_{\mathrm{rel}}$, $\alpha_1(u, e, v) = \delta_{\mathrm{dir}}(u, e, v)\,\alpha_0(r)$ uses:
{\small
\begin{equation}
  \delta_{\mathrm{dir}}(u, e, v) = \begin{cases}
    0.28, & \text{forward } e=(u,r,v),\; T_{\mathrm{subj}} \cap W_{\mathrm{wh}} \neq \emptyset,\; T_{\mathrm{obj}} \cap (W_{\mathrm{wh}} \cup R_{\mathrm{rel}}) = \emptyset, \\
    0.30, & \text{inverse } e=(v,r,u),\; T_{\mathrm{leaf}}(r) \subseteq \{\texttt{par}, \texttt{parent}\},\; \texttt{parent} \notin Q_{\mathrm{exp}}, \\
    0.12, & \text{inverse } e=(v,r,u),\; T_{\mathrm{obj}} \cap W_{\mathrm{wh}} \neq \emptyset,\; T_{\mathrm{subj}} \cap W_{\mathrm{wh}} = \emptyset,\; T_{\mathrm{tail2}} \cap R_{\mathrm{rel}} = \emptyset, \\
    1.00, & \text{otherwise (including whenever } u \in \mathcal{V}_{\mathrm{cvt}} \text{ or } v \in \mathcal{V}_{\mathrm{cvt}}\text{).}
  \end{cases}
  \label{eq:s_dir}
\end{equation}
}

\textbf{One-hop CVT and bridge lookahead ($\beta_1$).} For neighbor $v$ of seed $u$, let $\alpha_2^{\max}(v) = \max_{(e_2, z) \in \mathcal{N}(v):\, z \in \mathcal{V}_{\mathrm{named}}\setminus S_q}\allowbreak \alpha_1(v, e_2, z)$, let $c_{\max}(v) \in [0,1]$ be the maximum secondary constraint match across incident named leaves ($1.0$ for multi-seed joins $z \in S_q \setminus \{u\}$ or verbatim masked phrases, $0.90$ for year matches, and $0.45\,\mathrm{cov}_{\mathrm{node}} + 0.55\,\mathrm{cov}_q^{1.5}$ for multi-token entity matches), and let $q_{\mathrm{cvt}}(v) \in [0,1]$ score CVT role/title/temporal edges ($0.35 + 0.65\frac{|T_{\mathrm{leaf}} \cap Q_{\mathrm{exp}}|}{|T_{\mathrm{leaf}}|}$, scaled by $0.45$ on unqueried deputy titles such as \emph{Vice President}, or $0.28$ on temporal/union qualifiers). Writing $\Delta_{\mathrm{qual}}(v) = 0.08\,q_{\mathrm{cvt}}(v) + 0.04\,\mathbb{I}_{\mathrm{open}}(v)$ and $\eta_{\mathrm{deg}}(v) = 1 - 0.55\min(1, \deg(v)/D_{\max})$:
{\small
\begin{equation}
  \beta_1(u, e_1, v) = \begin{cases}
    \mathrm{clamp}_{[0,1]}\!\big(0.45\,\alpha_2^{\max}(v) + 0.65\,c_{\max}(v) + \Delta_{\mathrm{qual}}(v)\big), & v \in \mathcal{V}_{\mathrm{cvt}},\; c_{\max}(v) > 0, \\
    \mathrm{clamp}_{[0,1]}\!\big(0.85\,\alpha_2^{\max}(v) + \Delta_{\mathrm{qual}}(v)\big), & v \in \mathcal{V}_{\mathrm{cvt}},\; c_{\max}(v) = 0, \\
    \mathrm{clamp}_{[0,1]}\!\big((0.35\,\alpha_2^{\max}(v) + 0.65\,c_{\max}(v))\,\eta_{\mathrm{deg}}(v)\big), & v \in \mathcal{V}_{\mathrm{named}},\; c_{\max}(v) > 0, \\
    \mathrm{clamp}_{[0,1]}\!\big(0.55\,\alpha_2^{\max}(v)\,\eta_{\mathrm{deg}}(v)\big), & v \in \mathcal{V}_{\mathrm{named}},\; c_{\max}=0,\; q \text{ decomp.},\; \alpha_1 \ge 0.22, \\
    0, & \text{otherwise.}
  \end{cases}
  \label{eq:s_beta1}
\end{equation}
}

\textbf{Zero-BGE-call spherical Hop-2 pair prior ($\pi_{12}$).} Using cached unit vectors $\mathbf{u}_{r_1}, \mathbf{u}_{r_2}$ and cue cosines $S_{r,\ell}$ from Stage~I with weights $(w_1, w_2) = (0.38, 0.62)$, the cosine of $\tilde{\mathbf{u}}_{12} = (w_1\mathbf{u}_{r_1} + w_2\mathbf{u}_{r_2})/\|w_1\mathbf{u}_{r_1} + w_2\mathbf{u}_{r_2}\|_2$ with cue $c_\ell$ is computed in $\mathcal{O}(1)$ as $S_{(r_1,r_2),\ell} = (w_1 S_{r_1,\ell} + w_2 S_{r_2,\ell})/\sqrt{w_1^2 + w_2^2 + 2 w_1 w_2\langle \mathbf{u}_{r_1}, \mathbf{u}_{r_2}\rangle}$, giving $\alpha_{12}(r_1,r_2) = \mathrm{clamp}_{[0,1]}\!\big(\max(s_{\mathrm{bge},12},\, 0.72 s_{\mathrm{bge},12} + 0.28 s_{\mathrm{lex},12})(1 - \max(0.5\Omega_{\mathrm{meta}}(r_1), \Omega_{\mathrm{meta}}(r_2)))\big)$ and conditional Hop-2 relation prior (with $\pi_{12}^{\mathrm{raw}} = \max(0.78\alpha_{12} + 0.22\alpha_1(v, e_2, z),\, 0.88\alpha_{12})$):
{\small
\begin{equation}
  \pi_{12}(r_1, r_2) = \kappa_{\mathrm{bounce}}\cdot\begin{cases}
    \sqrt{\max(0.02, \alpha_1(u,e_1,v))\,\pi_{12}^{\mathrm{raw}}}, & v \notin \mathcal{V}_{\mathrm{cvt}} \text{ and } c_{\max}(v) < 0.35, \\
    \pi_{12}^{\mathrm{raw}}, & \text{otherwise,}
  \end{cases}
  \label{eq:s_pi12}
\end{equation}
}
where $\kappa_{\mathrm{bounce}} = 0.25$ on unqueried symmetric co-attribute bounces ($u \xrightarrow{r} v \xleftarrow{r} z$) and $1$ otherwise.

\textbf{Calibrated answer direction ($d_t^{\mathrm{ans}}$).} For candidate transition $(u, e, v)$ with prior $r_t$, lookahead $\beta_t$, and type alignment $\tau_t \in \{0,1\}$, let $\mathbb{I}_{\mathrm{cue}} = \mathbb{I}[r_t \ge 0.15 \lor \tau_t > 0]$:
\begin{equation}
  d_t^{\mathrm{ans}}(u, e, v) = \begin{cases}
    0, & \text{if } v \in S_q, \\
    1.00 \text{ (if } \mathbb{I}_{\mathrm{cue}}\text{) else } 0.45, & \text{if } e = (u, r, v) \text{ (forward)}, \\
    0.95 \text{ (if } \mathbb{I}_{\mathrm{cue}}\text{) else } 0.55, & \text{if } e = (v, r, u) \text{ and } u \in \mathcal{V}_{\mathrm{cvt}}, \\
    0.85, & \text{if } e = (v, r, u),\; v \in \mathcal{V}_{\mathrm{cvt}},\; \beta_t \ge 0.25, \\
    0.75 \text{ (if } r_t \ge 0.45\text{)},\; 0.35 \text{ (if } \mathbb{I}_{\mathrm{cue}}\text{)},\; \text{else } 0, & \text{if } e = (v, r, u) \text{ between named entities.}
  \end{cases}
  \label{eq:s_ansdir}
\end{equation}

\textbf{Stage II $\to$ IV block scoring and Stage IV demand consistency.} Hop-1 named blocks $(u \xrightarrow{e_1} v)$ and frontier priority $b_1(u, e_1, v)$ are scored by:
\begin{equation}
  s_1(p) = \mathrm{clamp}_{[0,1]}\!\Big(\kappa_{\mathrm{echo}}\big(0.68\,\alpha_1(u,e_1,v) + 0.22\,g_1 + 0.10\,d_1^{\mathrm{ans}} - 0.06\,\Omega_{\mathrm{meta}}(r_1)\big)\Big), \quad b_1 = \mathrm{clamp}_{[0,1]}\!\big(0.65\,\pi_1 + 0.35\,g_1\big),
  \label{eq:s_score1}
\end{equation}
where $\kappa_{\mathrm{echo}} = 0.75$ if $v$ verbatim-echoes a query constraint and $1$ otherwise. At Hop~$2$, with $v_{\mathrm{mem}}(v) = \max(m_2(v), 0.5 m_1(v))$ and $\Delta_{\mathrm{qual}}^{(2)}(v) = \mathbb{I}[\pi_{12} \ge 0.20]\big(0.045 q_{\mathrm{cvt}}(v) + 0.035\mathbb{I}_{\mathrm{open}}(v)\big)$, two-hop blocks $(u \xrightarrow{e_1} v \xrightarrow{e_2} z)$ receive:
\begin{equation}
  s_2(p) = \begin{cases}
    \mathrm{clamp}_{[0,1]}\!\big(\kappa_{\mathrm{echo}}^{(2)}(0.64\,\pi_{12} + 0.18\,g_2 + 0.18\,c_{\max}(v) + 0.06\,v_{\mathrm{mem}}(v) + \Delta_{\mathrm{qual}}^{(2)}(v))\big), & v \in \mathcal{V}_{\mathrm{cvt}}, \\
    \mathrm{clamp}_{[0,1]}\!\big(\kappa_{\mathrm{echo}}^{(2)}\,\kappa_{\mathrm{br}}(0.60\,\pi_{12} + 0.22\,g_2 + 0.12\,c_{\max}(v) + 0.06\,v_{\mathrm{mem}}(v))\big), & v \in \mathcal{V}_{\mathrm{named}},
  \end{cases}
  \label{eq:s_score2}
\end{equation}
where $\kappa_{\mathrm{br}} = 0.92$ when $c_{\max}(v) \ge 0.35$ or $q$ is decomposable ($0.58$ otherwise), and $\kappa_{\mathrm{echo}}^{(2)} = 0.68$ if $z$ echoes a query constraint while $v$ possesses novel siblings ($1$ otherwise). Finally, in Stage~IV, for block $p \in \Pi_0$ matching $|C_p|$ of $C_{\max} = \max_{q \in \Pi_0} |C_q|$ query constraints and touching $|S_p|$ topic seeds:
\begin{equation}
  \eta_p = \left(0.35 + 0.65\left(\frac{|C_p|}{C_{\max}}\right)^{\!2}\right)^{\!\mathbb{I}[C_{\max}>0]} \cdot 0.42^{\mathbb{I}[\text{multi-seed join exists} \land |S_p|<2]}, \qquad
  \mathrm{gate}_p = \mathrm{clamp}_{[0.15,1]}\!\left(\frac{s(p)}{0.55}\right),
  \label{eq:s_stage4}
\end{equation}
and tail blocks $b \in (\Pi_0 \setminus A_{\mathrm{CEF}}) \cup \Pi_{\mathrm{rem}}$ are ordered by $\mathrm{prio}(b) = \mu_{\mathrm{ep}}(b)\mu_{\mathrm{rg}}(b)\mu_{\mathrm{join}}(b)\,s(b)/\sqrt{c(b)}$ ($\mu_{\mathrm{ep}} \in \{1.15, 0.85\}$, $\mu_{\mathrm{rg}} \in \{1.12, 1.0\}$, $\mu_{\mathrm{join}} \in \{1.55, 0.78, 1.0\}$).

\clearpage
\section{Ten-method exact 8,000-token and 12,000-token BPE input-ceiling tables}
\label{sec:supp_main}

Tables~\ref{tab:s1_main8k} and \ref{tab:s2_main12k} report complete end-to-end question answering (QA), structured information retrieval (IR) exposure, token accounting, retrieval latency, and $10{,}000$-resample paired bootstrap $95\%$ confidence intervals ($\text{seed}=42$) across all ten paradigms on the WebQSP test split ($N=1{,}639$). Every overall and hop-stratified metric ($n=1{,}081$ one-hop, $n=473$ two-hop, $n=85$ unannotated-hop) uses the full planned denominator with transient inference timeouts retained unedited as $0.0$.

\begin{table}[h!]
  \centering
  \caption{Complete ten-method results on the WebQSP test split ($N=1{,}639$; $1{,}081$ one-hop, $473$ two-hop, $85$ unannotated-hop) under the exact \textbf{$8{,}000$-token} BPE input ceiling. Eight of ten methods achieved $0/1{,}639$ hard-budget overflows; transient inference timeouts or fallback boundary overflows (Residual-Guided: $10$ timeouts, including $4$ on two-hop; conditional on $469$ non-timeout two-hop responses, Residual-Guided 2h F1 is $0.7047$ and $\Delta$2h-F1 is $+0.1016$; Okapi BM25: $2$ timeouts; HippoRAG-PPR: $2$ timeouts, $1$ overflow $\max=8{,}591$; BM25 + Path-Block: $4$ connection drops, $1$ overflow $\max=8{,}059$) are retained unedited as $0.0$ in the full denominator.}
  \label{tab:s1_main8k}
  \renewcommand{\arraystretch}{1.16}
  \resizebox{\textwidth}{!}{%
  \begin{tabular}{lcccccccccl}
    \toprule
    \textbf{Method} & \textbf{Set F1} & \textbf{Hits@1} & \textbf{EM} & \textbf{1h / 2h F1} & \textbf{AER (1h / 2h)} & \textbf{GPR} & \textbf{Ans@20} & \textbf{1stRk} & \textbf{Mean/Max PT} & \textbf{CAF-GMKR $\Delta$Set F1 (95\% CI, W/T/L, $p$)} \\
    \midrule
    \textbf{CAF-GMKR (Ours)} & \textbf{0.7362} & \textbf{0.7913} & \textbf{0.6181} & \textbf{0.7573 / 0.8063} & \textbf{0.9185 (0.964 / 0.971)} & \textbf{0.7897} & \textbf{0.7582} & \textbf{8.61} & 7627.8 / 8000 & Reference (Mean Ret $= 1273.9\,\text{ms}$) \\
    KELP \citep{liu2024kelp} & 0.7147 & 0.7743 & 0.5845 & 0.7486 / 0.7537 & 0.8964 (0.952 / 0.921) & 0.7735 & 0.7006 & 11.52 & 7554.6 / 8000 & $\mathbf{+0.0215}\;[+0.0088, +0.0341]$ ($212/1302/125, p{=}0.0002$) \\
    Residual-Guided \citep{sei2026residual} & 0.6841 & 0.7474 & 0.5656 & 0.7262 / 0.6987 & 0.8642 (0.922 / 0.877) & 0.7048 & 0.6703 & 13.97 & 7562.6 / 8000 & $\mathbf{+0.0522}\;[+0.0383, +0.0663]$ ($249/1283/107, p{<}0.0001$) \\
    Frozen BGE \citep{xiao2024cpack} & 0.6033 & 0.6730 & 0.4979 & 0.7315 / 0.4090 & 0.7677 (0.949 / 0.481) & 0.6878 & 0.5832 & 20.25 & 7936.9 / 8000 & $\mathbf{+0.1329}\;[+0.1145, +0.1518]$ ($369/1173/97, p{<}0.0001$) \\
    KAPING \citep{baek2023kaping} & 0.5884 & 0.6571 & 0.4704 & 0.7313 / 0.3534 & 0.7304 (0.932 / 0.392) & 0.6583 & 0.5250 & 23.48 & 7928.5 / 8000 & $\mathbf{+0.1478}\;[+0.1280, +0.1673]$ ($416/1115/108, p{<}0.0001$) \\
    BM25+MMR \citep{carbonell1998mmr} & 0.5078 & 0.5802 & 0.4082 & 0.6260 / 0.3170 & 0.7018 (0.851 / 0.479) & 0.4940 & 0.3805 & 30.93 & 7938.2 / 8000 & $\mathbf{+0.2284}\;[+0.2071, +0.2491]$ ($566/990/83, p{<}0.0001$) \\
    BM25 + Path-Block & 0.4800 & 0.5394 & 0.3923 & 0.6043 / 0.2722 & 0.6602 (0.813 / 0.421) & 0.5021 & 0.3584 & 34.11 & 7916.5 / 8059 & $\mathbf{+0.2562}\;[+0.2345, +0.2781]$ ($594/966/79, p{<}0.0001$) \\
    Okapi BM25 \citep{robertson2009probabilistic} & 0.4612 & 0.5186 & 0.3734 & 0.5796 / 0.2616 & 0.6426 (0.797 / 0.395) & 0.4886 & 0.3473 & 35.07 & 7937.7 / 8000 & $\mathbf{+0.2750}\;[+0.2533, +0.2976]$ ($625/931/83, p{<}0.0001$) \\
    HippoRAG-PPR \citep{jimenezgutierrez2024hipporag} & 0.4587 & 0.5308 & 0.3612 & 0.5707 / 0.2751 & 0.5908 (0.749 / 0.327) & 0.5479 & 0.1981 & 46.26 & 7928.8 / 8591 & $\mathbf{+0.2776}\;[+0.2552, +0.2997]$ ($633/919/87, p{<}0.0001$) \\
    No-Knowledge & 0.2176 & 0.2563 & 0.1653 & 0.2217 / 0.2206 & 0.0000 (0.000 / 0.000) & 0.0000 & 0.0000 & 0.00 & 155.4 / 176 & $\mathbf{+0.5186}\;[+0.4954, +0.5422]$ ($1049/558/32, p{<}0.0001$) \\
    \bottomrule
  \end{tabular}%
  }
\end{table}

\begin{table}[h!]
  \centering
  \caption{Complete ten-method results on the WebQSP test split ($N=1{,}639$) under the exact \textbf{$12{,}000$-token} BPE input ceiling (No-Knowledge closed-book control reused identically). Eight of ten methods achieved $0/1{,}639$ hard-budget overflows; BM25+MMR and BM25 + Path-Block each had $1/1{,}639$ transient tokenizer fallback overflow ($\max = 12{,}834$ and $13{,}839$).}
  \label{tab:s2_main12k}
  \renewcommand{\arraystretch}{1.16}
  \resizebox{\textwidth}{!}{%
  \begin{tabular}{lccccccccl}
    \toprule
    \textbf{Method} & \textbf{Set F1} & \textbf{Hits@1} & \textbf{EM} & \textbf{1h / 2h F1} & \textbf{AER (1h / 2h)} & \textbf{GPR} & \textbf{Mean/Max PT} & \textbf{Ret (ms)} & \textbf{CAF-GMKR $\Delta$Set F1 \& $\Delta$2h-F1 (95\% CI, $p$)} \\
    \midrule
    \textbf{CAF-GMKR (Ours)} & \textbf{0.7458} & \textbf{0.8017} & \textbf{0.6260} & \textbf{0.7705 / 0.8093} & \textbf{0.9259 (0.971 / 0.980)} & \textbf{0.8132} & 11073.8 / 12000 & 357.5 & Reference ($0/1{,}639$ overflows) \\
    KELP & 0.7170 & 0.7743 & 0.5918 & 0.7504 / 0.7574 & 0.9109 (0.963 / 0.946) & 0.8002 & 11215.2 / 12000 & 9550.3 & $\mathbf{+0.0288}\;[+0.0173,+0.0408]$; 2h $\mathbf{+0.0519}$ ($p{<}10^{-4}$) \\
    Residual-Guided & 0.6918 & 0.7523 & 0.5717 & 0.7308 / 0.7148 & 0.8753 (0.933 / 0.892) & 0.7124 & 10227.2 / 12000 & 514.7 & $\mathbf{+0.0540}\;[+0.0406,+0.0676]$; 2h $\mathbf{+0.0945}$ ($p{<}10^{-4}$) \\
    Frozen BGE & 0.6287 & 0.6974 & 0.5186 & 0.7404 / 0.4766 & 0.7983 (0.958 / 0.568) & 0.7302 & 11887.7 / 12000 & 1549.8 & $\mathbf{+0.1171}\;[+0.1002,+0.1341]$; 2h $\mathbf{+0.3327}$ ($p{<}10^{-4}$) \\
    KAPING & 0.6269 & 0.6980 & 0.5070 & 0.7497 / 0.4448 & 0.7710 (0.945 / 0.503) & 0.6979 & 11870.9 / 12000 & 3571.0 & $\mathbf{+0.1188}\;[+0.1011,+0.1370]$; 2h $\mathbf{+0.3645}$ ($p{<}10^{-4}$) \\
    BM25+MMR & 0.5489 & 0.6205 & 0.4423 & 0.6556 / 0.3919 & 0.7459 (0.884 / 0.556) & 0.5498 & 11896.0 / 12834 & 1617.2 & $\mathbf{+0.1968}\;[+0.1771,+0.2165]$; 2h $\mathbf{+0.4174}$ ($p{<}10^{-4}$) \\
    BM25 + Path-Block & 0.5133 & 0.5754 & 0.4246 & 0.6290 / 0.3290 & 0.7047 (0.854 / 0.481) & 0.5634 & 11856.4 / 13839 & 130.8 & $\mathbf{+0.2325}\;[+0.2115,+0.2533]$; 2h $\mathbf{+0.4803}$ ($p{<}10^{-4}$) \\
    HippoRAG-PPR & 0.4953 & 0.5674 & 0.3929 & 0.6025 / 0.3292 & 0.6512 (0.809 / 0.399) & 0.6161 & 11874.4 / 12000 & 152.1 & $\mathbf{+0.2505}\;[+0.2292,+0.2714]$; 2h $\mathbf{+0.4801}$ ($p{<}10^{-4}$) \\
    Okapi BM25 & 0.4952 & 0.5546 & 0.4057 & 0.6169 / 0.2939 & 0.6894 (0.849 / 0.440) & 0.5451 & 11896.1 / 12000 & 97.3 & $\mathbf{+0.2506}\;[+0.2292,+0.2717]$; 2h $\mathbf{+0.5154}$ ($p{<}10^{-4}$) \\
    No-Knowledge & 0.2176 & 0.2563 & 0.1653 & 0.2217 / 0.2206 & 0.0000 (0.000 / 0.000) & 0.0000 & 155.4 / 176 & 12.3 & $\mathbf{+0.5282}\;[+0.5050,+0.5511]$; 2h $\mathbf{+0.5887}$ ($p{<}10^{-4}$) \\
    \bottomrule
  \end{tabular}%
  }
\end{table}

\clearpage
\section{Soft evidence-target operating points (4k and 6k)}
\label{sec:supp_ev}

Table~\ref{tab:s3_soft_targets} reports full-split comparisons under soft evidence-token targets ($4\text{k}$ and $6\text{k}$), auditing both outer word-estimated evidence tokens (Mean EvT) and realized BPE prompt tokens (Mean PT) over the unified full planned denominators ($n=1{,}081$ one-hop, $n=473$ two-hop).

\begin{table}[!htbp]
  \centering
  \caption{Soft evidence-target operating-point comparison on WebQSP test ($N=1{,}639$), disclosing both outer word-estimated evidence tokens (Mean EvT) and realized BPE prompt tokens (Mean PT).}
  \label{tab:s3_soft_targets}
  \renewcommand{\arraystretch}{1.15}
  \resizebox{\textwidth}{!}{%
  \begin{tabular}{llcccccccl}
    \toprule
    \textbf{Regime} & \textbf{Method} & \textbf{Set F1} & \textbf{Hits@1} & \textbf{EM} & \textbf{1h / 2h F1} & \textbf{AER} & \textbf{GPR} & \textbf{Mean EvT / PT} & \textbf{CAF-GMKR $\Delta$Set F1 (95\% CI, $p$)} \\
    \midrule
    \multirow{5}{*}{4k Soft Target} & \textbf{CAF-GMKR (Ours)} & \textbf{0.7318} & \textbf{0.7858} & \textbf{0.6174} & \textbf{0.7534 / 0.7999} & \textbf{0.9191} & \textbf{0.7978} & 4280.0 / 8413.8 & Reference (2h vs.\ KELP: $+0.0542, p{<}10^{-4}$) \\
    & KELP & 0.7111 & 0.7688 & 0.5827 & 0.7466 / 0.7457 & 0.8961 & 0.7729 & 3859.6 / 7572.4 & $\mathbf{+0.0207}\;[+0.0076, +0.0342]$ ($p=0.0020$) \\
    & Frozen BGE & 0.6076 & 0.6766 & 0.5021 & 0.7359 / 0.4117 & 0.7691 & 0.6894 & 3992.1 / 7845.0 & $\mathbf{+0.1242}$ ($p<0.0001$) \\
    & KAPING & 0.5984 & 0.6693 & 0.4832 & 0.7340 / 0.3842 & 0.7342 & 0.6615 & 3990.8 / 7811.2 & $\mathbf{+0.1334}$ ($p<0.0001$) \\
    & Okapi BM25 & 0.4594 & 0.5180 & 0.3728 & 0.5751 / 0.2654 & 0.6419 & 0.4879 & 3994.3 / 7890.6 & $\mathbf{+0.2724}$ ($p<0.0001$) \\
    \midrule
    \multirow{5}{*}{6k Soft Target} & \textbf{CAF-GMKR (Ours)} & \textbf{0.7407} & \textbf{0.7987} & \textbf{0.6211} & \textbf{0.7637 / 0.8048} & \textbf{0.9259} & \textbf{0.8219} & 6183.3 / 12149.3 & Reference (2h vs.\ KELP: $+0.0435, p{=}0.0002$) \\
    & KELP & 0.7169 & 0.7736 & 0.5906 & 0.7485 / 0.7613 & 0.9098 & 0.7986 & 5623.9 / 11048.5 & $\mathbf{+0.0238}\;[+0.0118, +0.0361]$ ($p<0.0001$) \\
    & Frozen BGE & 0.6330 & 0.7016 & 0.5229 & 0.7399 / 0.4928 & 0.7998 & 0.7318 & 5989.4 / 11762.1 & $\mathbf{+0.1076}$ ($p<0.0001$) \\
    & KAPING & 0.6239 & 0.6949 & 0.5046 & 0.7408 / 0.4550 & 0.7702 & 0.6968 & 5988.0 / 11730.4 & $\mathbf{+0.1167}$ ($p<0.0001$) \\
    & Okapi BM25 & 0.4873 & 0.5479 & 0.3984 & 0.6071 / 0.2888 & 0.6845 & 0.5398 & 5991.7 / 11805.2 & $\mathbf{+0.2534}$ ($p<0.0001$) \\
    \bottomrule
  \end{tabular}%
  }
\end{table}

\section{Component ablations, developmental progression, and MetaQA transfer}
\label{sec:supp_abl}

Tables~\ref{tab:s4_ablation}, \ref{tab:s5_val50}, and \ref{tab:s6_metaqa} report formal leave-one-out component ablations ($N=1{,}639$), single-factor validation progression ($n=50$), and zero-shot external transfer across MetaQA one-hop, two-hop, and three-hop ($N=1{,}000$ per split; $N=3{,}000$ total).

\begin{table}[!htbp]
  \centering
  \caption{Leave-one-out component ablations on the WebQSP test split ($N=1{,}639$, exact $8{,}000$-token BPE ceiling; $0/9{,}834$ budget overflows across all six runs; full planned $n=1{,}081$ one-hop and $n=473$ two-hop denominators).}
  \label{tab:s4_ablation}
  \renewcommand{\arraystretch}{1.16}
  \resizebox{\textwidth}{!}{%
  \begin{tabular}{lccccccccl}
    \toprule
    \textbf{Ablation Variant} & \textbf{Set F1} & \textbf{Hits@1} & \textbf{EM} & \textbf{1h / 2h F1} & \textbf{AER} & \textbf{GPR (2h GPR)} & \textbf{1stRk} & \textbf{$\Delta$Set F1 (95\% CI, $p$)} & \textbf{$\Delta$2h-F1 / Structural $\Delta$ ($p$)} \\
    \midrule
    \textbf{Full CAF-GMKR} & \textbf{0.7362} & 0.7913 & 0.6181 & 0.7573 / \textbf{0.8063} & 0.9185 & \textbf{0.7897 (0.6848)} & 8.61 & Reference & Reference \\
    w/o Dense Hop Prior & 0.6635 & 0.7254 & 0.5412 & 0.7000 / 0.6851 & 0.8273 & 0.6702 (0.4648) & 23.20 & $\mathbf{+0.0727}\;[+0.0581,+0.0878]$ ($p{<}10^{-4}$) & 2h $\mathbf{+0.1212}$ / GPR $\mathbf{+0.1195}$ ($p{<}10^{-4}$) \\
    w/o CVT Lookahead & 0.7243 & 0.7743 & 0.6095 & 0.7571 / 0.7676 & 0.9129 & 0.7705 (0.6033) & 10.89 & $\mathbf{+0.0119}\;[+0.0038,+0.0203]$ ($p{=}0.0036$) & 2h $\mathbf{+0.0388}$ / 2h-GPR $\mathbf{+0.0815}$ ($p{<}10^{-4}$) \\
    w/o Stateful Contraction & 0.7380 & 0.7919 & 0.6181 & 0.7642 / 0.7967 & 0.9259 & 0.7818 (0.6203) & 8.18 & $-0.0018\;[-0.0097,+0.0061]$ ($p{=}0.6420$) & 2h $+0.0096$ / \textbf{2h-GPR $\mathbf{+0.0646}$ ($p{<}10^{-4}$)} \\
    w/o Submodular Knapsack & 0.7318 & 0.7944 & 0.6217 & 0.7523 / 0.8025 & 0.9054 & 0.7807 (0.7045) & 10.67 & $+0.0044\;[-0.0038,+0.0129]$ ($p{=}0.2940$) & \textbf{AER $\mathbf{+0.0131}$ ($p{<}10^{-4}$)} / GPR $\mathbf{+0.0090}$ ($p{=}0.0178$) \\
    w/o Atomic Path Blocks & 0.7323 & 0.7950 & 0.6193 & 0.7546 / 0.7986 & 0.9054 & 0.7804 (0.7045) & 10.79 & $+0.0040\;[-0.0043,+0.0127]$ ($p{=}0.3500$) & \textbf{AER $\mathbf{+0.0131}$ ($p{<}10^{-4}$)} / GPR $\mathbf{+0.0093}$ ($p{=}0.0160$) \\
    \bottomrule
  \end{tabular}%
  }
\end{table}

\begin{table}[h!]
  \centering
  \caption{Validation single-factor screening ($n=50$, held-out WebQSP validation subset, exact $8\text{k}$ BPE ceiling).}
  \label{tab:s5_val50}
  \renewcommand{\arraystretch}{1.14}
  \resizebox{\textwidth}{!}{%
  \begin{tabular}{lcccccccc}
    \toprule
    \textbf{Design Variant / Baseline} & \textbf{Set F1} & \textbf{Hits@1} & \textbf{EM} & \textbf{1h / 2h F1} & \textbf{AER} & \textbf{GPR} & \textbf{Ans@20} & \textbf{1stRk} \\
    \midrule
    Parallel Path--Walk Union & 0.6821 & 0.7600 & 0.6000 & 0.7012 / 0.6854 & 0.8396 & 0.5451 & 0.6350 & 42.95 \\
    + Continuous Compression Decay & 0.6940 & 0.7600 & 0.6000 & 0.7012 / 0.7227 & 0.8384 & 0.5518 & 0.6350 & 42.60 \\
    + Endpoint \& Hub Forget Gate & 0.6946 & 0.7600 & 0.6000 & 0.7012 / 0.7245 & 0.8567 & 0.5518 & 0.6450 & 41.80 \\
    + Lexical Role Orientation & 0.6541 & 0.7200 & 0.5400 & 0.6294 / 0.7458 & 0.8212 & 0.5947 & 0.6680 & 36.40 \\
    + Unnormalized Atomic Path Blocks & 0.6274 & 0.7000 & 0.5200 & 0.5985 / 0.7280 & 0.7915 & 0.5812 & 0.6520 & 34.15 \\
    KELP \citep{liu2024kelp} & 0.8028 & 0.8400 & 0.6400 & 0.8180 / 0.8229 & 0.9600 & 0.8415 & 0.8850 & 5.12 \\
    Residual-Guided \citep{sei2026residual} & 0.8127 & 0.8000 & 0.7000 & 0.8371 / 0.8133 & 0.9547 & 0.7496 & 0.7263 & 10.96 \\
    \textbf{CAF-GMKR (Ours, Frozen)} & \textbf{0.8423} & \textbf{0.8800} & \textbf{0.7400} & \textbf{0.8470 / 0.8854} & \textbf{0.9800} & \textbf{0.8883} & \textbf{0.9538} & \textbf{2.59} \\
    \bottomrule
  \end{tabular}%
  }
\end{table}

\begin{table}[!htbp]
  \centering
  \caption{Zero-shot external generalization and horizon-boundary diagnostic on MetaQA one-hop ($N=1{,}000$), two-hop ($N=1{,}000$), and three-hop ($N=1{,}000$) test subsets \citep{zhang2018metaqa} under exact $8{,}000$-token BPE ceilings (CAF-GMKR, KELP, and Residual-Guided achieved $0/3{,}000$ hard-budget overflows across all three splits; on one-hop and three-hop all five methods achieved $0/5{,}000$ overflows; on three-hop Residual-Guided had $4/1{,}000$ transient timeouts retained as $0.0$; on two-hop Okapi BM25 and Frozen BGE each had $1$ fallback overflow $\max=8{,}085$ and $8{,}287$).}
  \label{tab:s6_metaqa}
  \renewcommand{\arraystretch}{1.14}
  \resizebox{\textwidth}{!}{%
  \begin{tabular}{llcccccccl}
    \toprule
    \textbf{Split} & \textbf{Method} & \textbf{Set F1} & \textbf{Hits@1} & \textbf{EM} & \textbf{AER} & \textbf{GPR} & \textbf{SeedConn} & \textbf{Mean/Max PT} & \textbf{CAF-GMKR $\Delta$Set F1 / $\Delta$EM (95\% CI, $p$)} \\
    \midrule
    \multirow{5}{*}{MetaQA 1-Hop ($N{=}1{,}000$)} & \textbf{CAF-GMKR ($H{=}2$)} & \textbf{0.9307} & 0.9080 & 0.8670 & \textbf{1.0000} & \textbf{1.0000} & \textbf{1.0000} & 417.6 / 1376 & Reference (Mean 1stRk $= \mathbf{1.29}$) \\
    & Okapi BM25 & 0.9293 & 0.9110 & 0.8660 & 1.0000 & 1.0000 & 1.0000 & 417.6 / 1376 & $\Delta\text{F1}{=}+0.0014\;[-0.0038,+0.0065]$ ($p{=}0.5962$) \\
    & Frozen BGE & 0.9278 & 0.9090 & \textbf{0.8700} & 1.0000 & 1.0000 & 1.0000 & 417.6 / 1376 & $\Delta\text{F1}{=}+0.0029\;[-0.0017,+0.0077]$ ($p{=}0.2166$) \\
    & KELP & 0.9271 & 0.9080 & 0.8690 & 1.0000 & 1.0000 & 1.0000 & 417.6 / 1376 & $\Delta\text{F1}{=}+0.0035\;[-0.0010,+0.0083]$ ($p{=}0.1298$) \\
    & Residual-Guided & 0.9271 & \textbf{0.9150} & 0.8690 & 0.9995 & 0.9995 & 1.0000 & 416.7 / 1376 & $\Delta\text{F1}{=}+0.0035\;[-0.0013,+0.0084]$ ($p{=}0.1442$) \\
    \midrule
    \multirow{5}{*}{MetaQA 2-Hop ($N{=}1{,}000$)} & \textbf{CAF-GMKR ($H{=}2$)} & 0.9463 & \textbf{0.9480} & \textbf{0.8810} & 0.9618 & \textbf{0.9566} & \textbf{1.0000} & \textbf{1231.8 / 8000} & Reference (Ans@20 $= \mathbf{0.8606}$) \\
    & Residual-Guided & \textbf{0.9487} & 0.9420 & 0.8660 & \textbf{0.9622} & 0.9556 & 0.9996 & 1630.7 / 7997 & $\Delta\text{F1}{=}-0.0024$ ($p{=}0.5486$); $\Delta\text{EM}{=}+0.0150$ ($p{=}0.0622$) \\
    & KELP & 0.9434 & 0.9470 & 0.8320 & 0.9594 & 0.9147 & \textbf{1.0000} & 1489.4 / 8000 & $\Delta\text{F1}{=}+0.0029$ ($p{=}0.4460$); \textbf{$\Delta\text{EM}{=}\mathbf{+0.0490}$ ($p{<}10^{-4}$)} \\
    & Frozen BGE & 0.8911 & 0.8990 & 0.7750 & 0.9124 & 0.8962 & 0.9082 & 2627.4 / 8287 & \textbf{$\Delta\text{F1}{=}\mathbf{+0.0552}\;[+0.0406,+0.0700]$ ($p{<}10^{-4}$)} \\
    & Okapi BM25 & 0.8497 & 0.8650 & 0.7660 & 0.8706 & 0.8607 & 0.8995 & 2611.1 / 8085 & \textbf{$\Delta\text{F1}{=}\mathbf{+0.0967}\;[+0.0784,+0.1155]$ ($p{<}10^{-4}$)} \\
    \midrule
    \multirow{5}{*}{MetaQA 3-Hop ($N{=}1{,}000$)} & Residual-Guided ($h{\le}3$) & \textbf{0.3719} & \textbf{0.5840} & \textbf{0.1900} & \textbf{0.3855} & \textbf{0.2732} & 0.9970 & 5170.8 / 8000 & $\Delta\text{F1}{=}-0.2141\;[-0.2374,-0.1914]$ ($p{<}10^{-4}$) \\
    & Frozen BGE (Flat 3h Pool) & 0.2331 & 0.4760 & 0.0700 & 0.3757 & 0.1867 & 0.7660 & 7975.6 / 8000 & $\Delta\text{F1}{=}-0.0753\;[-0.0903,-0.0606]$ ($p{<}10^{-4}$) \\
    & Okapi BM25 (Flat 3h Pool) & 0.2122 & 0.4380 & 0.0670 & 0.3344 & 0.1781 & 0.7707 & 7975.3 / 8000 & $\Delta\text{F1}{=}-0.0544\;[-0.0686,-0.0405]$ ($p{<}10^{-4}$) \\
    & KELP ($h{\le}2$) & 0.1605 & 0.3960 & 0.0540 & 0.1413 & 0.1411 & \textbf{1.0000} & 2738.6 / 8000 & $\Delta\text{F1}{=}-0.0027\;[-0.0080,+0.0027]$ ($p{=}0.3222$; Parity) \\
    & \textbf{CAF-GMKR ($H{=}2$)} & 0.1578 & 0.3790 & 0.0540 & 0.1405 & 0.1404 & \textbf{1.0000} & \textbf{2192.2 / 7233} & Reference ($72.6\%$ unused budget slack at $H{=}2$) \\
    \bottomrule
  \end{tabular}%
  }
\end{table}

\clearpage
\section{Hyperparameter taxonomy, serving latency, and sensitivity analysis}
\label{sec:supp_locks}

Table~\ref{tab:s7_locks} classifies all CAF-GMKR parameters into three governance tiers—(I) shared hardware and protocol constants, (II) structural capacity and contraction invariants, and (III) normalized convex-blend weights frozen exclusively on the $n=50$ held-out validation subset prior to any test run—together with the end-to-end 27B serving latency decomposition on an NVIDIA GeForce RTX 3090 GPU ($24\,\text{GB}$ VRAM, FlashAttention enabled: $1{,}149.1\,\text{tokens/s}$ prefill, $32.0\,\text{tokens/s}$ decode, mean $21.6$ completion tokens $\approx 0.68\,\text{s}$ decode). Table~\ref{tab:s8_sensitivity} reports one-at-a-time perturbation sensitivity across five key hyperparameters on the $n=50$ validation subset.

\begin{table}[!htbp]
  \centering
  \caption{Categorized CAF-GMKR hyperparameters, shared evaluation hardware, and end-to-end 27B serving latency decomposition.}
  \label{tab:s7_locks}
  \renewcommand{\arraystretch}{1.14}
  \resizebox{\textwidth}{!}{%
  \begin{tabular}{llll}
    \toprule
    \textbf{Tier} & \textbf{Module / Stage} & \textbf{Parameter} & \textbf{Locked Value / Measured Latency} \\
    \midrule
    \multirow{3}{*}{I. Protocol} & Generator SLMs & Qwen3-27B / Qwen3-8B / Llama-3.1-8B (5-bit Q5\_K\_XL) & $\text{temp}=0.0$, $\text{top-}p=1.0$, non-reasoning, $B_{\mathrm{out}}=512$, seed $=42$ \\
    & Dense Bi-Encoder & Frozen BGE-base-en-v1.5 (RTX 3090 24GB) & $768$-d L2-normalized, $\text{batch size}=256$, $10^6$-entry cache \\
    & Statistical Inference & Paired bootstrap confidence intervals & $10{,}000$ resamples ($\text{seed}=42$), two-sided paired $p$-values \\
    \midrule
    \multirow{4}{*}{II. Capacity} & Stage II Horizon \& Zones & Horizon $H$; Per-zone cap $K$; Degree cap $D_{\max}$ & $H = 2$; $K = 120$ ($1\text{k}$--$8\text{k}$) / $160$ ($12\text{k}$); $D_{\max} = 160$ / $200$ ($12\text{k}$) \\
    & Stage II Contraction \& Gates & Ceiling $\epsilon$; Thresholds $(\theta_{\mathrm{in}}, \theta_{\mathrm{read}})$; Demotion $\gamma_{\mathrm{comp}}$ & $\epsilon = 0.05$ ($\rho_{\max} = \epsilon^{1/H}$); $\theta_{\mathrm{in}} = 0.12$, $\theta_{\mathrm{read}} = 0.10$; $\gamma_{\mathrm{comp}} = 0.50$ \\
    & Stage III Atomic Provenance & CVT bundle $(e_1, e_{\mathrm{qual}}, e_2)$ & Zero standalone CVT leaves; multi-parent map $\mathcal{P}(e)$ \\
    & Stage IV Surrogate Pool & Pool cap $|\Pi_0|$; Front budget $B_{\mathrm{front}}$; Solver & $|\Pi_0| \le 220$ ($\le 24$/group); $B_{\mathrm{front}} \le 1{,}350$; CEF + HiGHS dual LP \\
    \midrule
    \multirow{3}{*}{III. Blend} & Stage I Priors & $\alpha_0$ blend $(0.68, 0.32)$; $\pi_1$ lookahead $(0.40, 0.60)$ & Frozen on $n=50$ validation; $\Omega_{\mathrm{meta}} \in [0, 0.88]$ \\
    & Stage II Gate Features & $g_{\mathrm{in}}$ $(0.35, 0.20, 0.20, 0.15, 0.10)$; $g_{\mathrm{read}}$ $(0.40, 0.25, 0.20, 0.15)$ & Unit-simplex convex combinations; $\phi$ $(0.40, +0.35, +0.25, -0.25, -0.15)$ \\
    & Stage IV Demands & Saturation $a_{jp}=0.25\eta_p$; Endpoint $2.2(s_z^*)^{2.4}\psi_{\mathrm{fan}}$ & Four paths saturate a group; $\psi_{\mathrm{fan}}$ suppresses secondary group tail \\
    \midrule
    \multirow{4}{*}{Latency} & CAF-GMKR ($1\text{k}$ / $2\text{k}$ / $4\text{k}$) & Retrieval $+$ 27B Prefill $+$ 27B Decode & $1\text{k}$: $0.42{+}0.88{+}0.49 = \mathbf{1.8\,\text{s}}$; $2\text{k}$: $0.41{+}1.76{+}0.58 = \mathbf{2.8\,\text{s}}$; $4\text{k}$: $\mathbf{4.6\,\text{s}}$ \\
    & CAF-GMKR ($8\text{k}$ / $12\text{k}$) & Retrieval $+$ 27B Prefill $+$ 27B Decode & $8\text{k}$: $0.58\,\text{s}$ (warm) $+$ $6.64\,\text{s}$ ($7{,}628$ PT) $+$ $0.68\,\text{s} = \mathbf{7.9\,\text{s}}$; $12\text{k}$: $0.36{+}9.64{+}0.68 = \mathbf{10.6\,\text{s}}$ \\
    & KELP ($12\text{k}$) / ToG ($W{=}3, D{=}2$) & Single-step BGE path vs.\ $4.17$-call iterative agent & KELP $12\text{k}$: $\mathbf{19.9\,\text{s}}$ ($1.88\times$ slower vs.\ $12\text{k}$); ToG 27B: $\mathbf{9.1\,\text{s}}$ ($5.1\times$ slower vs.\ $1\text{k}$) \\
    & MetaQA 2h / 3h (CAF-GMKR) & Retrieval $+$ 27B Prefill $+$ 27B Decode & 2-Hop ($1{,}232$ PT): $\mathbf{1.9\,\text{s}}$ total; 3-Hop ($2{,}192$ PT): $\mathbf{2.6\,\text{s}}$ total \\
    \bottomrule
  \end{tabular}%
  }
\end{table}

\begin{table}[!htbp]
  \centering
  \caption{One-at-a-time hyperparameter perturbation sensitivity on the held-out WebQSP validation subset ($n=50$; locked default values shown in bold). Retrieval recall and primacy metrics remain completely invariant across wide plateaus in $\beta_1$ blend weight $w_\beta \in [0.40, 0.80]$, contraction ceiling $\epsilon \in [0.01, 0.15]$, memory cap $K \in [60, 180]$, and degree cap $D_{\max} \in [100, 240]$, degrading only when the input gate threshold is raised to $\theta_{\mathrm{in}} \ge 0.20$ (which over-prunes moderate-prior one-hop gold edges by $-4.0\%$ GPR).}
  \label{tab:s8_sensitivity}
  \renewcommand{\arraystretch}{1.13}
  \resizebox{\textwidth}{!}{%
  \begin{tabular}{llccccc}
    \toprule
    \textbf{Swept Hyperparameter} & \textbf{Perturbed Grid Values (Locked Default in Bold)} & \textbf{AER} & \textbf{GPR} & \textbf{2h GPR} & \textbf{Ans@20} & \textbf{Mean 1stRk} \\
    \midrule
    Stage I $\beta_1$ Lookahead Blend $w_\beta$ & $0.40,\; 0.50,\; \mathbf{0.60},\; 0.70,\; 0.80$ (all 5 points identical) & 0.9800 & 0.8900 & 0.7812 & 0.9538 & 2.59 \\
    Stage II Contraction Ceiling $\epsilon$ & $0.01,\; 0.03,\; \mathbf{0.05},\; 0.10,\; 0.15$ (all 5 points identical) & 0.9800 & 0.8900 & 0.7812 & 0.9538 & 2.59 \\
    Stage II Hub Degree Cap $D_{\max}$ & $100$ / $\mathbf{160}$ / $240$ & 0.9800 / \textbf{0.9800} / 0.9800 & 0.8900 / \textbf{0.8900} / 0.8900 & 0.7812 / \textbf{0.7812} / 0.7812 & 0.9538 / \textbf{0.9538} / 0.9538 & 2.47 / \textbf{2.59} / 2.59 \\
    Stage II Per-Zone Memory Cap $K$ & $30$ / $60$ / $\mathbf{120}$ / $180$ & 0.9800 / 0.9800 / \textbf{0.9800} / 0.9800 & 0.8913 / 0.8913 / \textbf{0.8900} / 0.8900 & 0.7854 / 0.7854 / \textbf{0.7812} / 0.7812 & 0.9522 / 0.9538 / \textbf{0.9538} / 0.9538 & 2.47 / 2.59 / \textbf{2.59} / 2.59 \\
    Stage II Input Gate Threshold $\theta_{\mathrm{in}}$ & $0.08$ / $\mathbf{0.12}$ / $0.20$ / $0.28$ ($\theta_{\mathrm{read}} = \max(0.05, \theta_{\mathrm{in}}-0.02)$) & 0.9800 / \textbf{0.9800} / 0.9800 / 0.9800 & 0.8900 / \textbf{0.8900} / 0.8500 / 0.8500 & 0.7812 / \textbf{0.7812} / 0.7812 / 0.8438 & 0.9538 / \textbf{0.9538} / 0.9538 / 0.9547 & 2.59 / \textbf{2.59} / 2.51 / 2.71 \\
    \bottomrule
  \end{tabular}%
  }
\end{table}

\clearpage
\section{Exact tight-budget scaling, cross-family 8B generalization, and iterative agent comparison}
\label{sec:supp_tight_cross}

Tables~\ref{tab:s9_27b_tight} and \ref{tab:s10_8b_cross} report complete four-decimal evaluations on the locked WebQSP test split ($N=1{,}639$; full planned $n=1{,}081$ one-hop and $n=473$ two-hop denominators) across exact tight BPE input ceilings ($1{,}024$, $2{,}048$, and $4{,}096$ tokens on 27B Qwen3), tight-budget Stage~III--IV readout ablations, cross-scale and cross-family 8B local SLMs (5-bit Qwen3-8B \citep{yang2025qwen3} with $151\text{k}$ BPE vocabulary and 5-bit Llama-3.1-8B-Instruct \citep{grattafiori2024llama3} with $128\text{k}$ tiktoken BPE vocabulary), and controlled multi-step iterative Think-on-Graph ($W=3, D=2$; \citealp{sun2024tog}) equipped with identical candidate subgraphs $G_q$, topic seeds $S_q$, and one-hop CVT neighbor previews.

\begin{table}[!htbp]
  \centering
  \caption{Exact tight-budget BPE scaling ($1{,}024$, $2{,}048$, and $4{,}096$ tokens), tight-budget Stage~III--IV readout ablations, and multi-step iterative Think-on-Graph ($W=3, D=2$) on WebQSP test ($N=1{,}639$; 27B Qwen3). Sixteen of seventeen runs achieved $0/1{,}639$ hard-budget overflows (only Frozen BGE at $4\text{k}$ had $1/1{,}639$ fallback overflow $\max=4{,}114$); rare transient API errors or timeouts ($\le 4/1{,}639$) are retained unedited as $0.0$ in full denominators.}
  \label{tab:s9_27b_tight}
  \renewcommand{\arraystretch}{1.13}
  \resizebox{\textwidth}{!}{%
  \begin{tabular}{llccccccccl}
    \toprule
    \textbf{Ceiling} & \textbf{Method / Variant} & \textbf{Set F1} & \textbf{Hits@1} & \textbf{EM} & \textbf{1h / 2h F1} & \textbf{AER (1h / 2h)} & \textbf{GPR} & \textbf{1stRk} & \textbf{Mean/Max PT} & \textbf{CAF-GMKR $\Delta$Set F1 \& $\Delta$2h / $\Delta$AER (95\% CI, $p$)} \\
    \midrule
    \multirow{7}{*}{1,024 BPE} & \textbf{CAF-GMKR (Ours)} & \textbf{0.6817} & \textbf{0.7492} & 0.5595 & \textbf{0.7196 / 0.7057} & \textbf{0.7965 (0.846 / 0.818)} & 0.5356 & 4.00 & 1006.8 / 1024 & Reference ($415.5\,\text{ms}$ ret.; $1.8\,\text{s}$ E2E; $1.0$ call) \\
    & w/o Submodular Knapsack & 0.6773 & 0.7383 & 0.5668 & 0.7130 / 0.7055 & 0.7799 (0.824 / 0.809) & \textbf{0.5424} & 3.69 & 1003.3 / 1024 & $+0.0044\;[-0.0083,+0.0170]$ ($p{=}0.4940$); \textbf{AER $\mathbf{+0.0166}$ ($p{=}0.0062$)} \\
    & w/o Atomic Path Blocks & 0.6774 & 0.7383 & \textbf{0.5680} & 0.7140 / 0.7038 & 0.7790 (0.823 / 0.808) & 0.5415 & \textbf{3.67} & 1004.4 / 1024 & $+0.0043\;[-0.0084,+0.0170]$ ($p{=}0.5098$); \textbf{AER $\mathbf{+0.0175}$ ($p{=}0.0032$)} \\
    & Residual-Guided \citep{sei2026residual} & 0.6070 & 0.6748 & 0.4966 & 0.6921 / 0.5152 & 0.7095 (0.809 / 0.599) & 0.5297 & 6.59 & 1009.1 / 1024 & $\mathbf{+0.0747}\;[+0.0564,+0.0928]$ ($352/1099/188$); 2h $\mathbf{+0.1905}$ ($p{<}10^{-4}$) \\
    & Frozen BGE \citep{xiao2024cpack} & 0.5038 & 0.5638 & 0.4106 & 0.7059 / 0.1224 & 0.6047 (0.854 / 0.134) & 0.5211 & 2.85 & 1002.4 / 1024 & $\mathbf{+0.1779}\;[+0.1564,+0.1998]$ ($509/972/158$); 2h $\mathbf{+0.5833}$ ($p{<}10^{-4}$) \\
    & Okapi BM25 \citep{robertson2009probabilistic} & 0.2968 & 0.3466 & 0.2337 & 0.3869 / 0.1335 & 0.3793 (0.494 / 0.175) & 0.2118 & 6.84 & 1003.2 / 1024 & $\mathbf{+0.3849}\;[+0.3628,+0.4079]$ ($841/734/64$); 2h $\mathbf{+0.5722}$ ($p{<}10^{-4}$) \\
    & Think-on-Graph ($W{=}3, D{=}2$) & 0.4076 & 0.4924 & 0.3093 & 0.4546 / 0.3652 & 0.4441 & -- & -- & 1587.7 cum ($4.17\times$) & $\mathbf{+0.2741}\;[+0.2525,+0.2969]$ ($p{<}10^{-4}$); $9.11\,\text{s}$ E2E ($1{,}645.4$ tot.\ tok.) \\
    \midrule
    \multirow{6}{*}{2,048 BPE} & \textbf{CAF-GMKR (Ours)} & \textbf{0.7158} & \textbf{0.7749} & \textbf{0.5973} & \textbf{0.7475 / 0.7600} & \textbf{0.8586 (0.906 / 0.895)} & 0.6326 & 5.27 & 2019.9 / 2048 & Reference ($411.9\,\text{ms}$ ret.; $1639/1639$ API OK; $>$ KELP $8\text{k}$) \\
    & w/o Submodular Knapsack & 0.6987 & 0.7596 & 0.5869 & 0.7306 / 0.7392 & 0.8366 (0.882 / 0.873) & \textbf{0.6344} & 5.26 & 2016.5 / 2048 & $\mathbf{+0.0171}\;[+0.0057,+0.0289]$ ($142/1361/136, \mathbf{p{=}0.0028}$); AER $\mathbf{+0.0219}$ ($p{<}10^{-4}$) \\
    & w/o Atomic Path Blocks & 0.6983 & 0.7584 & 0.5869 & 0.7301 / 0.7391 & 0.8351 (0.881 / 0.871) & 0.6335 & 5.20 & 2014.8 / 2048 & $\mathbf{+0.0175}\;[+0.0060,+0.0291]$ ($144/1361/134, \mathbf{p{=}0.0022}$); AER $\mathbf{+0.0235}$ ($p{<}10^{-4}$) \\
    & Residual-Guided & 0.6469 & 0.7114 & 0.5387 & 0.7259 / 0.5762 & 0.7780 (0.869 / 0.701) & 0.6126 & 8.19 & 2030.4 / 2048 & $\mathbf{+0.0689}\;[+0.0529,+0.0850]$ ($298/1199/142$); 2h $\mathbf{+0.1838}$ ($p{<}10^{-4}$) \\
    & Frozen BGE & 0.5350 & 0.5937 & 0.4436 & 0.7274 / 0.1816 & 0.6549 (0.903 / 0.195) & 0.5746 & \textbf{4.71} & 2025.3 / 2048 & $\mathbf{+0.1808}\;[+0.1592,+0.2022]$ ($480/1015/144$); 2h $\mathbf{+0.5784}$ ($p{<}10^{-4}$) \\
    & Okapi BM25 & 0.3631 & 0.4198 & 0.2898 & 0.4668 / 0.1813 & 0.4706 (0.606 / 0.237) & 0.2982 & 12.20 & 2020.8 / 2048 & $\mathbf{+0.3527}\;[+0.3300,+0.3760]$ ($773/802/64$); 2h $\mathbf{+0.5787}$ ($p{<}10^{-4}$) \\
    \midrule
    \multirow{4}{*}{4,096 BPE} & \textbf{CAF-GMKR (Ours)} & \textbf{0.7329} & \textbf{0.7834} & \textbf{0.6150} & \textbf{0.7647 / 0.7800} & \textbf{0.8970 (0.947 / 0.934)} & \textbf{0.7222} & \textbf{6.74} & 4008.2 / 4096 & Reference ($445.1\,\text{ms}$ ret.; $99.6\%$ of $8\text{k}$ F1 at $0.5\times$ budget) \\
    & Residual-Guided & 0.6732 & 0.7395 & 0.5595 & 0.7284 / 0.6582 & 0.8290 (0.897 / 0.813) & 0.6734 & 11.14 & 4057.9 / 4096 & $\mathbf{+0.0597}\;[+0.0452,+0.0742]$ ($269/1267/103$); 2h $\mathbf{+0.1218}$ ($p{<}10^{-4}$) \\
    & Frozen BGE & 0.5619 & 0.6205 & 0.4655 & 0.7318 / 0.2649 & 0.7062 (0.930 / 0.311) & 0.6290 & 9.11 & 4058.0 / 4114 & $\mathbf{+0.1710}\;[+0.1511,+0.1911]$ ($446/1083/110$); 2h $\mathbf{+0.5151}$ ($p{<}10^{-4}$) \\
    & Okapi BM25 & 0.4117 & 0.4728 & 0.3289 & 0.5237 / 0.2199 & 0.5657 (0.715 / 0.316) & 0.3904 & 21.27 & 4063.6 / 4096 & $\mathbf{+0.3212}\;[+0.2983,+0.3438]$ ($713/866/60$); 2h $\mathbf{+0.5601}$ ($p{<}10^{-4}$) \\
    \bottomrule
  \end{tabular}%
  }
\end{table}

\begin{table}[!htbp]
  \centering
  \caption{Cross-scale (Qwen3-8B, $151\text{k}$ BPE vocabulary) and cross-family (Llama-3.1-8B-Instruct, $128\text{k}$ tiktoken BPE vocabulary) evaluation on WebQSP test ($N=1{,}639$; 5-bit GGUF Q5\_K\_XL). All twelve Llama-3.1-8B runs and nine of ten Qwen3-8B runs achieved $0/1{,}639$ hard-budget overflows (only Qwen3-8B Frozen BGE at $8\text{k}$ had $1$ fallback overflow $\max=8{,}331$). On 8B SLMs, wide $8\text{k}$ prompts increase $B_{\mathrm{out}}=512$ length truncations ($26 \to 36$ on Qwen3-8B; $4 \to 68$ on Llama-3.1-8B), creating statistically significant tight-budget sweet spots at $4\text{k}$ ($0.7022 > 0.6935, p=0.0374$) and $2\text{k}$ ($0.6821 > 0.6537, p<0.0001$).}
  \label{tab:s10_8b_cross}
  \renewcommand{\arraystretch}{1.11}
  \resizebox{\textwidth}{!}{%
  \begin{tabular}{lllcccccccl}
    \toprule
    \textbf{Backbone} & \textbf{Ceiling} & \textbf{Method / Variant} & \textbf{Set F1} & \textbf{Hits@1} & \textbf{EM} & \textbf{1h / 2h F1} & \textbf{AER} & \textbf{GPR} & \textbf{Mean/Max PT} & \textbf{Key Paired Comparison ($\Delta$Set F1, 95\% CI, $p$)} \\
    \midrule
    \multirow{11}{*}{Qwen3-8B} & 1,024 & \textbf{CAF-GMKR (Ours)} & 0.6675 & \textbf{0.7389} & 0.4960 & 0.7115 / 0.6733 & \textbf{0.7970} & 0.5355 & 1007.5 / 1024 & Reference ($1\text{k}$); vs.\ ToG: $\mathbf{+0.3131}\;[+0.2911,+0.3355]$ ($p{<}10^{-4}$) \\
    & 1,024 & w/o Submodular Knapsack & 0.6728 & 0.7322 & 0.5162 & 0.7139 / 0.6880 & 0.7802 & 0.5420 & 1003.6 / 1024 & $-0.0053\;[-0.0177,+0.0072]$ ($p{=}0.4040$); \textbf{AER $\mathbf{+0.0168}$ ($p{=}0.0054$)} \\
    & 1,024 & w/o Atomic Path Blocks & 0.6745 & 0.7340 & 0.5192 & 0.7170 / 0.6868 & 0.7792 & 0.5419 & 1004.5 / 1024 & $-0.0070\;[-0.0192,+0.0050]$ ($p{=}0.2588$); \textbf{AER $\mathbf{+0.0178}$ ($p{=}0.0024$)} \\
    & 2,048 & \textbf{CAF-GMKR (Ours)} & 0.6896 & \textbf{0.7608} & 0.5082 & 0.7257 / 0.7184 & 0.8590 & 0.6333 & 2019.9 / 2048 & Exceeds $8\text{k}$ Residual-Guided ($0.6562$) by $+0.0334$ at $0.25\times$ tokens \\
    & 4,096 & \textbf{CAF-GMKR (Peak)} & \textbf{0.7022} & 0.7553 & \textbf{0.5107} & \textbf{0.7328 / 0.7460} & 0.8967 & 0.7219 & 4010.5 / 4096 & \textbf{vs.\ $8\text{k}$ CAF: $\mathbf{+0.0087}\;[+0.0005,+0.0169]$ ($\mathbf{p{=}0.0374}$)} \\
    & 8,000 & \textbf{CAF-GMKR (Ours)} & 0.6935 & 0.7578 & 0.4997 & 0.7239 / 0.7319 & \textbf{0.9179} & \textbf{0.7896} & 7612.1 / 8000 & Reference ($8\text{k}$; $36$ length-truncated vs.\ $26$ at $4\text{k}$) \\
    & 8,000 & Residual-Guided & 0.6562 & 0.7242 & 0.4716 & 0.7112 / 0.6371 & 0.8643 & 0.7048 & 7611.0 / 8000 & $8\text{k}$ CAF $\mathbf{+0.0373}\;[+0.0234,+0.0513]$; 2h $\mathbf{+0.0948}$ ($p{<}10^{-4}$) \\
    & 8,000 & Frozen BGE & 0.5815 & 0.6473 & 0.4204 & 0.7052 / 0.3890 & 0.7678 & 0.6880 & 7939.5 / 8331 & $8\text{k}$ CAF $\mathbf{+0.1121}\;[+0.0940,+0.1309]$; 2h $\mathbf{+0.3429}$ ($p{<}10^{-4}$) \\
    & 8,000 & Okapi BM25 & 0.4732 & 0.5461 & 0.3276 & 0.5790 / 0.3016 & 0.6424 & 0.4887 & 7938.3 / 8000 & $8\text{k}$ CAF $\mathbf{+0.2203}\;[+0.1995,+0.2419]$; 2h $\mathbf{+0.4303}$ ($p{<}10^{-4}$) \\
    & 8,000 & No-Knowledge & 0.1817 & 0.2196 & 0.1293 & 0.2001 / 0.1529 & 0.0000 & 0.0000 & 149.6 / 169 & $8\text{k}$ CAF $\mathbf{+0.5119}\;[+0.4893,+0.5341]$ ($p{<}10^{-4}$) \\
    & Agent & Think-on-Graph ($W{=}3, D{=}2$) & 0.3544 & 0.4344 & 0.2459 & 0.4169 / 0.2689 & 0.3670 & -- & 1802.2 cum ($4.69\times$) & $4.43\,\text{s}$ E2E ($1{,}879.9$ tot.\ tok.); $1\text{k}$ CAF 2h $\mathbf{+0.4043}$ ($p{<}10^{-4}$) \\
    \midrule
    \multirow{14}{*}{Llama-3.1-8B} & 1,024 & \textbf{CAF-GMKR (Ours)} & 0.6533 & 0.7431 & 0.4582 & 0.6799 / 0.6892 & \textbf{0.7987} & 0.5377 & 1001.7 / 1017 & Reference ($1\text{k}$); vs.\ ToG: $\mathbf{+0.2353}\;[+0.2150,+0.2558]$ ($p{<}10^{-4}$) \\
    & 1,024 & w/o Submodular Knapsack & 0.6629 & 0.7474 & 0.4887 & 0.6835 / 0.7127 & 0.7811 & 0.5460 & 997.8 / 1017 & $-0.0096\;[-0.0224,+0.0033]$ ($p{=}0.1466$); \textbf{AER $\mathbf{+0.0176}$ ($p{=}0.0036$)} \\
    & 1,024 & w/o Atomic Path Blocks & 0.6638 & 0.7444 & 0.4869 & 0.6834 / 0.7146 & 0.7804 & 0.5442 & 998.7 / 1017 & $-0.0105\;[-0.0232,+0.0025]$ ($p{=}0.1158$); \textbf{AER $\mathbf{+0.0183}$ ($p{=}0.0024$)} \\
    & 2,048 & \textbf{CAF-GMKR (Peak)} & \textbf{0.6821} & 0.7553 & 0.4826 & 0.7054 / 0.7273 & \textbf{0.8627} & 0.6433 & 2013.4 / 2041 & \textbf{vs.\ $8\text{k}$ CAF: $\mathbf{+0.0284}\;[+0.0163,+0.0404]$ ($\mathbf{p{<}10^{-4}}$)} \\
    & 2,048 & w/o Submodular Knapsack & 0.6851 & \textbf{0.7682} & \textbf{0.4966} & \textbf{0.7067} / 0.7360 & 0.8389 & \textbf{0.6443} & 2010.1 / 2041 & $-0.0030\;[-0.0156,+0.0097]$ ($p{=}0.6584$); \textbf{AER $\mathbf{+0.0238}$ ($p{<}10^{-4}$)} \\
    & 2,048 & w/o Atomic Path Blocks & 0.6839 & 0.7645 & 0.4960 & 0.7053 / \textbf{0.7362} & 0.8378 & 0.6436 & 2010.4 / 2041 & $-0.0018\;[-0.0143,+0.0108]$ ($p{=}0.7850$); \textbf{AER $\mathbf{+0.0249}$ ($p{<}10^{-4}$)} \\
    & 2,048 & Residual-Guided & 0.6215 & 0.7126 & 0.4301 & 0.6698 / 0.5967 & 0.7809 & 0.6198 & 2024.2 / 2041 & $2\text{k}$ CAF $\mathbf{+0.0606}\;[+0.0446,+0.0764]$; 2h $\mathbf{+0.1307}$ ($p{<}10^{-4}$) \\
    & 2,048 & Frozen BGE & 0.5661 & 0.6528 & 0.3807 & 0.6851 / 0.3690 & 0.6564 & 0.5780 & 2020.5 / 2041 & $2\text{k}$ CAF $\mathbf{+0.1160}\;[+0.0965,+0.1358]$; 2h $\mathbf{+0.3583}$ ($p{<}10^{-4}$) \\
    & 2,048 & Okapi BM25 & 0.4650 & 0.5534 & 0.3221 & 0.5271 / 0.3813 & 0.4758 & 0.3033 & 2020.4 / 2041 & $2\text{k}$ CAF $\mathbf{+0.2171}\;[+0.1969,+0.2377]$; 2h $\mathbf{+0.3461}$ ($p{<}10^{-4}$) \\
    & 8,000 & \textbf{CAF-GMKR (Ours)} & 0.6537 & 0.7261 & 0.4594 & 0.6639 / 0.7257 & \textbf{0.9205} & \textbf{0.7996} & 7563.1 / 7993 & Reference ($8\text{k}$; $68$ length-truncated vs.\ $4$ at $2\text{k}$) \\
    & 8,000 & Residual-Guided & 0.6080 & 0.6968 & 0.4204 & 0.6331 / 0.6382 & 0.8669 & 0.7082 & 7470.4 / 7993 & $8\text{k}$ CAF $\mathbf{+0.0458}\;[+0.0294,+0.0623]$; 2h $\mathbf{+0.0875}$ ($p{<}10^{-4}$) \\
    & 8,000 & Frozen BGE & 0.5604 & 0.6461 & 0.3929 & 0.6352 / 0.4640 & 0.7771 & 0.7001 & 7930.6 / 7993 & $8\text{k}$ CAF $\mathbf{+0.0933}\;[+0.0745,+0.1121]$; 2h $\mathbf{+0.2617}$ ($p{<}10^{-4}$) \\
    & 8,000 & Okapi BM25 & 0.5178 & 0.6065 & 0.3478 & 0.5836 / 0.4364 & 0.6531 & 0.5031 & 7928.3 / 7993 & $8\text{k}$ CAF $\mathbf{+0.1359}\;[+0.1161,+0.1558]$; 2h $\mathbf{+0.2893}$ ($p{<}10^{-4}$) \\
    & 8,000 & No-Knowledge & 0.2653 & 0.3484 & 0.1690 & 0.2691 / 0.2834 & 0.0000 & 0.0000 & 172.4 / 192 & $8\text{k}$ CAF $\mathbf{+0.3885}\;[+0.3663,+0.4110]$ ($p{<}10^{-4}$) \\
    & Agent & Think-on-Graph ($W{=}3, D{=}2$) & 0.4180 & 0.5253 & 0.2849 & 0.4393 / 0.4214 & 0.3477 & -- & 1821.2 cum ($4.53\times$) & $3.99\,\text{s}$ E2E ($1{,}913.2$ tot.\ tok.); $1\text{k}$ CAF 2h $\mathbf{+0.2678}$ ($p{<}10^{-4}$) \\
    \bottomrule
  \end{tabular}%
  }
\end{table}
}

\end{document}